\documentclass{article}
\usepackage{iclr2027_conference}
\usepackage[T1]{fontenc}
\usepackage{tgtermes}
\usepackage{amsmath,amssymb,amsthm,mathtools,graphicx,booktabs,array}
\usepackage{float,placeins}
\usepackage[hidelinks]{hyperref}
\usepackage{xurl,alphalph}
\newtheorem{theorem}{Theorem}[section]
\newtheorem{lemma}[theorem]{Lemma}
\newtheorem{proposition}[theorem]{Proposition}

\newcommand{\Cov}{\operatorname{Cov}}
\newcommand{\E}{\mathbb E}\newcommand{\R}{\mathbb R}\newcommand{\tr}{\operatorname{tr}}
\title{Nonlinear Label Budgets:\\How Geometry Determines Prediction Risk}
\author{Xudong Han\qquad Tuo Zhang\qquad Zishang Zhang\qquad Qinlin Yan\\
\normalfont Southern University of Science and Technology}
\iclrfinalcopy
\hypersetup{pdftitle={Nonlinear Label Budgets: How Geometry Determines Prediction Risk},
  pdfauthor={Xudong Han, Tuo Zhang, Zishang Zhang, Qinlin Yan}}
\begin{document}
\maketitle
\fancyhead{}
\renewcommand{\headrulewidth}{0pt}
\begin{abstract}
Low-dimensional structure can improve prediction from noisy observations, but exploiting it requires adapting to the data. How much of this benefit remains when adaptation is confined to an initial sample? We study a nonlinear label budget: $k$ of $n$ labels may be processed arbitrarily, after which the remaining labels enter through a fixed affine readout. For Gaussian observations of a known compact smooth manifold, we characterize the optimal risk over this entire class. Our approach compares the geometric uncertainty left by the pilot with the noise in the remaining observations. Matching minimax bounds give a staircase of leading risk constants determined by derivative-space dimensions, with an exact curvature transition at $k\asymp\sqrt n$. Projection, mean correction and normal shrinkage attain these laws. A growing-dimensional construction shows that a vanishing pilot fraction can remove a diverging factor in fixed-affine risk. Allowing quadratic readouts reduces the sufficient pilot budget; learned geometry and model error introduce additional uncertainty whose minimax cost we quantify. For general observations, conditional moments configure low-rank readouts with a gain guarantee accounting for estimation error. Simulations test the geometric laws, while captured-view experiments evaluate configuration at matched capacity, reducing MSE by a per-object average of 16.3\% over fixed readouts on 100 objects.
\end{abstract}
\section{Introduction}
Low-dimensional structure can improve statistical efficiency: prediction can adapt to the intrinsic dimension of a model even when observations lie in a much larger space \citep{bickel2007local,kpotufe2011knn}. On a curved model, the directions that carry signal vary with the unknown signal itself. Local methods use observations to locate the signal before suppressing noise outside these directions.

A natural strategy uses an initial sample to configure a simpler predictor for the remaining observations. Fixed-coefficient reconstruction in single-pixel and FPGA imaging motivates separating configuration from linear processing \citep{duarte2008single,czajkowski2018realtime,hoshi2022realtime}. One-step estimation shows that a sufficiently accurate preliminary estimate followed by a local correction can attain first-order efficiency \citep{lecam1956asymptotic,vandervaart1998asymptotic}. With a smaller initial sample, location uncertainty persists after the readout is fixed, leaving geometric error in the main prediction.

\begin{figure}[t]
\centering
\includegraphics[width=\linewidth]{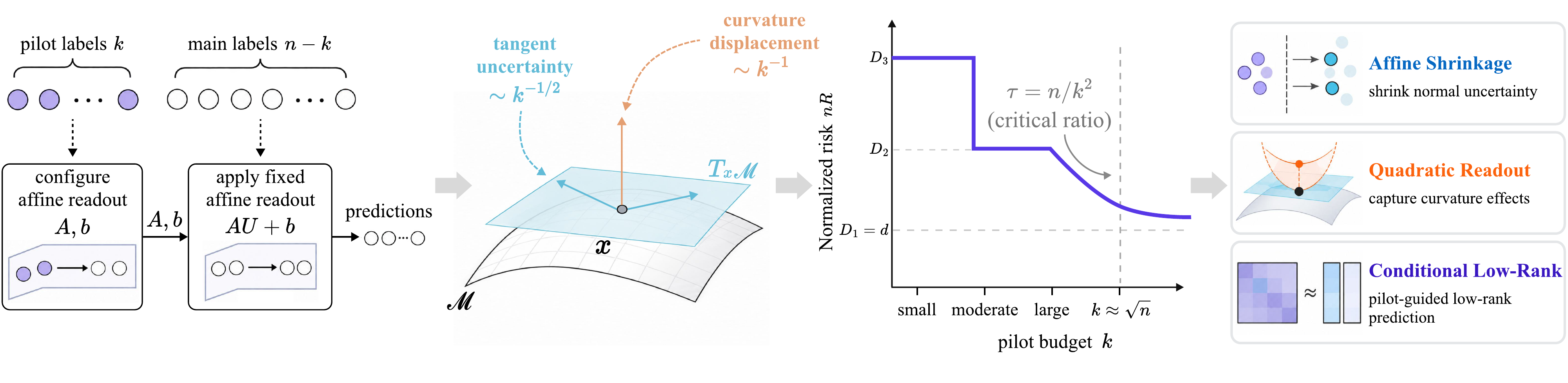}
\caption{\textbf{The pilot determines which geometric uncertainty remains.} The pilot fixes an affine map before main-label access. Localization error leaves tangent and curvature displacements of sizes $k^{-1/2}$ and $k^{-1}$; comparison with main noise yields the schematic risk staircase and a continuous transition near $k\asymp\sqrt n$. The final panel shows affine shrinkage, the quadratic extension that reconstructs curvature, and conditional low-rank configuration for general observations.}
\label{fig:overview}
\end{figure}

We formalize early configuration through a \emph{nonlinear label budget}. A predictor observes $n$ scalar labels. It may process the first $k$, called the \emph{pilot} \citep{wang2020distributedpilot}, arbitrarily. It then fixes the matrix and intercept of an affine map before observing the $n-k$ main labels (Figure~\ref{fig:overview}). We call this the \emph{pilot-affine} class. All $n$ labels remain available, while $k$ controls how many may influence prediction nonlinearly. We ask how the optimal prediction risk depends on $k$.

Consider estimating a point on a circle from noisy coordinate measurements. The pilot selects a location and tangent line; later labels enter through a fixed affine map. Re-estimating the angle from later labels would generally make the final prediction nonlinear in those labels. The circle bends away from the tangent, so a tangent readout incurs bias from normal displacement. Retaining normal observations reduces bias but adds noise. Pilot accuracy sets this balance: even a one-dimensional signal can require estimation in multiple directions. Higher derivatives describe these directions on general manifolds; their residual variances relative to main noise determine the optimal risk and readout.

Our contributions are:
\begin{itemize}
\item \textbf{Sharp geometric budget laws.} For Gaussian observations on known manifolds, we establish a minimax risk staircase and exact curvature transition, with attaining pilot-affine readouts. A vanishing pilot fraction can remove a diverging fixed-affine cost.
\item \textbf{Readout flexibility and uncertain geometry.} Quadratic readouts attain intrinsic risk with smaller sufficient pilots. We derive minimax laws for learned geometry and normal model error.
\item \textbf{Conditional readout configuration.} We quantify low-rank configuration gains under moment-estimation error and validate configuration gains and budget forecasts on captured views.
\end{itemize}

In the following sections, we place the budget restriction in context (Section~\ref{sec:related}), develop the known-geometry theory (Section~\ref{sec:manifold}), and examine how imperfect geometry changes it (Section~\ref{sec:robust}). The conditional-moment formulation in Section~\ref{sec:configured} connects this theory to general prediction tasks and to the experiments in Section~\ref{sec:experiments}. Section~\ref{sec:discussion} discusses the implications and concludes.

\section{Related work}\label{sec:related}
The nonlinear label budget constrains how observations configure a predictor. Related constraints arise in measurement design: random projections preserve manifold distances \citep{baraniuk2009projections}, while adaptive sensing selects measurements using earlier responses \citep{ariascastro2013adaptive}. In our setting the observation design is fixed, and the pilot configures the matrix and intercept applied to later responses.

The statistical cost of this separation connects to one-step estimation and statistical curvature, which describe how preliminary fitting and higher-order terms affect risk \citep{lecam1956asymptotic,efron1975curvature,robins2017higher}. The square-root boundary also appears in the distribution of a subsampled one-step estimator \citep[Theorem 1]{su2025subsampled}. Our risk optimization ranges over all ambient-space predictions affine in the main labels, including arbitrary pilot-dependent matrices and intercepts. An affine parameter update followed by nonlinear embedding can depend nonlinearly on main labels. Linear minimax theory relates affine risk to parameter-set geometry \citep{donoho1990hyperrectangles,donoho1994recovery}, while small-noise Bayes expansions identify geometric corrections on manifolds \citep[Theorem 4.1]{butler2007bayesian}. Pilot uncertainty makes curvature part of the leading minimax constant in our model and determines the attaining shrinkage rule.

Learning the readout's geometry from source data introduces estimation error. Manifold estimation recovers models and local geometry \citep{genovese2012manifold,fefferman2018manifold,aamari2019rates,aizenbud2025localgeometry}, and representation learning relates source information to target sample complexity \citep{du2021fewshot,tripuraneni2021linear,zhang2022geometric,tinati2026asymptotics}. Our learned-feature law quantifies the source uncertainty that remains in target minimax risk. Its dependence on prediction leverage links source design to classical optimal design \citep{kiefer1960equivalence}.

For general prediction tasks, a source model can supply the conditional moments needed to configure the readout. Neural processes likewise use context observations to construct predictors \citep{garnelo2018conditional,kim2019attentive,gordon2020convolutional}, while ALPaCA learns features and priors for online Bayesian linear regression \citep{harrison2018alpaca}. Our budget confines arbitrary context processing to the pilot; main responses then enter through fixed affine coefficients. A fixed-kernel Gaussian process (GP) gives a posterior mean affine in the observed responses \citep{rasmussen2006gaussian}; its fixed main matrix provides the external baseline in Section~\ref{sec:imageacquisition}. Conditional reduced-rank regression supplies the optimal matrix under a given model \citep{izenman1975reduced,bunea2011rank}. Our gain criterion quantifies the benefit of pilot-dependent matrices and the accuracy of estimated moments needed to retain that benefit.

\section{Geometric laws for nonlinear label budgets}\label{sec:manifold}
With known geometry, we can isolate the uncertainty about signal location when the readout is fixed. Let $M\subset\R^N$ be a fixed known compact connected smooth embedded manifold without boundary, with dimension $d\ge1$ \citep{lee2013smooth}. Scalar labels have the form $y_i=X_iv+\xi_i$, where $v\in M$ is unknown and the $\xi_i$ are independent standard Gaussians. Fixed designs with $X_0^TX_0=kI_N$ and $X_1^TX_1=(n-k)I_N$ give the independent sufficient statistics
\[
 Z_0=v+k^{-1/2}\varepsilon_0,\qquad Z_1=v+(n-k)^{-1/2}\varepsilon_1,
 \qquad\varepsilon_i\sim N(0,I_N).
\]
An estimator is \emph{pilot-affine} if it has the form $A(Z_0,\omega)Z_1+b(Z_0,\omega)$, where $A,b$ are arbitrary Borel functions and $\omega$ is an independent random seed. The pilot may choose any matrix and intercept, but both are fixed before $Z_1$ is observed. Write $R_M(k,n-k)$ for the infimum of worst-case squared Euclidean risk over this entire class. Under an isotropic test covariate, this coefficient loss equals excess prediction loss. We report $nR_M$ to compare the leading risk constants.

\subsection{Optimal affine risk across pilot budgets}\label{sec:affinebudgets}
For a signal $v=(\cos\theta,\sin\theta)$ on the unit circle, alternate rows $\sqrt2 e_1^T$ and $\sqrt2 e_2^T$ within each even-sized block: each label measures one noisy coordinate. A block of $m$ labels gives $Z=X^Ty/m$ with covariance $I_2/m$. The pilot computes $p=Z_0/\|Z_0\|$ and $P_p=I_2-pp^T$, then freezes the tangent rule $p+P_p(Z_1-p)$. The main block refines the prediction along that tangent. Re-estimating the angle from $Z_1$, including after linear compression, would generally make the final prediction nonlinear in the main labels. Within the affine class, the readout can also retain or shrink the normal direction.

The choice between retaining and suppressing a direction depends on its uncertainty after the pilot. Assign a prior $\pi$ on $M$ and let $C_k=\Cov(V\mid Z_0)$ and $r=n-k$. Conditional affine optimization gives the Bayes risk
\begin{equation}\label{eq:bayesbridge}
 \E_\pi\tr\{C_k(I+rC_k)^{-1}\}
 =\E_\pi\sum_{j=1}^N\frac{\lambda_j(C_k)}{1+r\lambda_j(C_k)}.
\end{equation}
Each summand describes one direction. Pilot variance much larger than $1/r$ requires estimation from the main block and contributes approximately $1/r$; variance much smaller than $1/r$ can be suppressed at cost $o(1/r)$. Locally, a displacement of size $k^{-1/2}$ in model coordinates produces a $j$th-order geometric term of size $k^{-j/2}$. Comparing its variance with $1/r$ explains why successively higher derivatives enter the risk as $k$ decreases. Local priors convert this Bayes calculation into a lower bound for every pilot-affine rule.

We count these directions by their span, so repeated or dependent derivatives add no dimension. For a chart $h_x$ centered at $x$, define
\[
 V_j(x)=\operatorname{span}\{\partial^\alpha h_x(0):1\le|\alpha|\le j\},
 \qquad D_j=\max_{x\in M}\dim V_j(x).
\]
The spaces $V_j$ are chart independent by the chain rule and are called osculating spaces. Their first dimension is $D_1=d$. Higher ranks may vary with $x$; $D_j$ takes the largest because the risk is worst case over the manifold.

\begin{samepage}
\begin{theorem}[Geometric cost of a nonlinear pilot]\label{thm:generalpilot}
Fix $M,N$ and an integer $q\ge1$. If $k\to\infty$, $k^q/n\to0$ and $n/k^{q+1}\to0$, then
\begin{equation}\label{eq:manifoldlimit}
 nR_M(k,n-k)\longrightarrow D_q.
\end{equation}
Thus $k=\lfloor n^\beta\rfloor$, $0<\beta<1$ and $1/\beta\notin\mathbb N$ give $D_{\lfloor1/\beta\rfloor}$. The theorem allows nonconstant osculating ranks and requires no group action or analyticity.
\end{theorem}
\end{samepage}

The attaining rule keeps precisely these derivative directions. Fit a nearest point $\widetilde v\in M$ from the pilot, let $P_q(x)$ project onto $V_q(x)$, and use
\begin{equation}\label{eq:generalrule}
 \widehat v_q=\widetilde v+P_q(\widetilde v)(Z_1-\widetilde v).
\end{equation}
Retaining $V_q$ costs at most $D_q/(n-k)$ in variance. The first omitted derivative leaves squared bias of order $k^{-(q+1)}$, plus an exponentially small localization term. The condition $n/k^{q+1}\to0$ makes this bias negligible, while $k^q/n\to0$ forces every affine rule to pay for the $D_q$ retained directions. The two inequalities therefore identify one step of the optimal risk staircase.

The one-step case $q=1$ recovers tangent correction \citep{lecam1956asymptotic,simpson1992onestep}. For a concrete higher-order example, take the closed curve $h(t)=(\cos t,\sin t,\cos2t,\sin2t)$. Its first three derivatives are linearly independent at every phase, so $(D_1,D_2,D_3)=(1,2,3)$. With $k=\lfloor n^\beta\rfloor$, the optimal leading risks are therefore $1,2,3$ on $\beta\in(1/2,1),(1/3,1/2),(1/4,1/3)$, respectively. The same one-dimensional model therefore has three risk levels as nonlinear access decreases.

\subsection{Curvature shrinkage at the square-root boundary}\label{sec:critical}
At the boundary between the first two steps, retaining or discarding a direction is no longer an all-or-nothing choice. When $n/k^2\to\tau\in(0,\infty)$, curvature displacement and main noise have comparable sizes. Tangent projection leaves that displacement uncorrected; full second-order projection estimates every curvature direction at full variance. Optimal prediction corrects the mean displacement and shrinks the remaining normal uncertainty according to its strength.

Let $P_x$ project onto $T_xM$, and define the second fundamental form by the normal graph
\[
 h_x(u)=x+u+\tfrac12\mathrm{II}_x(u,u)+O(\|u\|^3).
\]
For any orthonormal tangent basis $e_1,\ldots,e_d$, set
\begin{equation}\label{eq:criticaltensors}
 H_x=\sum_a\mathrm{II}_x(e_a,e_a),\qquad
 K_x=\tfrac12\sum_{a,b}\mathrm{II}_x(e_a,e_b)\mathrm{II}_x(e_a,e_b)^T.
\end{equation}
These tensors describe the two parts of curvature error. The vector $H_x$ is the unnormalized mean curvature, while $K_x$ is a positive semidefinite operator on the normal space. For a standard tangent Gaussian $G$, Wick's formula \citep{isserlis1918moments} gives $\E[\mathrm{II}_x(G,G)]=H_x$ and $\Cov(\mathrm{II}_x(G,G)/2)=K_x$. Both tensors are basis independent.

\begin{samepage}
\begin{theorem}[Critical risk and curvature shrinkage]\label{thm:criticalmain}
Fix the manifold and ambient dimension of Section~\ref{sec:manifold}. For any fixed $\tau\in(0,\infty)$, as $k\to\infty$ and $n/k^2\to\tau$,
\begin{equation}\label{eq:criticalmainlimit}
 nR_M(k,n-k)\longrightarrow F_M(\tau)
 :=d+\max_{x\in M}\tr\{\tau K_x(I+\tau K_x)^{-1}\}.
\end{equation}
Let $p$ be a Borel nearest point to $Z_0$, and define
\begin{equation}\label{eq:criticalrule}
 \begin{split}
 \mu_p&=p+H_p/(2k),\qquad t=(n-k)/k^2,\\
 B_p&=tK_p(I+tK_p)^{-1},\qquad
 \widehat v=\mu_p+(P_p+B_p)(Z_1-\mu_p).
 \end{split}
\end{equation}
Uniformly in $v\in M$, this rule has normalized risk $d+\tr\{\tau K_v(I+\tau K_v)^{-1}\}+o(1)$ and hence attains the minimax limit. The theorem allows the rank of $K_x$ to vary.
\end{theorem}
\end{samepage}

The intercept correction $H_p/(2k)$ centers the quadratic normal error. Its residual covariance has scale $k^{-2}K_p$, so each eigenvalue is shrunk against the main-noise variance through $B_p$. Substituting these covariance scales into \eqref{eq:bayesbridge} gives the critical risk. The rule remains smooth at zero curvature and joins the first two steps: $F_M(\tau)\to d$ as $\tau\downarrow0$, and $F_M(\tau)\to D_2$ as $\tau\uparrow\infty$.

On the unit circle, the normal eigenvalue of $K_x$ is $1/2$, giving $F_M(\tau)=1+\tau/(2+\tau)$. Thus $k\sim\sqrt n$ gives normalized risk $4/3$, with a remaining curvature cost. Taking $k/\sqrt n\to\infty$ and $k/n\to0$ recovers the intrinsic constant $1$.

Pilot configuration can also remove a risk factor that grows with ambient dimension. Appendix~\ref{app:growingpilot} constructs dense rotation templates with growing ambient dimension and gives both predictors the same noisy source calibration. With $k=\lfloor n^\beta\rfloor$ and $1/2<\beta<1$, pilot-affine normalized risk tends to $3$, while source-configured fixed-affine normalized risk grows as $Q^2$, where $Q\log Q=\log n$. Thus a vanishing pilot fraction removes a diverging cost on the same model sequence.

\subsection{Quadratic readouts recover intrinsic risk}\label{sec:quadratic}
The optimal affine readout still incurs error from unresolved normal displacement. A quadratic readout reconstructs that displacement from tangent observations, reducing the sufficient pilot budget. At a pilot projection $p$, set $r=n-k$, $u=P_p(Z_1-p)$, and
\begin{equation}\label{eq:quadraticreadout}
 q=p+u+\tfrac12\mathrm{II}_p(u,u)-H_p/(2r).
\end{equation}
The correction $H_p/(2r)$ removes the mean introduced by squaring main-block noise. On a known fixed manifold, the risk is at most $d/r+Ck^{-3}+C/(rk)+C/r^2+Ce^{-ck}$. Thus $k=o(n)$ and $n/k^3\to0$ suffice for intrinsic-dimensional leading risk. For example, on the circle $k\asymp n^{2/5}$ gives normalized risk tending to $1$, whereas the optimal affine limit is $2$. Appendix~\ref{app:budgetlaws} proves the three risk laws.

\section{Prediction with learned geometry and model error}\label{sec:robust}
Curvature shrinkage and quadratic reconstruction rely on local tangent and curvature information. When this information is estimated from source data, quadratic prediction must account for uncertainty in the learned manifold. When the target departs from a known manifold, the affine curvature rule must preserve the additional normal signal. These two cases change how much weight the readout should place on normal observations.
\subsection{Quadratic prediction with learned geometry}\label{sec:learnedgeometry}
For quadratic prediction with learned geometry, consider an unknown coefficient map $x=Bf$. The feature vector $f$ lies on a known compact smooth embedded boundaryless $d$-manifold $\mathcal F\subset\R^D$ with $\R^D=\operatorname{span}(\mathcal F)$, while the entire $N\times D$ matrix $B$ is unknown. For example, $f$ can contain Fourier features of a phase and $B$ their signal coefficients. Independent source responses $Y_j=Bf_j+\sigma_s\epsilon_j$, with independent $\epsilon_j\sim N(0,I_N)$ and known design $m^{-1}\sum_jf_jf_j^T=I_D$, give $W=B+\sigma_sE/\sqrt m$, where $E$ has independent standard Gaussian entries.

The learned geometry supplies a quadratic prediction, while the main observation protects against source error. Let $\widehat f$ minimize $\|Z_0-Wf\|$ over $\mathcal F$, compute \eqref{eq:quadraticreadout} on $W\mathcal F$ at $p=W\widehat f$, and return $(1-w)q+wZ_1$. The weight $w=r\widehat\nu/(1+r\widehat\nu)$ compares estimated source variance $\widehat\nu=\sigma_s^2\|\widehat f\|^2/m$ with main noise: greater source uncertainty gives $Z_1$ more weight. Apply the rule when $\|W\|_F\le2L$ and $\sigma_{\min}(W)\ge s/2$, and output $Z_1$ otherwise; $L,s$ are the class bounds below.
\begin{theorem}[Learned-feature minimax risk]\label{thm:learnedquadratic}
Fix $N\ge D$, $s,\sigma_s>0$, $L>s\sqrt D$, and $\mathcal K=\{B:\|B\|_F\le L,\sigma_{\min}(B)\ge s\}$. If $k/n\to0$, $n/k^3\to0$, and $n\sigma_s^2/m\to\gamma<\infty$, the guarded rule has uniform normalized risk
\[
 d+(N-d)\frac{\gamma\|f\|^2}{1+\gamma\|f\|^2}+o(1).
\]
Replacing $\|f\|^2$ by $\max_{f\in\mathcal F}\|f\|^2$ gives the asymptotic minimax constant over all estimators using the same source sample and this task's target blocks.
\end{theorem}
The intrinsic contribution remains $d$; source uncertainty adds a cost in the $N-d$ normal directions. The lower bound applies to all estimators with the same source and target information, so the quadratic rule reaches the statistical limit of this learned-feature model. For a fixed source Gram matrix $\Sigma\succ0$, the variance factor becomes $f^T\Sigma^{-1}f$: source prediction leverage governs the extra risk. A feature net with covering radius $O(k^{-1/2})$ preserves the limit and permits finite pilot search.

\subsection{Affine readouts under normal model error}
For targets near $M$, the affine curvature rule (Section~\ref{sec:critical}) must also account for signal outside the manifold. We study local departures $x+u/\sqrt n$, where $x\in M$, $u\perp T_xM$ and $\|u\|\le\varrho$. Their size matches the prediction scale. A readout that suppresses a zero-curvature direction can now discard signal, so minimax prediction imposes a floor on the normal weights. Let $\lambda_j(x)$ be the normal eigenvalues of $K_x$, including zeros. At $n/k^2\to\tau$, the optimal weights are
\begin{equation}\label{eq:robustweight}
 b_j^*(x)=\frac{\max\{\tau\lambda_j(x),c_x\}}{1+\max\{\tau\lambda_j(x),c_x\}},
 \qquad \sum_j(c_x-\tau\lambda_j(x))_+=\varrho^2.
\end{equation}
For $\varrho=0$, take $c_x=0$, recovering the curvature rule. Positive $\varrho$ raises small weights to protect against normal signal outside the manifold. The pilot-affine minimax constant is $d+\max_x\sum_j b_j^*(x)$, attained by using these weights in \eqref{eq:criticalrule}. Appendix~\ref{app:geometrylearning} proves both uncertainty laws.

\section{Configuring readouts from conditional moments}\label{sec:configured}
For sparse-pixel completion, main observations and prediction targets differ. We retain the pilot-affine class, minimizing average squared loss for pilot $Z$, main observations $U$ and target $X$ with finite second moments. Beyond the nonlinear budget $k$, an optional main-matrix rank cap $R$ limits linear summaries; it is distinct from $k$ and the geometric derivative dimension $D_q$. With conditional means $m_X(Z),m_U(Z)$, cross-covariance $C(Z)=\Cov(X,U\mid Z)$ and $S(Z)=\Cov(U\mid Z)\succ0$, conditional reduced-rank regression \citep{izenman1975reduced} gives
\begin{equation}\label{eq:conditionalreadout}
 \widehat X=m_X(Z)+B_R(Z)\{U-m_U(Z)\},\qquad
 B_R(Z)=[C(Z)S(Z)^{-1/2}]_R S(Z)^{-1/2},
\end{equation}
Here $[\cdot]_R$ retains the leading $R$ singular components \citep{eckart1936approximation}. The pilot evaluates moments supplied by an offline source model and fixes both $B_R$ and the intercept $b=m_X-B_Rm_U$. Factoring $B_R=DA$ gives $\widehat X=b+D(AU)$. For $m$ main values, the encoder $A\in\R^{R\times m}$ uses $R$ streaming accumulators and $mR$ multiply--accumulates. Reducing $R$ therefore saves main-stage state and arithmetic, while complete cost also includes pilot computation, coefficient updates and target decoding. In image completion, $U$ contains observed main pixels and $X$ missing pixels.

Setting $Z=Z_0$, $U=Z_1$, $X=V$ and $S=C+I/r$ recovers \eqref{eq:bayesbridge} without a rank cap. The manifold laws follow from how this conditional spectrum scales with $k$. The same optimization applies to general observations through their conditional spectrum. Appendix~\ref{app:budgetprediction} tests finite-budget forecasts for sparse pixels, while Appendix~\ref{app:capturedlaws} separately tests curvature scaling on captured image coordinates.

To identify the value of changing the matrix, compare with the best fixed rank-$R$ matrix while allowing its intercept to depend arbitrarily on the pilot. Write $T=CS^{-1/2}$ and $\bar T=(\E C)(\E S)^{-1/2}$. The oracle improvement in average risk is
\begin{equation}\label{eq:configurationgain}
 G_R=\E\|[T(Z)]_R\|_F^2-\|[\bar T]_R\|_F^2\ge0.
\end{equation}
The gain reflects variation in conditional predictive directions. For a fixed jointly Gaussian model, $C$ and $S$ are independent of the pilot values, so $G_R=0$. More general models can benefit from adapting the matrix.

Fitting error can offset the gain from configuration. With exact conditional means and $S$, let $\widehat T$ be estimated from independent source data, and define $\delta=\E\|\widehat T-T\|_F^2$ and $\mathcal E_R=\E\|T-[T]_R\|_F^2$. Using $\widehat B=[\widehat T]_R S^{-1/2}$ adds at most $4\sqrt{\mathcal E_R\delta}+4\delta$ to optimal configured risk. Thus $4\sqrt{\mathcal E_R\delta}+4\delta<G_R$ guarantees improvement over every fixed rank-$R$ matrix; if $\operatorname{rank}(T)\le R$, it suffices that $4\delta<G_R$. Appendix~\ref{app:configuration} extends the guarantee to estimated means and covariances.

\begin{samepage}
\section{Experiments}\label{sec:experiments}
Gaussian simulations test the predicted dependence of risk on geometry, readout degree and source precision. Captured-view experiments examine curvature forecasts, budget choices and configuration at matched rank, while timing comparisons measure the complete online cost of exact and precomputed readouts. All experiments run on CPU. Uncertainty uses independent pilots or source cohorts for simulations and whole objects or sequences for captured data (Appendices~\ref{app:protocols}--\ref{app:additionalresults}).

\end{samepage}
\subsection{Curvature and the critical risk}\label{sec:criticalexperiments}
On the harmonic curve, affine and quadratic normalized risks approach $2$ and $1$ at $k=\lfloor n^{.4}\rfloor$ (Appendix~\ref{app:budgetstaircase}). We test the transition on the circle, the curve $h(t)=((1+.3\cos2t)\cos t,(1+.3\cos2t)\sin t)$ with four curvature zeros, and the torus $S^1(1)\times S^1(1/2)$ with normal eigenvalues $1/2,2$. Seven rules share observations at $n=1024,4096,16384$ and $k/\sqrt n=1/2,1,2$. Table~\ref{tab:criticalablation} gives equal-phase $n$-normalized conditional risks with pilot-sampling SEs. The posterior rules use uniform angle priors.

\begin{figure}[!bp]\centering
\includegraphics[width=\linewidth]{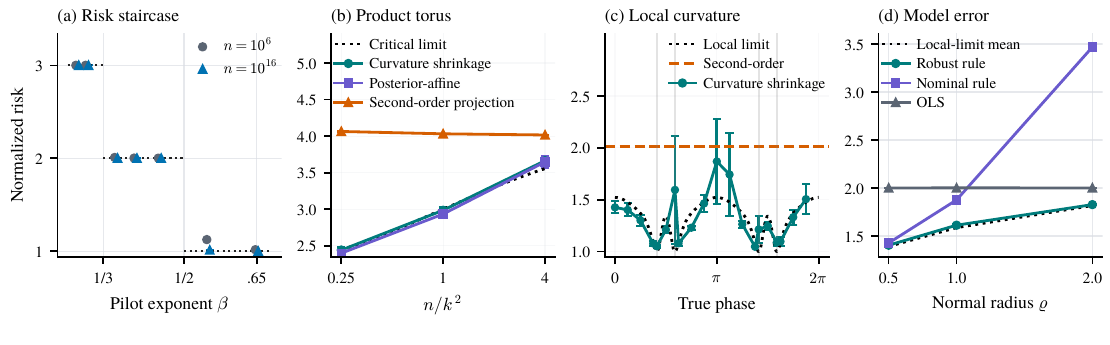}
\caption{\textbf{Geometric prediction costs.} (a) Affine harmonic-curve risk at noncritical pilot exponents; 95\% intervals and horizontal offsets $\pm.003$. (b) Torus budget dependence. (c--d) Local curvature and normal error on the nonconvex curve. Panels (b--d) use $n=16384$ ($k=128$ in c--d), with SE bars. Dotted lines give theoretical limits, averaged over offsets in (d); gray lines mark curvature zeros.}\label{fig:criticalprediction}
\end{figure}

\begin{table}[!htbp]\centering\small
\caption{Both mean correction and shrinkage reduce critical risk. Normalized phase-average risks at $n=16384,k=128$ (mean $\pm$ SE).}\label{tab:criticalablation}
\begin{tabular}{@{}lrrr@{}}\toprule
Rule & Circle & Curve & Torus\\\midrule
Raw tangent & $1.881\pm.151$ & $1.751\pm.146$ & $5.653\pm.418$\\
Corrected tangent & $1.614\pm.123$ & $1.539\pm.116$ & $4.383\pm.311$\\
Shrinkage without correction & $1.509\pm.068$ & $1.391\pm.050$ & $3.211\pm.063$\\
Curvature shrinkage & $1.389\pm.055$ & $1.312\pm.041$ & $2.986\pm.047$\\
Full second-order & $2.016\pm.000$ & $2.016\pm.000$ & $4.031\pm.000$\\
Global posterior-affine & $1.382\pm.055$ & $1.285\pm.031$ & $2.934\pm.038$\\
All-label OLS & $2.001\pm.001$ & $1.999\pm.001$ & $4.000\pm.001$\\\bottomrule
\end{tabular}\end{table}

The torus risk $2.986\pm.047$ agrees with the critical limit $3.000$, and deleting either correction or shrinkage increases error. The curvature rule improves on tangent projection in all 27 phase averages and on full second-order projection in 26. Independent high-replication checks test the worst-phase prediction: the curve's grid peak moves from $1.586$ to $1.546$ as $n$ grows from $16384$ to $262144$, toward the limit $1.522$. At $n=1024,k=16$, incorrect localization raises risk on the original 20-phase curve grid to $4.995$, versus $2.032$ for full second-order projection.

\paragraph{Global readouts for ambiguous pilots.}\label{sec:globalcertificate}
To handle this localization ambiguity, a global readout averages over competing locations, assigning one affine rule per pilot cell (Appendix~\ref{app:globalcertificate}). At $n=1024,k=16$, a 10,404-cell rule has certified continuous worst normalized risk at most $1.81$, below all-label OLS ($2$). Independent confirmation on 64 phases with 128 Gaussian pairs each gives conditional risk $1.711\pm.010$ and actual loss $1.736\pm.022$, versus local curvature risk $2.392\pm.296$.

\subsection{Quadratic recovery with learned geometry}
To test Theorem~\ref{thm:learnedquadratic}, independent source data with noise standard deviation $.02$ estimate all 40 coefficients of an eight-dimensional curve with known Fourier features through order two. Each cohort costs $8m$ scalar responses; target blocks use $k=\sqrt n$. Two shapes have second-harmonic amplitudes $b=1,.3$. Affine, quadratic and joint nonlinear rules share all source and target observations.

All three account for source uncertainty. The affine rule corrects and shrinks curvature error; the quadratic rule uses the mixture in Section~\ref{sec:learnedgeometry}.

\begin{table}[!ht]\centering\small
\setlength{\tabcolsep}{5pt}
\caption{Source precision controls the extra risk of learned geometry. Entries are $n$-normalized risks at $b=1$; ``Limit'' is Theorem~\ref{thm:learnedquadratic}.}
\label{tab:learnedgeometry}
\begin{tabular}{@{}rrrrrr@{}}\toprule
$n$ & $m$ & Affine & Quadratic & Joint & Limit\\\midrule
4096 & 128 & 1.677 & 1.431 & 1.407 & 1.421\\
4096 & 512 & 1.368 & 1.123 & 1.089 & 1.110\\
4096 & 2048 & 1.277 & 1.012 & 0.991 & 1.028\\
16384 & 128 & 2.573 & 2.397 & 2.383 & 2.427\\
16384 & 512 & 1.652 & 1.415 & 1.399 & 1.421\\
16384 & 2048 & 1.343 & 1.105 & 1.094 & 1.110\\
\bottomrule\end{tabular}

\end{table}

\begin{samepage}
The predicted constant is $1+7a/(1+a)$, with $a=5n(.02)^2/m$, for both shapes. Over 128 independent source cohorts with 16 targets each, quadratic risk tracks the decrease in source uncertainty toward intrinsic risk (Table~\ref{tab:learnedgeometry}). Paired 95\% intervals favor quadratic over affine and joint nonlinear over quadratic in all 12 cells. With known geometry, independent matched-input confirmation favors quadratic over affine in all 16 contrasts at $k=\sqrt n$, with simultaneous intervals below zero. Three of eight settings reverse in mean at $k=\sqrt n/4$, showing the finite-sample cost of insufficient localization.
\end{samepage}

\subsection{Preserving information under model error}
To test the floor on normal weights, we perturb the three manifolds with radii $\varrho=.5,1,2$ at $n=4096,16384$ and $k=\sqrt n$. Five rules share 16,896 pilot/main pairs across 18 configurations. The robust rule uses \eqref{eq:robustweight} with known radius, unknown direction and no target-loss tuning. At $\varrho=2$, the curve's robust conditional risk is $1.826\pm.003$, versus nominal $3.468\pm.033$ and OLS $2.000$; actual loss is $1.889\pm.051$. Retaining normal information lowers conditional averages in all 18 cells (Figure~\ref{fig:criticalprediction}d).

\subsection{Conditional configuration from source data}\label{sec:imageacquisition}
In a controlled conditional model, 128 source samples per pilot state give guaranteed and measured risk reductions of $.1493$ and $.5104\pm.0010$ (SE) over the population-optimal fixed rank-one matrix. Both terms of the moment-error bound contribute because the truncation residual is nonzero (Appendix~\ref{app:gainvalidation}).

\begin{figure}[!t]\centering
\includegraphics[width=\linewidth]{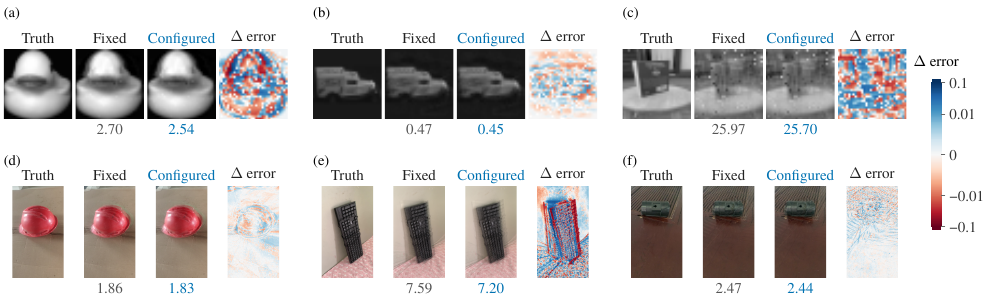}
\caption{\textbf{Matched captured-view readouts.} (a--c) COIL-20, COIL-100 and CO3D; (d--f) MVImgNet RGB at long edge/observed locations 256/80, 512/80 and 512/320. Pilot fraction is $1/5$ and rank is two; examples use median gains at object/sequence and frame levels. Numbers give MSE ($\times10^3$). Error differences use a shared asinh color scale: blue denotes improvement, red degradation. RGB channels are averaged; observed pixels are masked. Predictions are unclipped for all metrics.}\label{fig:capturedexamples}
\end{figure}

\paragraph{Captured-view protocol.}
For sparse-pixel completion \citep{garnelo2018conditional}, captured source views supply fitted conditional moments. We use 16 pilot and 64 main pixels to predict 944 missing pixels of a $32\times32$ grayscale image with rank-two readouts and three shared masks. Object or sequence identity is known; target pose and frame position are hidden. COIL-20/100 provide 36 source, 18 validation and 18 test views per object \citep{nene1996coil,nene1996coil100}. Fourier models and variance multipliers selected on COIL-20 transfer to COIL-100 (Figure~\ref{fig:capturedexamples}).

For natural captures \citep{reizenstein2021co3d,yu2023mvimgnet}, development settings transfer to eight other categories per dataset: 16 CO3D and 24 MVImgNet sequences, with 216 and 169 test frames. Source-fitted cosine models with correlated residuals provide conditional moments. CO3D uses grayscale images, while MVImgNet retains RGB and aspect ratio at long edges 256 and 512. Both use 80 observed locations; increasing this to 320 at edge 512 approximately preserves the lower resolution's sampling density. One fifth of locations form the pilot.

\paragraph{Configuration gains and readout capacity.}
The matched fixed control shares the source model, rank and nonlinear pilot means, isolating the effect of the pilot-dependent main matrix. Table~\ref{tab:capturedmain} shows gains across all collections, including a $16.30\%$ mean per-object reduction on COIL-100. MSE averages frames and masks within each object or sequence, then weights these units equally. Percentage gains average within-unit reductions; intervals resample whole units \citep{efron1979bootstrap}. 

\begin{table}[t]\centering\small
\setlength{\tabcolsep}{6pt}
\caption{Captured-view reconstruction with matched rank-two readouts.}\label{tab:capturedmain}
\begin{tabular}{@{}lrrrr@{}}\toprule
&\multicolumn{2}{c}{Mean MSE ($\times10^3$)}&\multicolumn{2}{c}{Over fixed matrix}\\
Collection & Configured & Fixed & Gain (\%) [95\%] & Wins\\\midrule
COIL-20 & 3.280 & 3.777 & 14.83 [10.54,19.10] & 19/20\\
COIL-100 & 1.568 & 1.876 & 16.30 [13.81,18.66] & 94/100\\
CO3D & 9.125 & 9.526 & 4.38 [3.20,5.63] & 16/16\\
MVImgNet RGB, 256/80 & 8.723 & 9.191 & 5.97 [4.30,7.73] & 24/24\\
MVImgNet RGB, 512/80 & 10.086 & 10.602 & 5.45 [4.22,6.74] & 24/24\\
MVImgNet RGB, 512/320 & 9.923 & 10.237 & 2.89 [1.95,3.95] & 22/24\\\bottomrule
\end{tabular}
\end{table}

\begin{samepage}
On COIL-20, configured readouts at ranks two and eight have MSEs $(3.280,3.185)\times10^{-3}$, compared with $(5.696,3.869)\times10^{-3}$ for Gaussian readouts \citep{rasmussen2006gaussian}. Full GP achieves $3.195\times10^{-3}$ with main rank $24$--$35$. Thus rank-eight configuration approaches its mean accuracy using eight summaries; the paired MSE difference interval includes zero. Complete CPU times are $73.36$ and $83.66\,\mu$s for the two configured ranks, compared with $7.53\,\mu$s for full GP (Appendices~\ref{app:gpcomparison} and~\ref{app:rankresources}).
\par
\end{samepage}

\begin{figure}[!b]\centering
\includegraphics[width=\linewidth]{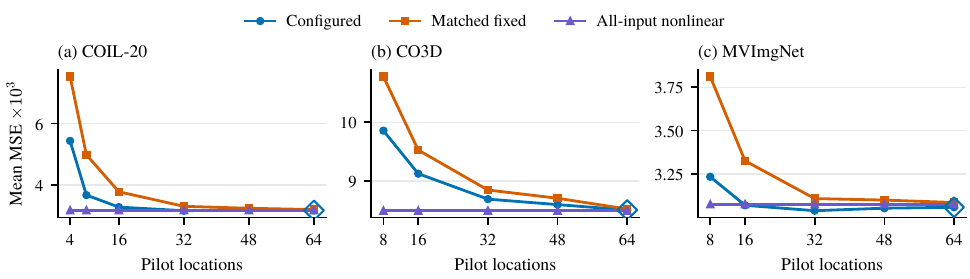}
\caption{\textbf{Allocating a fixed observation budget.} Splits share 80 grayscale locations and 944 targets. Fixed and configured matrices share rank two and pilot means; the nonlinear reference uses all observations. Curves are object/sequence means; diamonds mark source-risk selections.}\label{fig:sourceonline}
\end{figure}

We vary the nonlinear budget at rank two by repartitioning the same 80 grayscale locations (Figure~\ref{fig:sourceonline}). The source-selected split of 64 pilot and 16 main pixels improves on 16/64 by 4.90\%, 7.35\% and 2.23\% across datasets, with intervals above zero. All observations remain available for every split; Appendix~\ref{app:configuration} establishes oracle monotonicity for nested pilots.

\begin{samepage}
On a further 200 ALOI objects with controlled observation noise, source geometry predicts the risk cost of reducing the pilot. A source-only $10\%$ tolerance rule uses $50.4$ pilot pixels on average, with $1.72\%$ higher within-object risk than fixed $k=64$, and $6.09\%$ lower mean risk than the best fixed-budget mixture at the same mean $k$ (Appendix~\ref{app:budgetprediction}). Independent covariance and subspace tests support the conditional-geometry mechanism (Appendix~\ref{app:predictivegeometry}).\par
\end{samepage}

\paragraph{Precomputed readouts and online cost.}\label{sec:precomputed}
To reduce online configuration cost, we use source simulations to fit a library of 32 rank-two affine maps. At prediction time, 48 pilot pixels select a map, which then processes the remaining 32 pixels affinely. The matched nonlinear library selects its map using all 80 observations.

On 40 ALOI objects \citep{geusebroek2005aloi}, the configured library takes $.836\,\mu$s per complete prediction, compared with $4.037\,\mu$s for a validation-tuned source-feature GP using the same native computation kernels (Table~\ref{tab:precomputedmain}). Its aggregate MSE is $34.9\%$ lower, with improvements on 39/40 objects. We select the GP implementation by timing equivalent forms on source inputs; cycling the test inputs preserves the speed advantage (Appendix~\ref{app:nativegp}).

\begin{table}[htbp]\centering\small
\caption{Precomputed ALOI prediction: equal-object MSE and mean task-median time over nine interleaved repeats, from 80 resident inputs to 944 outputs.}\label{tab:precomputedmain}
\begin{tabular}{@{}lrr@{}}\toprule
Predictor & MSE ($\times10^3$) & Online time ($\mu$s)\\\midrule
Configured library, 48/32 & .5413 & .836\\
All-input nonlinear library & .5410 & .880\\
Full source-feature GP & .8310 & 4.037\\
\bottomrule
\end{tabular}\end{table}

\FloatBarrier
\section{Discussion and conclusion}\label{sec:discussion}\label{sec:conclusion}
Nonlinear label budgets quantify the statistical cost of fixing a readout before all observations arrive. The minimax staircase shows why intrinsic dimension alone cannot determine this cost: pilot uncertainty leaves higher-order geometric directions unresolved, and these directions contribute to prediction risk whenever their uncertainty exceeds the main noise. At the curvature transition, the attaining readout balances these contributions through mean correction and normal shrinkage. Geometry therefore determines both how much nonlinear access is valuable and how the remaining observations should be used.

Readout flexibility and source precision change this balance in complementary ways. Quadratic readouts reconstruct curvature from main observations, allowing intrinsic risk with a smaller sufficient pilot. Learning the geometry introduces uncertainty of its own, while model error makes observations outside the nominal manifold informative. Retaining normal information can therefore be necessary even when the signal model has low intrinsic dimension. These results connect the benefit of a richer readout to the accuracy of the geometry on which it relies.

The conditional-moment formulation makes this viewpoint useful for prediction tasks with different observed and target quantities. Pilot size controls nonlinear access, whereas main-readout rank controls the number of linear summaries. Their effects can be compared through the conditional spectrum, which identifies predictive directions and forecasts the risk of different pilot budgets. The captured-view experiments illustrate these distinct choices: configuration approaches full-GP mean accuracy with fewer summaries, and source-guided allocation reduces pilot use at a small risk cost. Precomputed libraries further show how moving matrix construction to the source stage can translate this design into lower online computation on the evaluated task.

Further work can extend and directly validate the sharp budget laws under sparse-pixel sampling, connecting the geometric transition more closely to image acquisition. Jointly choosing the pilot, readout capacity and source precision is a further design question suggested by these results. Tighter finite-library approximations and end-to-end device measurements would clarify how the statistical tradeoffs translate into accuracy, latency and energy in a complete implementation.

\clearpage
\subsection*{AI use statement}
In this work, we used generative AI tools to assist with research ideation or execution and proving mathematical claims. Additionally, we used these tools to aid or polish writing and to retrieve and discover related literature. We have reviewed all AI-assisted work, including the manuscript text, references, mathematical proofs and experimental results. The authors are responsible for the final manuscript and all AI-assisted content, claims and artifacts.
\subsection*{Reproducibility statement}
Appendices~\ref{app:budgetlaws}--\ref{app:finitecomputation} provide the assumptions, proofs and risk-certification procedure. Appendix~\ref{app:protocols} specifies the simulation models, random seeds, replication counts and uncertainty estimates. Appendix~\ref{app:additionalresults} documents the captured-view data splits, preprocessing, source-model fitting, readout selection and evaluation protocols, together with implementation details and resource accounting in Appendix~\ref{app:allocationcost}.

\appendix
\renewcommand{\thesection}{\AlphAlph{\value{section}}}
\section*{Appendix guide}
Appendix~\ref{app:budgetlaws} proves the geometric budget laws and the quadratic-readout bound. Appendix~\ref{app:geometrylearning} treats learned geometry and normal model error, and Appendix~\ref{app:configuration} derives configuration gains and moment-estimation bounds. Appendix~\ref{app:growingseparation} constructs a growing-dimensional separation between pilot-affine and fixed-affine prediction. Appendix~\ref{app:finitecomputation} gives finite-budget readouts with continuous risk certificates. Gaussian simulation protocols appear in Appendix~\ref{app:protocols}; captured-view protocols, capacity comparisons, budget allocation and implementation costs appear in Appendix~\ref{app:additionalresults}.

\section{Geometric budget laws}\label{app:budgetlaws}
\subsection{Pilot-affine minimax risk on a smooth model manifold}\label{app:manifoldproof}
The proof has two parts. Derivative projection bounds the residual bias and variance uniformly, giving the upper bound. A local prior then reduces every pilot-affine rule to a conditional affine Bayes risk; the covariance has $D_q$ directions above the main-noise scale, which forces the matching lower bound.

Use the model, derivative spaces and estimator class of Theorem~\ref{thm:generalpilot}, and set $V_0=\{0\}$. All geometric constants in this subsection may depend on the fixed $M,N,q$.

\paragraph{Uniform upper bound.}
Let $\widehat v$ be a measurable nearest point of $M$ to $Z_0$. It exists by compactness and is unique in a fixed tubular neighborhood \citep{federer1959curvature,lee2013smooth}. Let $P_q(x)$ be the orthogonal projector onto $V_q(x)$. It is Borel across rank changes: use a finite measurable chart selection and the Moore--Penrose inverse of the derivative-column matrix. The admissible rule
\[
\widehat v_q=\widehat v+P_q(\widehat v)(Z_1-\widehat v)
\]
satisfies, for constants depending only on $M,N,q$ and sufficiently large $k$,
\begin{equation}\label{eq:upperM}
\sup_{v\in M}\E_v\|\widehat v_q-v\|^2
\le D_q/(n-k)+Ck^{-(q+1)}+Ce^{-ck}.
\end{equation}
Indeed, compact smooth embedded manifolds have a positive tubular radius and a finite collection of centered graph charts with uniform derivative bounds and local inverse-Lipschitz bounds. On $\|Z_0-v\|<\rho$ for a sufficiently small fixed $\rho$, $v,\widehat v$ lie in a common chart centered at $\widehat v$, and $\|\widehat v-v\|\le2\|Z_0-v\|$. Taylor expansion through order $q$ gives
\[
\|(I-P_q(\widehat v))(\widehat v-v)\|\le C\|\widehat v-v\|^{q+1}.
\]
All nonconstant Taylor terms lie in $V_q(\widehat v)$; no lower singular-value bound is needed. Outside this event the residual is bounded by the diameter of $M$, and its probability is $O(e^{-ck})$. Gaussian moments yield the bias term in \eqref{eq:upperM}. The independent main-noise variance is $\operatorname{rank}P_q/(n-k)\le D_q/(n-k)$. The budget conditions imply $k/n\to0$ and $ne^{-ck}\to0$, proving the upper limit.

Choose a neighborhood $U_{\rm reg}$ where $V_q$ has maximal rank $D_q$: a maximal nonzero minor stays nonzero nearby. Successively restrict this neighborhood to maximal-rank patches for $V_1,\ldots,V_{q-1}$. Every derivative space then has constant rank on $U_{\rm reg}$.

\begin{lemma}[Uniform posterior moments in a buffered patch]\label{lem:laplaceM}
Choose sufficiently small coordinate balls $U_0\Subset U_1$ on $M$. Let $p$ be a smooth probability density relative to induced volume with compact support $K\Subset U_0$, positive on the interior of $K$. Write $\pi=p\,d\mathrm{vol}_M$ and use the joint law $V\sim\pi$, $Z_0=V+k^{-1/2}\varepsilon_0$. Let $x$ be the nearest projection of $Z_0$. On $\overline U_1$ choose a smooth orthonormal tangent frame $E_x$. There are centered graph charts
\[
 h_x(u)=x+E_xu+g_x(u),\quad u\in B_{2r}(0),\quad
 g_x(u)\perp T_xM,\quad g_x(0)=Dg_x(0)=0,
\]
for a common $r>0$, jointly smooth in $(x,u)$, with all fixed-order derivatives uniformly bounded. Define $T=\sqrt{k}h_x^{-1}(V)$ when $x\in U_1$ and $V\in h_x(B_r)$, and $T=0$ otherwise. Every auxiliary that is only defined on $U_1$ is extended measurably by zero off $U_1$ whenever a full-law random quantity is formed. For every fixed polynomial $P$, under the joint Bayes law,
\[
 \E[P(T)\mid Z_0]-\E[P(G)]\longrightarrow0
 \quad\text{in probability},\qquad G\sim N(0,I_d).
\]
For every fixed finite degree, the same conclusion holds for a polynomial family $P_x$ whose coefficients are continuous and uniformly bounded in $x\in\overline U_1$, comparing $\E[P_x(T)\mid Z_0]$ with $\E[P_x(G)]$; extend this family by zero off $U_1$. Posterior contributions outside $h_x(B_r)$, multiplied by any fixed power of $k$, vanish in probability.
\end{lemma}
\begin{proof}
The parameter-dependent inverse-function theorem and compactness of $\overline U_1$ give the common graph radius, uniform derivatives and volume factors $J_x$ with $J_x(0)=1$. In particular $\|g_x(u)\|\le C\|u\|^2$, and points of $K$ outside $h_x(B_r)$ are separated from $x$ by a uniform $\delta>0$.

Choose compact prior-interior buffers $K_a\Subset\{p>0\}$ with $\pi(K_a)\uparrow1$. For fixed $a$, $p\ge c_a>0$ near $K_a$. On $V\in K_a$, $\|\varepsilon_0\|\le b_k=k^{1/8}$, the pilot projection lies in this neighborhood for large $k$, and
\[
 \|x-V\|\le2b_k/\sqrt k,\qquad
 e=Z_0-x\perp T_xM,\qquad\|e\|\le b_k/\sqrt k.
\]
In scaled coordinates, the exact likelihood contrast is
\[
 Q_k(t)=\frac12\|t\|^2+\frac k2\|g_x(t/\sqrt k)\|^2
              -k\langle e,g_x(t/\sqrt k)\rangle.
\]
Uniformly on this event, $Q_k(t)\ge\|t\|^2/4$ for $\|t\|<r\sqrt k$, and
$\sup_{\|t\|\le L}|Q_k(t)-\|t\|^2/2|\le C_L(k^{-1}+b_k/\sqrt k)\to0$.
Outside the chart, $d_w=\|w-x\|\ge\delta$ and $\|e\|\le\delta/4$ give contrast at least $k(d_w^2-2\|e\|d_w)/2\ge k\delta^2/4$.

Removing the common likelihood factor and scaling by $k^{d/2}$, the local normalizer is
\[
 L_k=\int_{B_{r\sqrt k}}e^{-Q_k(t)}p(h_x(t/\sqrt k))J_x(t/\sqrt k)\,dt.
\]
The integrand is bounded by $Ce^{-\|t\|^2/4}$; integration on $B_1$ gives $L_k\ge c'_a>0$. The outside-chart part is at most $k^{d/2}e^{-k\delta^2/4}$. On bounded $t$-sets, $p(h_x(t/\sqrt k))/p(x)\to1$ and $J_x(t/\sqrt k)\to1$ uniformly. Dominated convergence, using $(1+\|t\|^s)Ce^{-\|t\|^2/4}$ for each fixed degree $s$, yields
\[
 L_k/p(x)\to(2\pi)^{d/2},\qquad
 \frac{\int P(t)e^{-Q_k(t)}p(h_x(t/\sqrt k))J_x(t/\sqrt k)\,dt}{L_k}
 \to\E P(G).
\]
The discarded mass is at most $(c'_a)^{-1}k^{d/2}e^{-k\delta^2/4}$, so it remains negligible after any fixed polynomial scaling. The same envelope bounds all needed absolute moments; expansion in finitely many monomials covers the coefficient-continuous families.

All limits are uniform on the buffered event. Its complement has probability at most $1-\pi(K_a)+\Pr(\|\varepsilon_0\|>b_k)$. Taking $k\to\infty$ and then $a\to\infty$ proves convergence under the full Bayes law, including priors that vanish at their support boundary.
\end{proof}

\begin{lemma}[Posterior covariance on a regular patch]\label{lem:covM}
Choose the buffered balls of Lemma~\ref{lem:laplaceM} inside the regular patch $U_{\rm reg}$ above, fix one such prior, and let $C_k=\Cov(V\mid Z_0)$. There is $c>0$, depending on $M,q$ and the chosen buffered regular patch, such that under the joint law $V\sim\pi$, $Z_0\mid V$,
\[
\Pr\{\lambda_{D_q}(C_k)\ge ck^{-q}\}\longrightarrow1,
\]
with eigenvalues in decreasing order.
\end{lemma}
\begin{proof}
Put $W_j(x)=V_j(x)\ominus V_{j-1}(x)$. On a smaller regular patch containing $\overline U_1$ choose smooth orthonormal frames $B_j(x)$ for each nonzero $W_j$ and concatenate them as $B(x)$. The chart family of Lemma~\ref{lem:laplaceM} has uniformly bounded derivatives through every fixed order. Projection to $W_j$ annihilates Taylor orders below $j$. On the local chart,
\[
 k^{j/2}B_j(x)^T(V-x)=H_{j,x}(T)+R_{j,k},\qquad
 \|R_{j,k}\|\le Ck^{-1/2}\|T\|^{j+1},
\]
where $H_{j,x}$ consists of homogeneous degree-$j$ polynomials. The bound on posterior moments of degree $2j+2$ gives $\E[\|R_{j,k}\|^2\mid Z_0]=o_P(1)$ on the local chart. Outside it, $V,x$ lie in fixed compact sets, so the squared scaled feature is bounded by $Ck^j$; the final conclusion of Lemma~\ref{lem:laplaceM} makes its conditional contribution $o_P(1)$. Thus the concatenated scaled coordinates equal the concatenated polynomials plus $o_{L^2(\pi(\cdot\mid Z_0))}(1)$ in probability. Their conditional second moments remain $O_P(1)$. Conditional Cauchy--Schwarz and the joint polynomial-moment limits consequently give, in operator norm,
\[
 \begin{gathered}
 S_kB(x)^TC_kB(x)S_k-\Gamma(x)\longrightarrow0
 \quad\text{in probability},\\
 \Gamma(x)=\Cov((H_{j,x}(G))_{j=1}^q),\quad G\sim N(0,I_d),
 \end{gathered}
\]
where $S_k$ scales block $W_j$ by $k^{j/2}$ and $x=\widehat v$.

This matrix $\Gamma(x)$ is positive definite. A zero-variance linear combination is a polynomial constant on all of $\R^d$, since the Gaussian has full support. It has no constant term, so it vanishes identically. Distinct homogeneous degrees cannot cancel. Within degree $j$, a vector in $W_j$ annihilating every order-$j$ derivative already annihilates $V_{j-1}$ and is thus both in and orthogonal to $V_j$; it is zero.

Continuity on the compact regular set $\overline U_1$ gives $\inf_{x\in\overline U_1}\lambda_{\min}\Gamma(x)=2c>0$. The pilot projection lies there with probability tending to one because $K\Subset U_0$. Therefore with probability tending to one,
\[
 S_kB(x)^TC_kB(x)S_k\succeq cI,\quad
 B(x)^TC_kB(x)\succeq cS_k^{-2}\succeq ck^{-q}I.
\]
Compression interlacing proves the ambient eigenvalue claim.
\end{proof}

\paragraph{Minimax lower bound.}
For the fixed prior from Lemma~\ref{lem:covM}, conditional affine square completion, including the offset and independent randomization, gives
\[
\inf_{A,b}\E_\pi\|A(Z_0,\omega)Z_1+b(Z_0,\omega)-V\|^2
=\E\tr\{C_k(I+(n-k)C_k)^{-1}\}.
\]
This Bayes risk lower-bounds minimax risk. On the covariance event its first $D_q$ eigenvalues contribute at least
\[
\frac{D_q}{n-k}\frac{(n-k)ck^{-q}}{1+(n-k)ck^{-q}}.
\]
The event probability tends to one, $(n-k)/k^q\to\infty$ and $n/(n-k)\to1$. Hence the normalized lower limit is $D_q$, matching \eqref{eq:upperM} and proving the theorem.

\subsection{Proof of the critical curvature law}\label{app:criticalproof}
The argument refines the first two derivative layers. We first expand the attaining rule into tangent noise, centered quadratic normal error and a uniform remainder. We then derive the posterior covariance at the same scales and optimize its normal block. Both calculations give the resolvent in Theorem~\ref{thm:criticalmain}, including singular curvature.

Use the notation and attaining rule of Theorem~\ref{thm:criticalmain}, with $r=n-k$ and $A_p=P_p+B_p$. For a standard tangent Gaussian $G_x$, Wick's formula \citep{isserlis1918moments} gives
\begin{equation}\label{criticalproof:eq:wick}
 \E\mathrm{II}_x(G_x,G_x)=H_x,\qquad
 \Cov\bigl(\tfrac12\mathrm{II}_x(G_x,G_x)\bigr)=K_x.
\end{equation}
The tensors and their derivatives are bounded on the fixed compact manifold; $K_x$ may change rank. We prove the uniform pointwise risk claimed in the theorem and then its minimax lower bound.

\subsubsection{Uniform frequentist upper bound}
Compactness gives a Borel nearest selection; in a fixed tubular neighborhood it is the unique smooth nearest projection. The resulting $A_p$ and offset $(I-A_p)\mu_p$ are Borel, even at rank changes of $K$. Moreover $0\preceq A_p\preceq I$, since $P_pB_p=0$ and the eigenvalues of $B_p$ lie in $[0,1)$.

Fix a sufficiently small tubular radius $\rho>0$. On $\|\varepsilon_0\|\le\rho\sqrt k$, after reducing $\rho$ if needed, $p,v$ lie in a graph chart centered at $p$ with uniform inverse bounds. The nearest inequality gives $\|p-v\|\le2\|\varepsilon_0\|/\sqrt k$. Smoothness of nearest projection, with derivative $P_v$ on the manifold, gives
\begin{equation}\label{criticalproof:eq:projection}
 p-v=k^{-1/2}P_v\varepsilon_0+O(\|\varepsilon_0\|^2/k),\qquad
 \|P_p-P_v\|\le C\|\varepsilon_0\|/\sqrt k.
\end{equation}
The constants are uniform in $v$ by a finite compact atlas. Define $\alpha=\sqrt k P_p(v-p)\in T_pM$. Then $\|\alpha\|\le2\|\varepsilon_0\|$ and
\[
 \|\alpha+P_v\varepsilon_0\|\le C\|\varepsilon_0\|^2/\sqrt k.
\]
The graph representation with tangent coordinate $\alpha/\sqrt k$ yields
\[
 v-p=\frac \alpha{\sqrt k}+\frac1{2k}\mathrm{II}_p(\alpha,\alpha)+R,
 \qquad\|R\|\le C\|\varepsilon_0\|^3/k^{3/2}.
\]
Because $(I-A_p)\alpha=0$,
\begin{equation}\label{criticalproof:eq:biasexp}
 k(I-A_p)(\mu_p-v)
 =\tfrac12(I-B_p)\{H_p-\mathrm{II}_p(\alpha,\alpha)\}+O(\|\varepsilon_0\|^3/\sqrt k).
\end{equation}
Here $I-B_p$ can be used since both $H_p$ and $\mathrm{II}_p(\alpha,\alpha)$ are normal.

Write $B_v^\tau=\tau K_v(I+\tau K_v)^{-1}$. The map $(t,K)\mapsto tK(I+tK)^{-1}$ is Lipschitz on a bounded set of positive semidefinite $K$ and a compact interval about $\tau$; this follows from the resolvent identity and $\|(I+tK)^{-1}\|\le1$. Consequently the right side of \eqref{criticalproof:eq:biasexp} converges in $L^2$, uniformly in $v$, to
\[
 W_v=\tfrac12(I-B_v^\tau)\{H_v-\mathrm{II}_v(P_v\varepsilon_0,P_v\varepsilon_0)\}.
\]
The differences of $H$ and $B$ are bounded by $C\|\varepsilon_0\|/\sqrt k+o(1)$; the difference of the quadratic tensors is bounded by $C(\|\varepsilon_0\|^3/\sqrt k+\|\varepsilon_0\|^4/k)$. All required Gaussian moments are finite for fixed $N$. On the complementary event, $\|(I-A_p)(\mu_p-v)\|$ is at most $\operatorname{diam}(M)+C/k$, hence its squared scaled contribution is $O(k^2e^{-ck})$. Polynomial Gaussian tails also remove the corresponding contribution of $W_v$. This justifies the stated uniform $L^2$ convergence without conditioning away rare errors.

Equation~\eqref{criticalproof:eq:wick} implies
\[
 \E\|W_v\|^2=\tr\{(I-B_v^\tau)^2K_v\}.
\]
Conditional on the pilot, the exact main-noise risk is
\[
 \|(I-A_p)(\mu_p-v)\|^2+\frac1r\tr A_p^2,
 \qquad \tr A_p^2=d+\tr B_p^2.
\]
Uniform continuity, Gaussian localization and boundedness give $\E\tr B_p^2\to\tr((B_v^\tau)^2)$ uniformly. Since $n/r\to1$ and $n/k^2\to\tau$, the normalized risk tends uniformly to
\[
 d+\tr((B_v^\tau)^2)+\tau\tr\{(I-B_v^\tau)^2K_v\}
 =d+\tr\{\tau K_v(I+\tau K_v)^{-1}\}.
\]
The final identity follows on each eigenvalue $s=\tau\lambda\ge0$ from $(s/(1+s))^2+s/(1+s)^2=s/(1+s)$. This proves the pointwise assertion and the minimax upper bound in Theorem~\ref{thm:criticalmain}. The maximum exists by continuity on compact $M$.

\subsubsection{Posterior covariance at the critical scale}
Choose the buffered prior and local coordinates of Lemma~\ref{lem:laplaceM}, writing $p$ for the pilot projection. Smooth tangent and normal frames exist on a smaller chart. The lemma supplies all fixed polynomial moments and power-weighted tail bounds used below.

\begin{lemma}[Scaled tangent and normal covariance]\label{criticalproof:lem:cov}
For this buffered prior, let $C_k=\Cov(V\mid Z_0)$, and express it in orthonormal tangent and normal frames at $p$. Writing its blocks as $C_{TT},C_{TN},C_{NN}$, we have
\[
 kC_{TT}\to I_d,\qquad k^{3/2}C_{TN}\to0,\qquad k^2C_{NN}-K_p^{\rm nor}\to0
\]
in probability. Here $K_p^{\rm nor}$ is the normal-coordinate representation of $K_p$; it may be singular.
\end{lemma}
\begin{proof}
Inside the chart the tangent coordinate of $V-p$ is exactly $T/\sqrt k$, while its normal coordinate is
\[
 \frac1{2k}\mathrm{II}_p(E_pT,E_pT)+O(\|T\|^3/k^{3/2}).
\]
Lemma~\ref{lem:laplaceM} through degree six makes the scaled remainder $o_{L^2(\pi(\cdot\mid Z_0))}(1)$ in probability. Outside-chart contributions are negligible after multiplying squared coordinate bounds by $k^2$, since $M$ is compact and the posterior tail beats every fixed power. Conditional Cauchy--Schwarz then permits replacing the coordinates by their linear and quadratic polynomials. Gaussian second and fourth moments yield $I_d$ and $K_p^{\rm nor}$, and the centered linear/quadratic covariance vanishes by odd Gaussian moments. Smooth coefficients on the buffered compact patch give the required uniformity. No inverse of $K_p$ is used.
\end{proof}

\begin{lemma}[Resolvent limit with a singular normal block]\label{criticalproof:lem:resolvent}
For the preceding covariance and $r/k^2\to\tau$, under the joint law,
\[
 \tr\{rC_k(I+rC_k)^{-1}\}
 -d-\tr\{\tau K_V(I+\tau K_V)^{-1}\}\longrightarrow0
\]
in probability and in $L^1$.
\end{lemma}
\begin{proof}
In the moving orthonormal frames put $L=I+rC_{TT}$, $D=rC_{TN}$, $F=I+rC_{NN}$. Then
\[
 L/k\to\tau I_d,\quad D=\sqrt{k}\,o_P(1),\quad F=I+\tau K_p^{\rm nor}+o_P(1).
\]
Thus $L^{-1}=O_P(k^{-1})$ and $D^TL^{-1}D=o_P(1)$. The Schur complement $S=F-D^TL^{-1}D$ converges to $I+\tau K_p^{\rm nor}$ in the sense that their difference vanishes. Its inverse differs by $o_P(1)$ from $(I+\tau K_p^{\rm nor})^{-1}$, whose norm is at most one. For example restrict to events where the error is below $1/2$, apply the resolvent identity there, and exhaust their probability. Block inversion gives lower-right block $S^{-1}$ and upper-left block $L^{-1}+L^{-1}DS^{-1}D^TL^{-1}$, whose trace tends to zero. Since $\tr\{rC(I+rC)^{-1}\}=N-\tr(I+rC)^{-1}$, the claimed limit follows. Smoothness and $p-V\to0$ replace $K_p$ by $K_V$. Both trace functionals lie in $[0,N]$, so convergence in probability implies $L^1$ convergence by boundedness.
\end{proof}

\subsubsection{Full-class minimax lower bound and consequences}
Given $Z_0$, affine square completion under the prior gives minimum conditional risk
\[
 \tr\{C_k(I+rC_k)^{-1}\}.
\]
This covers arbitrary coefficients and offsets. Independent randomization cannot reduce the conditional quadratic minimum. The corresponding Bayes risk lower-bounds the supremum risk of every admissible estimator. Lemma~\ref{criticalproof:lem:resolvent} and $n/r\to1$ therefore imply
\[
 \liminf nR_M(k,r)\ge d+\int\tr\{\tau K_v(I+\tau K_v)^{-1}\}\,\pi(dv).
\]
Let $v_*$ maximize the continuous trace functional. For each $\epsilon>0$ choose a coordinate neighborhood where its value is at least its maximum minus $\epsilon$, and place a smooth compactly supported probability density inside that neighborhood. The preceding covariance and resolvent arguments apply there, without requiring constant second-order rank. First take the statistical limit for this fixed prior, then let $\epsilon\downarrow0$. This proves the lower bound in Theorem~\ref{thm:criticalmain}.

\paragraph{Endpoint limits and sphere.}
Since $\operatorname{range}K_x$ is the span of the second fundamental form, $\dim V_2(x)=d+\operatorname{rank}K_x$. Uniform boundedness of $K$ gives $F_M(\tau)\to d$ as $\tau\downarrow0$; the rank upper bound and any maximal-rank point give $F_M(\tau)\to D_2$ as $\tau\uparrow\infty$. These limits follow the critical limit at each fixed $\tau$. On a radius-$R_{\rm sph}$ sphere, $K=d\nu\nu^T/(2R_{\rm sph}^2)$, hence $F_M(\tau)=d+\tau d/(2R_{\rm sph}^2+\tau d)$.

\subsection{Quadratic-readout risk}\label{app:quadratic}
The quadratic term reconstructs the normal displacement that an affine main readout must estimate or suppress. We separate the remaining cubic geometric error from the noise introduced by this reconstruction. Their risk orders give the sufficient pilot budget in Section~\ref{sec:quadratic}.

In the same fixed-manifold model, use the quadratic readout \eqref{eq:quadraticreadout}, denoted $\widehat x_2$, with pilot projection $p$ and $r=n-k$. Write the true target as $x$, $Z_0=x+G_0/\sqrt k$, $Z_1=x+G_1/\sqrt r$ for independent standard Gaussian $G_i$, and $v=P_p(Z_1-p)$, $Q_p=I-P_p$.

\begin{theorem}[Uniform quadratic-readout upper bound]\label{prop:quadratic}
There exist $C,c>0$, depending only on fixed $M,N$, such that
\[
 \sup_{x\in M}\E_x\|\widehat x_2-x\|^2
 \le \frac d r+\frac C{k^3}+\frac C{rk}+\frac C{r^2}+Ce^{-ck}.
\]
Consequently, if $k\to\infty$, $k/n\to0$ and $n/k^3\to0$, then
\[
 n\sup_{x\in M}\E_x\|\widehat x_2-x\|^2\longrightarrow d.
\]
In particular this holds at $n/k^2\to\tau\in(0,\infty)$, where Theorem~\ref{thm:criticalmain} gives the affine-after-pilot constant $d+\max_x\tr[\tau K_x(I+\tau K_x)^{-1}]$. This is strictly larger than $d$ when $K_x\ne0$ at some point. The affine lower bound is imported from that theorem.
\end{theorem}

\subsubsection{Exact conditional risk and uniform remainder}
Compact embeddedness supplies a positive tubular radius, uniformly bounded derivatives of local normal graphs through order three, and uniformly bounded $\mathrm{II}$. A measurable nearest-point selection exists by the compact argmin correspondence. The geometric tensors are smooth on $M$, so the displayed rule is Borel.

For every realization of the pilot put $u=P_p(x-p)$ and
\[
 e_p(x)=Q_p(x-p)-\tfrac12\mathrm{II}_p(u,u).
\]
Conditionally on the pilot, $v=u+\eta$, where $\eta\sim N(0,P_p/r)$ is independent of it. The error decomposes into the orthogonal tangent part $\eta$ and normal part
\[
 -e_p(x)+\mathrm{II}_p(u,\eta)
 +\tfrac12\{\mathrm{II}_p(\eta,\eta)-H_p/r\}.
\]
The linear and centered quadratic Gaussian terms have zero means and zero cross covariance by odd Gaussian moments. Wick's identity therefore gives the exact conditional risk
\[
 \E[\|\widehat x_2-x\|^2\mid Z_0]
 =\frac d r+\|e_p(x)\|^2
 +\frac1r\sum_i\|\mathrm{II}_p(u,e_i)\|^2
 +\frac1{2r^2}\sum_{i,j}\|\mathrm{II}_p(e_i,e_j)\|^2.
\]
The sums are basis independent.

By the nearest-point property, $\|x-p\|\le2\|Z_0-x\|=2\|G_0\|/\sqrt k$ even when the projection is not unique. Hence $\E\|u\|^2\le4N/k$ and $\E\|x-p\|^6\le C/k^3$, uniformly in $x$. On $\|x-p\|$ less than a sufficiently small fixed radius, the normal graph at $p$ gives $\|e_p(x)\|\le C\|u\|^3\le C\|x-p\|^3$. On the complement $e_p(x)$ is uniformly bounded, since $p,x\in M$ and $\mathrm{II}$ is bounded. The nearest-point inequality and a fixed-dimensional Gaussian tail bound make that complement's probability at most $Ce^{-ck}$. Therefore
\[
 \E\|e_p(x)\|^2\le C/k^3+Ce^{-ck}.
\]
Substituting into the conditional identity proves the finite upper bound. Its leading lower inequality is also immediate from the exact identity: risk is at least $d/r$. Under the stated limits $n/r\to1$, and each remaining normalized upper term vanishes. If the noise-mean correction is omitted, replace $-e_p(x)$ by $-e_p(x)+H_p/(2r)$; Young's inequality retains the same stated upper order.

\paragraph{Using the full aggregate.}
Replacing $Z_1$ by $\bar Z=(kZ_0+rZ_1)/n$ preserves the limit. To see this, let $F_p$ denote the quadratic map and $\Delta=\bar Z-Z_1$. Gaussian moments give $\E\|\Delta\|^{2j}\le C_j\{k/(nr)\}^j$ for $j=1,2$, while $\E\|P_p(Z_1-p)\|^4\le C(k^{-2}+r^{-2})$. The quadratic difference identity yields $\E\|F_p(\bar Z)-F_p(Z_1)\|^2\le Ck/(nr)=o(n^{-1})$. Cauchy--Schwarz then preserves normalized risk. Omitting the uniformly $O(r^{-1})$ correction $H_p/(2r)$ also preserves the limit.

\subsubsection{Unrestricted lower bound}
The unrestricted benchmark follows from the multivariate van Trees inequality \citep[Section 4]{gill1995vantrees}. In a normal graph $x(u)=x_0+Eu+g(u)$, take $E^TE=I_d$, $E^Tg=0$ and $\|Dg(u)\|\le C\epsilon$ on a ball of radius $\epsilon$. Choose a smooth interior prior with finite Fisher matrix $J_\pi$ and zero boundary terms. Projection onto $E$ contracts ambient squared error, and the two independent observation precisions sum to $n$. Applying the inequality to the chart coordinate gives
\[
 \E\|\widehat x-x(u)\|^2
 \ge\tr[(n\E[I_d+Dg(u)^TDg(u)]+J_\pi)^{-1}]
 \ge\frac{d}{n(1+C\epsilon^2)+\|J_\pi\|}.
\]
Letting $n\to\infty$ and then $\epsilon\downarrow0$ gives the normalized lower bound $d$, attained by the quadratic rule under its pilot conditions.

\section{Learning and uncertainty in the geometry}\label{app:geometrylearning}
Source noise perturbs the fitted geometry, while model error adds signal outside the nominal manifold. Both can increase the risk in normal directions.
\subsection{Learning the coefficient manifold}\label{app:learnedquadratic}
The upper bound separates target noise from source-estimation error, controlling their dependence through the learned geometry. The lower bound perturbs the embedding in normal directions while allowing target motion in tangent directions. The resulting information bound identifies source prediction leverage as the additional leading risk.

Use the source and target experiment, coefficient class $\mathcal K$, guarded readout and assumptions of Theorem~\ref{thm:learnedquadratic}. Here $p=D$ denotes feature dimension, $r=n-k$, and $Z_i=Bf+G_i/\sqrt{n_i}$ with $n_0=k,n_1=r$ and independent standard Gaussian $G_i$. Let $M_W=W\mathcal F$ and $p_0=W\widehat f$; write $P_0,\mathrm{II}_0,H_0$ for its learned tensors at $p_0$. Write $\mathcal G=\{\|W\|_F\le2L,\sigma_{\min}(W)\ge s/2\}$, $q$ for the quadratic output, and $\widehat\beta=r\widehat\nu/(1+r\widehat\nu)$. Thus $\widehat x=(1-\widehat\beta)q+\widehat\beta Z_1$ on $\mathcal G$, with fallback $Z_1$. Set $R^2=\max_{f\in\mathcal F}\|f\|^2$. We prove uniform pointwise convergence and the unrestricted minimax constant over $(B,f)\in\mathcal K\times\mathcal F$.

\subsubsection{Uniform expansion with estimated geometry}
For $W$ in the compact guarded class, the fixed feature atlas and the lower singular-value bound give uniform normal graphs through order three, locally Lipschitz tangent projectors and a common tube radius. Indeed tangent Gram inverses are uniformly bounded, while $\|W(f-g)\|\ge(s/2)\|f-g\|$ separates nonlocal branches. The parameter-dependent inverse-function theorem supplies the local derivative bounds. Compact minimization on $\mathcal F$ gives joint Borel selection of $p_0$.

Write $D=W-B$, $e_0=Df$, $y=Wf$, and let $P,Q$ be the true tangent and normal
projectors at $x=Bf$. Then
\[
 e_0\sim N(0,\nu(f)I_N),\qquad \nu(f)=\sigma_s^2\|f\|^2/m,
\]
independently of the target noises. Nearest projection and inverse stability give
\[
 \|p_0-y\|\le2(\|G_0\|/\sqrt k+\|e_0\|),\qquad
 \|\widehat f-f\|\le(2/s)\|p_0-y\|.
\]
Thus, for every fixed $a\ge1$,
\[
 \E[1_{\mathcal G}\{\|p_0-y\|^a+\|\widehat f-f\|^a
                         +\|P_0-P\|^a\}]
 \le C_a(k^{-a/2}+m^{-a/2}).                         \tag{LG.1}
\]
Let $\mathcal L=\{\|G_0\|/\sqrt k+\|e_0\|\le c_\rho\}$, where the fixed
$c_\rho$ is small enough for these charts. On $\mathcal G\cap\mathcal L$,
$\|P_0-P\|\le C(\|D\|_F+\|\widehat f-f\|)$.
Gaussian tails bound chart failure by $C(e^{-ck}+e^{-cm})$ and guard rejection
by $Ce^{-cm}$, uniformly. The latter follows because
$\|D\|_F\le\min(L,s/2)$ implies the guard.

Set $u=P_0(x-p_0)$ and
$e=Q_0(x-p_0)-\mathrm{II}_0(u,u)/2$, where $Q_0=I-P_0$.
The exact decomposition
\begin{align*}
 e+Qe_0={}&Q_0(y-p_0)-\tfrac12\mathrm{II}_0(P_0(y-p_0),P_0(y-p_0))\\
 &+(Q-Q_0)e_0+\mathrm{II}_0(P_0(y-p_0),P_0e_0)
                    -\tfrac12\mathrm{II}_0(P_0e_0,P_0e_0)
\end{align*}
retains the dependence of source error and learned geometry. The first term is
$O(\|y-p_0\|^3)$ in a common graph. Equation (LG.1), Gaussian moments and
Cauchy--Schwarz bound each mixed term without independence assumptions. For
example, the squared projector/source product is bounded by
$C(k^{-1}+m^{-1})m^{-1}$. Consequently
\[
 \E[1_{\mathcal G}\|e+Qe_0\|^2]
 \le C\{k^{-3}+(km)^{-1}+m^{-2}+e^{-ck}+e^{-cm}\}.       \tag{LG.2}
\]
The four terms above have squared orders $k^{-3}+m^{-3}$,
$(k^{-1}+m^{-1})m^{-1}$, $(k^{-1}+m^{-1})m^{-1}$, and $m^{-2}$.
On $\mathcal G\cap\mathcal L^c$, all geometric and source factors are bounded.
Main noise is independent of $\mathcal L$ and appears with degree at most two,
so its restricted moments contribute exponential tails. This proves (LG.2)
and the exceptional parts of the moment estimates below.

Conditionally on $(W,Z_0)$, put $\eta=P_0G_1/\sqrt r$. The exact identity is
\[
 q-x=\eta-e+\mathrm{II}_0(u,\eta)
          +\tfrac12\{\mathrm{II}_0(\eta,\eta)-H_0/r\}.
\]
It follows that $q-x=PG_1/\sqrt r+Qe_0+R_0$ on the guard, with
\begin{align*}
 \E[1_{\mathcal G}\|R_0\|^2]\le C\{&k^{-3}+(km)^{-1}+m^{-2}
 +(rk)^{-1}\\&+(rm)^{-1}+r^{-2}+e^{-ck}+e^{-cm}\}.       \tag{LG.3}
\end{align*}
The same calculation in $L^4$, using twelfth moments for the cubic graph
remainder and eighth moments for products, gives
\[
 \|1_{\mathcal G}R_0\|_{L^4}
 \le C\{k^{-3/2}+(km)^{-1/2}+m^{-1}+(rk)^{-1/2}
 +(rm)^{-1/2}+r^{-1}+e^{-ck}+e^{-cm}\}.                 \tag{LG.4}
\]
Constants in tail exponents may decrease between lines. The assumed rates
imply $m\ge c_0 n$, $r/n\to1$, and that (LG.3) is $o(n^{-1})$ and (LG.4) is
$o(n^{-1/2})$, uniformly.

\subsubsection{Estimated source-variance weight}
Let $\beta(f)=r\nu(f)/(1+r\nu(f))$. Compactness of $\mathcal F$, (LG.1), and
bounded $r\sigma_s^2/m$ imply
\[
 \|1_{\mathcal G}(\widehat\beta-\beta(f))\|_{L^4}
 \le C(k^{-1/2}+m^{-1/2}).
\]
By (LG.4), $\|1_{\mathcal G}(Z_1-q)\|_{L^4}=O(n^{-1/2})$.
H\"older's inequality therefore makes replacing $\widehat\beta$ by $\beta(f)$
an $o(n^{-1/2})$ change in $L^2$. 

The leading error is now
\[
 A=PG_1/\sqrt r+\beta(f)QG_1/\sqrt r+(1-\beta(f))Qe_0.
\]
Guard rejection contributes $o(n^{-1})$ to the squared difference from $A$,
using its Gaussian tail moments and the fallback $Z_1$. Globally
$\sup_{B,f}n\E\|\widehat x-x-A\|^2\to0$. Independence of the two leading
noises and orthogonal supports give
\[
 \E\|A\|^2=\frac d r+(N-d)\frac{\nu(f)}{1+r\nu(f)}.     \tag{LG.5}
\]
Its normalized value is uniformly bounded. Cauchy--Schwarz for the residual
cross term proves the asserted uniform risk law and its minimax upper bound.

\subsubsection{Unrestricted lower bound}
Select $f_0$ maximizing $\|f\|^2=R^2>0$ and an interior $B_0\in\mathcal K$.
The source identity design implies $R^2\ge p$, so the denominator below is
nonzero. Choose a local chart $f(u)$, $u\in\R^d$, such that $f(0)=f_0$ and
$B_0Df(0)=T_0$ is orthonormal. Let $U_0\in\R^{N\times(N-d)}$ be an
orthonormal true normal frame. Define
\[
 B(a)=B_0+U_0a f_0^T/R^2,\qquad F(u,a)=B(a)f(u).
\]
For a sufficiently small fixed parameter ball all coefficients stay inside
$\mathcal K$. At zero, $O_0:=DF(0)=[T_0,U_0]$ is orthogonal. Smoothness on a fixed
compact local neighborhood bounds $D^2F$. Integrating this derivative along
line segments gives
\[
 \sup_{\|(u,a)\|\le\epsilon}\|DF(u,a)-O_0\|_{\mathrm{op}}\le C\epsilon.
\]
In particular $DF^TDF=I_N+O(\epsilon)$ uniformly.
Source observations depend only on $a$, with exact information
$\operatorname{diag}(0_d,\nu_0^{-1}I_{N-d})$,
where $\nu_0=\sigma_s^2R^2/m$. The target blocks contribute $nDF^TDF$.

Apply the multivariate van Trees inequality for the target function $F$ \citep[Section 4]{gill1995vantrees}, using a smooth interior prior with finite Fisher matrix $J_\pi$. The Gaussian likelihood is smooth on the compact parameter ball and the prior vanishes at its boundary. With
\[
 J=\E_\pi DF,\qquad
 I=n\E_\pi DF^TDF
       +\operatorname{diag}(0_d,\nu_0^{-1}I_{N-d})+J_\pi,
\]
the Bayes risk is at least $\tr(JI^{-1}J^T)$, also for randomized estimators after conditioning on their independent seed.
The direct derivative bound gives $\|J-O_0\|_{\mathrm{op}}\le C\epsilon$,
so $\sigma_{\min}(J)\ge1-C\epsilon$ and
$J^TJ\succeq(1-C'\epsilon)I_N$ for small $\epsilon$.
Matrix order, with constants renamed, gives
\[
 \tr(JI^{-1}J^T)\ge(1-C\epsilon)\left\{
 \frac d{n(1+C\epsilon)+\|J_\pi\|}
 +\frac{N-d}{n(1+C\epsilon)+\nu_0^{-1}+\|J_\pi\|}\right\}. \tag{LG.6}
\]
First let $n\to\infty$ with this prior fixed, then $\epsilon\downarrow0$.
For $\gamma>0$ the limit lower bound is the claimed constant; for $\gamma=0$
the first term gives $d$. The admissible local subfamily lower-bounds unrestricted
minimax risk over the full model, completing the proof.

\paragraph{Finite pilot search.}\label{app:finitegrid}
Use the model, guard $\mathcal G$, and assumptions of Appendix~\ref{app:learnedquadratic}.
Let $\mathcal F_k\subset\mathcal F$ be a deterministic finite Euclidean $h_k$-net, with $h_k\le C_0 k^{-1/2}$. Select the first minimizer of $\|Wg-Z_0\|$ over $g\in\mathcal F_k$ in a fixed order, denoted $g_k$. Set $\widehat f=g_k$, or use any Borel $\widehat f\in\mathcal F$ satisfying
\[
 \|W\widehat f-Z_0\|\le\|Wg_k-Z_0\|.
\]
Evaluate the exact learned tangent and second fundamental form at $p_0=W\widehat f$ and otherwise use the same guarded quadratic rule and estimated source-variance weight.
The finite-search rule has the same limit. Choose $g\in\mathcal F_k$ with $\|g-f\|\le h_k$. On $\mathcal G$, write $y=Wf$, $e_0=(W-B)f$ and $a=\|G_0\|/\sqrt{k}+\|e_0\|$. Finite minimization and $\|W\|_{\rm op}\le2L$ give
\[
 \begin{aligned}
 \|p_0-y\|&\le\|p_0-Z_0\|+\|Z_0-y\|
 \le\|Wg-Z_0\|+\|Z_0-y\|\le2a+2Lh_k,\\
 \|\widehat f-f\|&\le(2/s)\|p_0-y\|.
 \end{aligned}
\]
Thus moments of order $a'$ are $O(k^{-a'/2}+m^{-a'/2})$. For large $k$, the deterministic net error lies within half the common chart radius, leaving exceptional probability $C(e^{-ck}+e^{-cm})$.

Appendix~\ref{app:learnedquadratic} uses nearest-point optimality only for this localization step. Its graph expansion holds for any two nearby points on $W\mathcal F$, and its conditional Gaussian calculation for any source/pilot-measurable $p_0$. The source-error products, estimated-weight remainder and guard fallback therefore retain their bounds and leading risk. The unchanged experiment gives the same lower bound. A finite smooth atlas gives $O(h^{-d})=O(k^{d/2})$ net points; a fixed tie order makes the minimizer Borel. Appendix~\ref{app:learnedstatistics} specifies the grid used in the experiments.

\paragraph{Positive-definite source designs.}\label{app:sourcedesign}
Keep the coefficient class and target experiment of Theorem~\ref{thm:learnedquadratic}, but let the known source features satisfy $m^{-1}\sum_j f_jf_j^T=\Sigma\succ0$ for a fixed matrix $\Sigma$. Source least squares gives
\[
 W=B+\frac{\sigma_s}{\sqrt m}E\Sigma^{-1/2},\qquad
 \ell_\Sigma(f)=f^T\Sigma^{-1}f,\qquad
 \widehat\nu=\frac{\sigma_s^2}{m}\ell_\Sigma(\widehat f).
\]
Use the original observable regularity guard, quadratic rule, and weight with this $\widehat\nu$.
Under the rates of Theorem~\ref{thm:learnedquadratic}, the resulting uniform risk law is
\[
 n\E\|\widehat x-Bf\|^2
 =d+(N-d)\frac{\gamma\ell_\Sigma(f)}{1+\gamma\ell_\Sigma(f)}+o(1).
\]
The unrestricted minimax constant replaces $\ell_\Sigma(f)$ by its maximum over $\mathcal F$. This holds for a fixed positive-definite design, uniformly over finitely many such designs, and for the finite-search implementation. To obtain the upper bound, substitute $e_0\sim N(0,\sigma_s^2\ell_\Sigma(f)I_N/m)$ into (LG.1)--(LG.5). Fixed positive definiteness preserves the moment and guard bounds, and $\ell_\Sigma$ is Lipschitz on compact $\mathcal F$, preserving the estimated-weight argument.

For the lower bound choose a maximizer $f_0$, put $\ell_0=\ell_\Sigma(f_0)$ and $b=\Sigma^{-1}f_0/\ell_0$, and use the local family $B(a)=B_0+U_0ab^T$ at an interior $B_0$. Since $b^Tf_0=1$, the target derivative is still $[T_0,U_0]$, while the normal source information is
\[
 (m/\sigma_s^2)b^T\Sigma b\,I_{N-d}
 =m/(\sigma_s^2\ell_0)\,I_{N-d}.
\]
The family stays in $\mathcal K$ on a small fixed neighborhood, so the same van Trees argument (LG.6) applies with $\nu_0=\sigma_s^2\ell_0/m$.

Minimizing this worst limiting risk at fixed source cost is therefore the classical maximum-leverage design problem \citep{kiefer1960equivalence}.

\subsection{Proof for local normal model error}\label{app:robustproof}
Normal uncertainty changes the critical prediction problem by adding an unknown offset to curvature error. A finite-dimensional covariance game determines the optimal normal weights. We then use the same solution in a uniform frequentist upper bound and a local-prior lower bound.

Use the fixed manifold and curvature notation of Section~\ref{sec:critical}. For $\varrho\ge0$, define
\[
 \mathcal M_{n,\varrho}=\{x+u/\sqrt n:x\in M,\ u\perp T_xM,\ \|u\|\le\varrho\}.
\]
Let $R_{M,\varrho}(k,r)$ be the pilot-affine minimax risk over this set under the same independent Gaussian blocks, with $r=n-k$. The nominal manifold and uncertainty radius are known; the normal displacement is unknown. Write $h=N-d\ge1$.

For $t>0$ let $\lambda_1(x),\ldots,\lambda_h(x)\ge0$ be the normal eigenvalues of $K_x$. If $\varrho>0$, let $c_x(t,\varrho)>0$ be the unique solution of
\begin{equation}\label{robustproof:eq:water}
 \sum_{j=1}^h(c_x-t\lambda_j(x))_+=\varrho^2.
\end{equation}
For $\varrho=0$ set $c_x(t,0)=0$. Define normal operators, in any orthonormal eigenbasis of $K_x$,
\[
 S_x^*=\operatorname{diag}((c_x-t\lambda_j)_+),\quad
 T_x^*=tK_x+S_x^*,\quad B_x^*=T_x^*(I+T_x^*)^{-1}.
\]
All are zero on the tangent space. The definitions are basis independent at repeated eigenvalues. Set
\[
 F_{M,\varrho}(\tau)=d+\max_{x\in M}\sum_{j=1}^h
 \frac{\max\{\tau\lambda_j(x),c_x(\tau,\varrho)\}}{1+\max\{\tau\lambda_j(x),c_x(\tau,\varrho)\}}.
\]
\begin{theorem}\label{robustproof:thm:robust}\label{thm:robustmain}
For fixed $M,N,\varrho$ and $\tau\in(0,\infty)$, as $k\to\infty$ with $n/k^2\to\tau$,
\[
 nR_{M,\varrho}(k,n-k)\longrightarrow F_{M,\varrho}(\tau).
\]
An attaining rule uses a Borel nearest point $p$ of $Z_0$ on the nominal $M$, $t=r/k^2$, $\mu_p=p+H_p/(2k)$, and
\[
 \widehat v=\mu_p+(P_p+B_p^*(t,\varrho))(Z_1-\mu_p).
\]
No constant-curvature-rank assumption is imposed. For $\varrho=0$ this reduces to the base critical theorem. For fixed $\tau$, $F_{M,\varrho}(\tau)\to N$ as $\varrho\to\infty$, an iterated limit only.
\end{theorem}

\subsubsection{The normal covariance game}
For every finite-dimensional PSD matrix $T$, define $f(T)=\tr\{T(I+T)^{-1}\}$, where $I$ has the same dimension as $T$. Extending $T$ by zero to a larger space leaves $f(T)$ unchanged. For an $h\times h$ PSD matrix $L$, we have
\begin{equation}\label{robustproof:eq:game}
 \min_B\max_{\|u\|\le \varrho}\{\|B\|_F^2+\tr((I-B)L(I-B)^T)+\|(I-B)u\|^2\}
 =\max_{S\succeq0,\tr S\le \varrho^2} f(L+S).
\end{equation}
For any feasible covariance $S=\sum_j s_je_je_j^T$, a centered distribution in the radius-$\varrho$ ball places mass $s_j/(2\varrho^2)$ at $\pm\varrho e_j$ and the rest at zero. Its average risk lower-bounds the worst-offset risk. Affine square completion then gives $f(L+S)$, attained at $B=(L+S)(I+L+S)^{-1}$; this proves the lower inequality. For $\varrho=0$, take $S=0$.

Let $l_j$ be the eigenvalues of $L$ and choose $S^*=\operatorname{diag}((c-l_j)_+)$ with $\sum(c-l_j)_+=\varrho^2$. For $\varrho>0$, continuity and strict monotonicity above the smallest eigenvalue give a unique root. The function $f$ has gradient $(I+T)^{-2}$ and is concave: with $R=(I+T)^{-1}$, the second directional derivative of $\tr(I+T)^{-1}$ is $2\tr(RDRDR)\ge0$.

At $T^*=L+S^*$, every gradient eigenvalue is at most $(1+c)^{-2}$, with equality on the support of $S^*$. Thus
\[
 \tr\{(I+T^*)^{-2}(S-S^*)\}\le(1+c)^{-2}(\tr S-\varrho^2)\le0.
\]
Concavity proves that $S^*$ maximizes $f$. For $B^*=T^*(I+T^*)^{-1}$, $\|I-B^*\|_{\rm op}^2=(1+c)^{-2}$ and
\[
 \max_{\|u\|\le \varrho}\|(I-B^*)u\|^2
 =\varrho^2/(1+c)^2=\tr((I-B^*)S^*(I-B^*)^T).
\]
Consequently its worst-case objective equals $f(T^*)$, proving the other inequality and attainment. When $\varrho=0$, take $S^*=0$ and ordinary square completion.

For fixed $\varrho$, the water level and its spectral function are continuous, including at eigenvalue collisions. Thus the ambient contraction $B_x^*$ is uniformly continuous on compact $M$, even when curvature rank changes.

\subsubsection{Uniform upper bound}
For large $n$, the tubular-neighborhood theorem gives the unique representation $v=x+u/\sqrt n$. The projection expansion from Appendix~\ref{app:criticalproof} remains uniform over $\|u\|\le\varrho$:
\[
 \sqrt k(p-x)=P_x\varepsilon_0+o_{L^s}(1),\qquad s<\infty.
\]
The extra displacement has scaled size $O(\sqrt{k/n})=o(1)$; the tube complement still has exponentially small probability.

Apply the graph at $p$ to the nominal point $x$, exactly as in the base upper proof. The uniform graph remainder and uniform continuity of the contraction $B^*$ give
\begin{equation}\label{robustproof:eq:biaslimit}
 k(I-P_p-B_p^*)(\mu_p-v)
 \longrightarrow (I-B_x^*(\tau,\varrho))\left\{\tfrac12[H_x-\mathrm{II}_x(G_x,G_x)]-u/\sqrt\tau\right\}
\end{equation}
uniformly in $L^2$ over the compact normal-radius bundle, where $G_x=P_x\varepsilon_0$. The added term is $-(k/\sqrt n)(I-P_p-B_p^*)u$. Its tangent leakage vanishes because $P_xu=0$ and $P_p\to P_x$. Uniform continuity controls tensor replacement on $\|\varepsilon_0\|\le L$; Gaussian moments control the remainder, bounded after scaling by $C\|\varepsilon_0\|^3/\sqrt k$ plus vanishing bounded-offset terms. Take $k\to\infty$ before $L\to\infty$. The tube complement contributes $O(k^2e^{-ck})$.

The centered curvature term in \eqref{robustproof:eq:biaslimit} has zero mean and covariance $K_x$, so its cross term with deterministic $u$ vanishes. Conditional main noise has exact risk $\{d+\tr((B_p^*)^2)\}/r$. Since $n/r\to1$, the normalized frequentist risk converges uniformly to
\[
 d+\tr((B_x^*)^2)+\tau\tr((I-B_x^*)^2K_x)+\|(I-B_x^*)u\|^2.
\]
The game with $L=\tau K_x$ gives worst case $d+f(\tau K_x+S_x^*)$. Taking the maximum over $x$ proves the upper bound. This also proves the claimed rule is valid: all coefficients depend only on $Z_0$ and known geometry.

\subsubsection{Lower bound with normal uncertainty}
Fix a chart neighborhood and a smooth compactly supported probability density for a nominal $X\in M$ in that neighborhood. Choose a smooth orthonormal normal frame $\mathcal E_x:\R^h\to (T_xM)^\perp$ there. Let $U\in\R^h$ have a fixed finite centered distribution supported in $\|U\|\le \varrho$, covariance $S$. Independently of $X$, draw $U$ and put
\[
 V_n=X+\mathcal E_XU/\sqrt n.
\]
This is an admissible $n$-dependent prior on $\mathcal M_{n,\varrho}$.

Apply Lemma~\ref{lem:laplaceM} to this finite mixture. In its buffered graph coordinates $X=h_p(T/\sqrt k)$, the likelihood exponent for a normal atom $z$ changes by
\[
 \frac{k}{\sqrt n}\langle Z_0-X,\mathcal E_Xz\rangle-\frac{k}{2n}\|z\|^2.
\]
On bounded $T$ and $\|\varepsilon_0\|\le k^{1/8}$ this is uniformly $o(1)$, since $k/\sqrt n=O(1)$ and $\|Z_0-X\|=O(k^{-3/8})+O(\|T\|/\sqrt k)$. Over the chart, its bound $o(1)+C\sqrt{k/n}\|T\|$ is absorbed into the lemma's Gaussian envelope. Outside the chart it is $O(1)$ on the compact prior support, preserving exponential localization. The finite positive mixture weights preserve the buffered normalizer bound.

Consequently, conditionally on $Z_0$, $(T,U)$ converges in all fixed moments, in prior-predictive probability, to independent $G\sim N(0,I_d)$ and the original $U$. As in the lemma, exhaust prior-interior buffers after taking the statistical limit. Frame variation is $O(\|T\|/\sqrt k)$ and vanishes after multiplication by $k/\sqrt n=O(1)$.

Let $C_n=\Cov(V_n\mid Z_0)$, written in tangent and normal coordinates at $p$. The graph expansion and the preceding joint moment convergence give
\begin{equation}\label{robustproof:eq:blocks}
 k(C_n)_{TT}\to I_d,\qquad k^{3/2}(C_n)_{TN}\to0,\qquad
 k^2(C_n)_{NN}-K_p^{\rm nor}-S/\tau\to0
\end{equation}
in prior-predictive probability. The leading normal variable is $\mathrm{II}_p(G,G)/2+\mathcal E_pU/\sqrt\tau$; centering removes its mean $H_p/2$, and independence removes its mixed covariance. The leading tangent/normal cross covariance vanishes by odd Gaussian moments and $\E U=0$. The covariance $S$ in \eqref{robustproof:eq:blocks} is in the chosen normal frame.

The base Schur-complement proof therefore applies with the limiting normal matrix $\tau K_p^{\rm nor}+S$. It is PSD and may be singular. Hence
\[
 \tr\{rC_n(I+rC_n)^{-1}\}
 -d-f(\tau K_X+\mathcal E_XS\mathcal E_X^T)\to0
\]
in probability and expectation, using the universal bound $0\le\tr\{rC_n(I+rC_n)^{-1}\}\le N$. Conditional affine square completion lower-bounds $nR_{M,\varrho}$ by $(n/r)$ times this expectation, even for random coefficients, because the independent randomization cannot lower conditional Bayes risk.

Choose $x_*$ attaining the maximum of the continuous function $d+f(\tau K_x+S_x^*)$. For any $\epsilon>0$, place the nominal prior in a sufficiently small neighborhood of $x_*$ and choose $S$ equal to the maximizing $S_{x_*}^*$ in its normal frame. Realize $S$ by the finite radius-$\varrho$ distribution used in the game. Continuity of curvature and the frame ensures $d+f(\tau K_X+\mathcal E_XS\mathcal E_X^T)\ge F_{M,\varrho}(\tau)-\epsilon$ on that neighborhood. First take the statistical limit for this fixed prior, then $\epsilon\downarrow0$. This proves the lower bound and Theorem~\ref{robustproof:thm:robust}.

For the stated iterated large-$\varrho$ limit, all normal eigenvalues of $K$ are uniformly bounded. Equation~\eqref{robustproof:eq:water} forces $c_x(\tau,\varrho)\to\infty$ uniformly in $x$. Each of the $h$ fractions tends to one, so $F_{M,\varrho}(\tau)\to d+h=N$.

\section{Configuration gain and estimation error}\label{app:configuration}
\subsection{Configuration gain and the accuracy of a learned readout}\label{app:operatorgain}
Here the target and main observations may have a general joint distribution. Conditional square completion identifies the best rank-constrained matrix; comparing it with a matrix fixed across pilots gives the configuration gain. The estimation bound measures how much of that gain survives when conditional moments are learned.

Let $Z$ take values in a standard Borel space and let $X\in\mathbb R^q$, $U\in\mathbb R^d$ have finite second moments, with $q,d\ge1$. Write $m_X(Z)=\mathbb E[X\mid Z]$, $m_U(Z)=\mathbb E[U\mid Z]$, and assume $S(Z)=\operatorname{Cov}(U\mid Z)$ is positive definite almost surely. Define
\[
 C(Z)=\mathbb E[(X-m_X(Z))(U-m_U(Z))^\top\mid Z],\quad
 T(Z)=C(Z)S(Z)^{-1/2}.
\]
Write $V=\E\|X-m_X(Z)\|^2$, $\bar S=\E S(Z)$ and $\bar T=(\E C(Z))\bar S^{-1/2}$. Fix $1\le R\le\min(q,d)$ and let $A_R$ denote best rank-at-most-$R$ Frobenius approximation with deterministic Borel SVD tie breaking \citep{eckart1936approximation}. Use measurable moment versions, setting $S=I_d$ on exceptional null sets. The adaptive class contains all Borel predictors $b(Z)+B(Z)U$ with finite coefficients and $\operatorname{rank}B(Z)\le R$ almost surely. The fixed-main class requires constant $B$ but retains arbitrary $b(Z)$. Both allow an independent uniform random seed, with ranks holding jointly almost surely and risks averaging the seed.

Conditional reduced-rank regression \citep{izenman1975reduced} and Eckart--Young approximation give
\[
 R_{\rm ad}=V-\E\|T_R\|_F^2,\qquad
 R_{\rm fix}=V-\|\bar T_R\|_F^2,\qquad
 G_R=\E\|T_R\|_F^2-\|\bar T_R\|_F^2\ge0.
\]
Indeed, center $X,U$ conditionally on $Z$ and whiten the main residual by $S^{-1/2}$. The optimal slope is $T_RS^{-1/2}$; for a constant slope, integrate the centered moments first, giving $\bar T_R\bar S^{-1/2}$. Both classes retain the intercept $m_X-Bm_U$. Measurable SVD attains the optima, $\|T\|_F^2\le\tr\Cov(X\mid Z)$ ensures integrability, and conditioning on an independent seed leaves them unchanged. Nonnegativity follows by class inclusion.

The perturbation bound accounts for errors in both the intercept and slope. With exact means and $S$, take $\widehat C=\widehat T S^{1/2}$ to recover the main-text bound for any operator estimate $\widehat T$ with finite mean-square error.

\paragraph{Joint moment estimation.}\label{app:jointmoments}
Let $D$ be source data independent of $(Z,X,U)$. All expectations below include $D$; a fixed-main matrix may depend on $D$ but not on $Z$.

\begin{theorem}[Joint conditional-moment estimation]\label{thm:jointmoments}
Let $\widehat m_X,\widehat m_U,\widehat C,\widehat S\succ0$ be jointly
measurable functions of $(Z,D)$ with finite real entries. Suppose, for a
fixed $0\le\epsilon<1$, almost surely
\[
 \|S^{-1/2}(\widehat S-S)S^{-1/2}\|_{\rm op}\le\epsilon.
\]
Define the learned readout and its effective centering error by
\[
 \widehat B=(\widehat C\widehat S^{-1/2})_R\widehat S^{-1/2},\qquad
 \widehat X=\widehat m_X+\widehat B(U-\widehat m_U),\qquad
 e_m=\widehat m_X-m_X-\widehat B(\widehat m_U-m_U).
\]
Let
\[
 \begin{gathered}\mathcal E_R=\E\|T-T_R\|_F^2,\qquad
 \zeta=\frac{\|(\widehat C-C)S^{-1/2}\|_F+\epsilon\|T\|_F}{1-\epsilon},
 \\\Gamma=\E\zeta^2<\infty,\qquad\eta=\E\|e_m\|^2<\infty,
 \qquad\kappa=\frac{1+\epsilon}{1-\epsilon}.\end{gathered}
\]
Then
\[
 0\le \E\|X-\widehat X\|^2-R_{\rm ad}
 \le \eta+(\kappa-1)\mathcal E_R
 +2\sqrt\kappa(1+\sqrt\kappa)\sqrt{\mathcal E_R\Gamma}
 +(1+\sqrt\kappa)^2\Gamma.
\]
The right side is $\eta+(1+\sqrt\kappa)^2\Gamma$ if
$\operatorname{rank}T\le R$ almost surely. It is $4\sqrt{\mathcal E_R\delta}+4\delta$
when $\widehat m_X=m_X$, $\widehat m_U=m_U$ and $\widehat S=S$
almost surely and one takes $\epsilon=0$, where
$\delta=\E\|(\widehat C-C)S^{-1/2}\|_F^2$.
No singular-value gap for rank truncation and no absolute eigenvalue floor
for $S$ are required.
\end{theorem}

\begin{proof}
Condition on $(Z,D)$. Independence of $D$ leaves the conditional moments
of $(X,U)$ unchanged. Completing the square gives, with
$\widehat W=\widehat B S^{1/2}$,
\[
 \E[\|X-\widehat X\|^2\mid Z,D]
 =\tr\Cov(X\mid Z)-\|T\|_F^2
   +\|\widehat W-T\|_F^2+\|e_m\|^2.
\]
This follows by centering both $X$ and $U$: the centered residual has
zero conditional mean, so its cross term with $e_m$ vanishes.
Set $E=S^{-1/2}(\widehat S-S)S^{-1/2}$,
$Q=I+E$, and $\Delta=(\widehat C-C)S^{-1/2}$.
The definition of $\widehat B$ minimizes
\[
 \tr(B\widehat S B^\top)-2\langle B,\widehat C\rangle
\]
over matrices of rank at most $R$. The invertible substitution
$W=BS^{1/2}$ changes this objective into
$\tr(WQW^\top)-2\langle W,T+\Delta\rangle$.
The unrestricted minimizer is $W_*=(T+\Delta)Q^{-1}$, so
$\widehat W$ minimizes $\|(W-W_*)Q^{1/2}\|_F^2$ over the same rank class.
All these minima are attained by finite-dimensional SVD; the stipulated
Borel tie breaking makes the predictors measurable even at ties.

The spectral bounds $(1-\epsilon)I\preceq Q\preceq(1+\epsilon)I$
and submultiplicativity yield
\[
 \|W_*-T\|_F=\|(\Delta-TE)Q^{-1}\|_F
 \le\frac{\|\Delta\|_F+\epsilon\|T\|_F}{1-\epsilon}=\zeta.
\]
Use $T_R$ as a feasible competitor in the metric approximation problem:
\[
 \|\widehat W-W_*\|_F
 \le\frac{\|(\widehat W-W_*)Q^{1/2}\|_F}{\sqrt{1-\epsilon}}
 \le\frac{\|(T_R-W_*)Q^{1/2}\|_F}{\sqrt{1-\epsilon}}
 \le\sqrt\kappa\,\|T_R-W_*\|_F.
\]
Writing $a=\|T-T_R\|_F$, the triangle inequality therefore gives
$\|\widehat W-T\|_F\le\sqrt\kappa a+(1+\sqrt\kappa)\zeta$.
Squaring and subtracting $a^2$ bounds the slope excess by
\[
 (\kappa-1)a^2+2\sqrt\kappa(1+\sqrt\kappa)a\zeta
 +(1+\sqrt\kappa)^2\zeta^2.
\]
It is nonnegative because $T_R$ is a best rank-$R$ approximation and
$\widehat W$ has rank at most $R$.
Conditional regression implies $\|T\|_F^2\le\tr\Cov(X\mid Z)$, hence
$\E a^2\le V<\infty$. Cauchy--Schwarz bounds
$\E(a\zeta)\le\sqrt{\mathcal E_R\Gamma}$.
The preceding inequalities and $\eta<\infty$ establish integrability
of the learned prediction error. Integrating the conditional identity
and subtracting $R_{\rm ad}$ proves the bound. The two reductions follow
by $a=0$ or by $\epsilon=\eta=0$, respectively.
\end{proof}

An estimation-error bound below $G_R$ guarantees improvement over every fixed-main rule of the same rank, including those with arbitrary nonlinear pilot intercepts. Applying this population criterion requires bounds on the moment and relative covariance errors; fitted moments alone do not supply them.

\subsection{Risk-difference selection}\label{app:riskselection}
For nested pilot subsets and fixed total observations, the ideal rank-constrained classes are nested. Moving a main block $u_a$ into the pilot rewrites $b(z)+B_a(z)u_a+B_b(z)u_b$ with intercept $b(z)+B_a(z)u_a$ and main matrix $B_b(z)$, whose rank does not increase. Oracle risk therefore cannot increase with pilot access. Separately fitted moment rules can have different approximation errors, so selecting among them requires their actual risk differences.

A budget decision depends on relative risks. For a finite, nonempty family of fitted readouts indexed by $j\in\mathcal J$, let $\mathcal R_j$ be their finite target risks and $s_j$ their source-model scores. Fix a reference $0\in\mathcal J$. Define
\[
 d_j=(\mathcal R_j-\mathcal R_0)-(s_j-s_0),\qquad
 t_j=s_j-s_0+c_j,
\]
where $c_j$ estimates the risk-difference error and $c_0=0$. This formulation removes any common additive error in the model scores.

\begin{proposition}[Selection from calibrated risk differences]\label{prop:riskselection}
Suppose the finite real quantities satisfy $|c_j-d_j|\le e_j$ simultaneously for all $j$, with $e_j\ge0$ and $e_0=0$. Any minimizer $\widehat j$ of $t_j$ satisfies
\[
 \mathcal R_{\widehat j}-\min_j\mathcal R_j
 \le \operatorname{osc}_{j\in\mathcal J}(d_j-c_j)
 \le 2\max_j e_j.
\]
This holds for any fixed tie rule.
\end{proposition}
\begin{proof}
Write $a_j=d_j-c_j=\mathcal R_j-\mathcal R_0-t_j$. For a risk minimizer $j^\star$, the selector obeys
$\mathcal R_{\widehat j}-\mathcal R_{j^\star}\le a_{\widehat j}-a_{j^\star}$.
\end{proof}

The captured-view experiment estimates $c_j$ on development sequences and tests transfer to other categories. Its sequence-bootstrap intervals describe those cohorts; the proposition specifies the simultaneous error control needed for a population guarantee.

\section{A growing-dimensional separation}\label{app:growingseparation}
This construction proves the growing-dimensional consequence stated in Section~\ref{sec:manifold}. The fixed-manifold limits require a separate uniform argument here. Appendix~\ref{app:raw} defines the shared source and target experiment. Appendix~\ref{app:affine} derives fixed-affine risk, using the derivative conditioning established in Appendix~\ref{app:generic}. Appendix~\ref{app:nonlinear} supplies orbit separation for global localization. Finally, Appendix~\ref{app:growingpilot} combines localization with posterior covariance bounds to prove pilot-affine risk tending to $3$ on the same sequence. The derivative and orbit estimates control different parts of this last step: local estimation and exclusion of distant aliases.

\subsection{Source calibration and derivative projection bounds}\label{app:raw}
\subsubsection{Raw observations and the geometric object}
Equip $SO(3)$ with $\langle X,Y\rangle=-\tr(XY)/2$; its distance from the identity is the rotation angle in $[0,\pi]$. The source consists of $m$ independent noisy matrix observations
\begin{equation}\label{raw:eq:source}
 Y_j=g+\Xi_j,\quad j=1,\ldots,m,\qquad g\in SO(3),
\end{equation}
where every $\Xi_j$ has nine independent standard real Gaussian entries. Equivalently one observes the noisy images of a known orthonormal triad, repeated $m$ times. There are $9m$ scalar measurements. The predictor receives all raw source observations.

Let $U:SO(3)\to O(\mathcal H)$ be a smooth finite-dimensional real orthogonal representation and $f$ a known unit vector. Write $J_i=dU(X_i)$ for the three orthonormal coordinate rotations and choose $\Lambda\ge1$ with $\|J_i\|\le\Lambda$. Put $A_i=J_i/\Lambda$. The target is $U_gf$. We use derivative frames to control the residual of a source-configured projection.

For $q\ge0$, let $\mathcal J_q$ be the span of all words $A_{i_1}\cdots A_{i_k}f$ of length $0\le k\le q$, let $H(q)=\dim\mathcal J_q$, and let $F_q$ be the sum of their rank-one forms, including $ff^*$. Assume
\begin{equation}\label{raw:eq:frame}
 \lambda_{H(q)}(F_q)\ge\eta^q\quad(1\le q\le q_*),\qquad 0<\eta\le1.
\end{equation}
This frame condition can be checked directly from the representation and template.

\subsubsection{Heat-kernel derivative bounds}
\begin{lemma}[Rotation heat bounds]\label{raw:lem:heat}
Let $B_t$ have the heat law on $SO(3)$ with generator one half the Laplace--Beltrami operator and let $k_t$ be its density with respect to Haar probability. There are fixed $a_0,a_1,C_0,C_1\ge1$ such that, for $0<t\le1$,
\[
 k_t(R)\le a_0t^{-3/2}e^{-d(e,R)^2/(a_1t)},\qquad
 \Pr\{d(e,B_t)>r\}\le C_0e^{-r^2/(C_1t)}.
\]
The kernel is strictly positive. If $K=\sum_iJ_i^2$, $D_t=e^{tK/2}$ and $C_f(t)=\E (U_{B_t}f)(U_{B_t}f)^*$, then
\begin{equation}\label{raw:eq:heatframe}
 C_f(t)=D_t\left[\sum_{k=0}^\infty\frac{(\Lambda^2t)^k}{k!}
 \sum_{i_1,\ldots,i_k}(A_{i_1}\cdots A_{i_k}f)(A_{i_1}\cdots A_{i_k}f)^*\right]D_t.
\end{equation}
Consequently, if $a=\Lambda^2t\le1$ and $1\le q\le q_*$, then
\[
 \lambda_{H(q)}(C_f(t))\ge(c_ha)^q/q!,\qquad c_h=\eta e^{-3}.
\]
\end{lemma}
\begin{proof}
The density bound is the compact three-dimensional specialization of \citet[Theorem 1.1]{grigoryan1997}: the diagonal heat kernel is $O(t^{-3/2})$, and rescaling time for generator $\Delta/2$ and volume to Haar probability only changes constants. Integrating against the rotation-angle density $(2/\pi)\sin^2(\theta/2)$ gives the tail bound. Connected ellipticity gives strict positivity. We next derive the representation-dependent identity and eigenvalue bound.

Ad-invariance makes $K$ commute with every $J_i$: the structure-constant coefficient tensor is skew in the contracted indices, whereas $J_iJ_j+J_jJ_i$ is symmetric. Both left and right invariant orthonormal frames have zero divergence and zero self-covariant derivatives under the bi-invariant metric; their sums of squares equal the same Laplace--Beltrami operator. Therefore the right-invariant Brownian SDE realizes the same heat law. In that realization $V_t=U_{B_t}f$ satisfies
$dV_t=\sum_iJ_iV_t\,dW_t^i+KV_t\,dt/2$. Ito's formula gives
\[
 C_f'=\Phi(C_f)+(KC_f+C_fK)/2,\qquad \Phi(C)=\sum_iJ_iCJ_i^*.
\]
The two superoperators commute by Casimir centrality. Exponentiating this finite-dimensional equation yields (\ref{raw:eq:heatframe}). Its series converges absolutely in trace norm, since the undamped $k$th trace is bounded by $(3\Lambda^2t)^k/k!$. For $k\le q$ and $a\le1$, $a^k/k!\ge a^q/q!$. Thus $C_f(t)\succeq (a^q/q!)D_tF_qD_t$. Since $K\succeq-3\Lambda^2I$, the least singular value of $D_t$ is at least $e^{-3a/2}$. Applying the variational principle to $F_q^{1/2}D_t^2F_q^{1/2}$ and (\ref{raw:eq:frame}) proves the eigenvalue bound, using $e^{-3a}\eta^q\ge(\eta e^{-3})^q$.
\end{proof}

\begin{lemma}[Source-configured projection residual]\label{raw:lem:projection}
Put $\alpha=\Lambda^2/m\le1$. There is a Borel source-only projector $P_q$ onto $U_{\widehat g}\mathcal J_{q-1}$, of rank $H(q-1)$, satisfying
\[
 \sup_g\E\|(I-P_q)U_gf\|^2\le (54\pi^2\alpha)^q/q!,\qquad 1\le q\le q_*.
\]
\end{lemma}
\begin{proof}
Choose a Borel closest rotation $\widehat g$ to $\overline Y$ in Frobenius norm, using the measurable minimum theorem on compact $SO(3)$.

Since the true $g$ is feasible,
\[
 \|\widehat g-g\|_F\le2\|\overline Y-g\|_F,
 \qquad d(\widehat g,g)\le\frac{\pi}{\sqrt2}\|\sqrt m(\overline Y-g)\|_F/\sqrt m.
\]
For a standard nine-dimensional Gaussian vector $z$,
$\E\|z\|^{2q}=\prod_{j=0}^{q-1}(9+2j)\le9^q q!$. Therefore
\[
 \E d(\widehat g,g)^{2q}\le(9\pi^2/(2m))^q q!
\]
uniformly in $g$. Use the projection onto $U_{\widehat g}\mathcal J_{q-1}$. A minimum-length geodesic logarithm of $\widehat g^{-1}g$ has norm at most $d(\widehat g,g)$. The first $q$ Taylor terms of its represented exponential applied to $f$ lie in $\mathcal J_{q-1}$. The skew-adjoint integral remainder bounds the residual by $(\sqrt3\Lambda d(\widehat g,g))^q/q!$. Squaring and applying the Gaussian moment bound gives $(27\pi^2\alpha/2)^q/q!$, which is bounded by the stated expression. A logarithm is needed only pointwise for this inequality, not as part of the measurable rule.
\end{proof}

\subsection{Sharp affine prediction risk}\label{app:affine}
\subsubsection{Source-configured affine estimators}
Use the representation, template, raw source data, derivative frames and constants of Appendix~\ref{app:raw}. Write $N=\dim\mathcal H$ and add an independent target statistic $Z=U_gf+n^{-1/2}\varepsilon$, $\varepsilon\sim N(0,I_N)$, and set $\alpha=\Lambda^2/m\le1$.

An allowed linear smoother has form
\[
 \widehat v=A(Y,\omega)Z+c(Y,\omega),
\]
where $A\in\R^{N\times N}$ and $c\in\R^N$ are arbitrary Borel functions of the full source data and an independent random seed. They may depend on known budgets, template and representation. The final argument counts nonlinear target labels:
\[
 \mathcal R_{\rm aff}(n,m,0)
 =\inf_{A,c}\sup_g
    \E\|A(Y,\omega)Z+c(Y,\omega)-U_gf\|^2.
\]
Rules of infinite risk can be discarded. This class includes every ridge or kernel-ridge smoother with source-selected features and regularization, as well as source-selected projections. It excludes target-label-dependent tuning and nonlinear fitting of a rotation to target labels. There is no output-rank constraint.

The source-configured projection and heat-frame bounds are Lemmas~\ref{raw:lem:projection} and \ref{raw:lem:heat}; their constants are independent of growing dimensions and budgets. Given source data $Y$, classical conditional affine regression gives Bayes risk $\tr\{C(Y)(I+nC(Y))^{-1}\}$ for $C(Y)=\Cov(U_gf\mid Y)$, as in \eqref{eq:bayesbridge}. The observation covariance $C+n^{-1}I$ is positive definite even if $C$ is singular; independent randomization does not improve the minimum.

\begin{lemma}[Posterior minorant on an event of probability tending to one]\label{affine:lem:highprob}
Give $g$ Haar probability. There are fixed $a\in(0,1]$ and $c_0\in(0,1]$ such that, for every $B\ge1$, on the joint true-parameter/data event
\[
 E_B=\{\|\sqrt m(g_0^T\overline Y-I)\|_F\le B\},
\]
the posterior uncentered moment $M(Y)=\E[U_gff^*U_g^*\mid Y]$ satisfies
\[
 M(Y)\succeq c_0e^{-3B^2/2}U_{g_0}C_f(a/m)U_{g_0}^*.
\]
The probability of this event is $\pi_B=\Pr\{\chi_9^2\le B^2\}\to1$ as $B\to\infty$, independently of all statistical and representation parameters.
\end{lemma}
\begin{proof}
The sufficient source mean has likelihood proportional to $\exp[-m\|\overline Y-g\|_F^2/2]$; centered source residuals are independent ancillary Gaussians. Write $R=g_0^Tg$, $x=\|R-I\|_F^2$ and $Z_0=\sqrt m(g_0^T\overline Y-I)$. Relative to $R=I$, the likelihood is $\exp[-mx/2+\sqrt m\langle Z_0,R-I\rangle]$. On $E_B$, Young's inequality bounds it below by $e^{-mx-B^2/2}$ and above by $e^{-mx/4+B^2}$. For rotation angle $\theta$, $8\theta^2/\pi^2\le x\le2\theta^2$. The normalizer is at most
\[
 e^{B^2}\int_0^\pi e^{-2m\theta^2/\pi^2}\frac{\theta^2}{2\pi}\,d\theta
 \le C e^{B^2}m^{-3/2}.
\]
Thus the normalized density is at least $C^{-1}e^{-3B^2/2}m^{3/2}e^{-2m\theta^2}$. Choose fixed $a\le\min\{1,(2a_1)^{-1}\}$. Lemma~\ref{raw:lem:heat} bounds $k_{a/m}(R)$ above by $a_0a^{-3/2}m^{3/2}e^{-2m\theta^2}$. Decreasing a fixed $c_0$ to at most one proves the density minorant. Integrating against the positive rank-one form proves the matrix bound. The event's probability follows from rotational invariance of the nine-dimensional Gaussian source mean. The true $g_0$ and event need not be observable: the inequality is used only inside a joint Bayes expectation.
\end{proof}

\begin{theorem}[Sharp affine risk under exact source sharing]\label{affine:thm:risk}
Assume the frame condition \eqref{raw:eq:frame} and the two bounds above along a sequence $n\to\infty$. The quantities $N,U,f,\Lambda,m,H,q_*$ may vary, while $\eta$ and the constants in the heat and projection bounds are fixed. Set $L=\log n$ and let
\[
 Q(\log Q+\log(1/\alpha))=L.
\]
Suppose $Q\to\infty$, $Q=o(q_*)$, and, for fixed $a_*,r>0$,
$H(\lfloor xQ\rfloor)=(a_*+o(1))(xQ)^r$ for each fixed $x>0$. Then
\begin{equation}\label{affine:eq:risk}
 \mathcal R_{\rm aff}(n,m,0)\sim a_*Q^r/n.
\end{equation}
\end{theorem}
\begin{proof}
Fix $\epsilon\in(0,1)$. For $q=\lceil(1+\epsilon)Q\rceil$, use the projector of Lemma~\ref{raw:lem:projection} and output $P_qZ$. Independence gives
\[
 \E\|P_qZ-v\|^2=\E\|(I-P_q)v\|^2+H(q-1)/n.
\]
The residual bound is $\exp[-(1+\epsilon)L+o(L)]$: its principal exponent is $q(\log q+\log(1/\alpha))$, with error $O(q+\log(q+1))$. Indeed $Q=o(L)$; fixed-factor perturbation changes the exponent to $(1+\epsilon)L+O_\epsilon(Q)$, and integer rounding adds $O_\epsilon(L/Q+\log Q)=o(L)$. Also $q\le q_*$ eventually. Thus the upper risk is at most $(a_*+o(1))(1+\epsilon)^rQ^r/n$.

For the lower bound set $q=\lfloor(1-\epsilon)Q\rfloor$ and $k=H(q)\to\infty$. For every posterior second moment $M$ and mean $\mu$, rank-one interlacing yields
\begin{equation}\label{affine:eq:interlace}
 \lambda_{k-1}(M-\mu\mu^*)\ge\lambda_k(M).
\end{equation}
Give $g$ Haar probability and choose $B=L^{1/4}$. Lemma~\ref{affine:lem:highprob} and the heat-frame bound imply on $E_B$ that
\[
 \lambda_k(M(Y))\ge\lambda_*:=c_0e^{-3B^2/2}(c_ha\alpha)^q/q!.
\]
The same root expansion gives $-\log\lambda_*=(1-\epsilon)L+o(L)$, because $B^2=o(L)$, and hence $n\lambda_*\to\infty$. By interlacing and conditional affine regression,
\[
 \mathcal R_{\rm aff}\ge\pi_B\frac{k-1}{n}\frac{n\lambda_*}{1+n\lambda_*}
 =(1-o(1))(k-1)/n.
\]
Here $\pi_B\to1$; the complement contributes nonnegative risk. The lower bound is $(a_*+o(1))(1-\epsilon)^rQ^r/n$. Taking $n\to\infty$ and then $\epsilon\downarrow0$ proves the result.
\end{proof}

\paragraph{Scalar-label interpretation.}\label{affine:prop:regression}
For deterministic $X^*X=nI_N$ with $n\ge N$, labels $y=Xv+\xi$ give sufficient statistic $Z=X^*y/n$. Their orthogonal residual is independent pure noise: averaging over it preserves affinity and reduces squared loss. Since $\|Xw\|^2/n=\|w\|^2$, the sequence and scalar-label minimax risks agree.

\subsection{Conditioned derivative growth of generic real templates}\label{app:generic}
\subsubsection{Derivative frames of known templates}
Specialize Appendix~\ref{app:raw} to the real degree-$\ell$ irreducible harmonic representation $V_\ell$, with $N=2\ell+1$ and $\Lambda=\ell$. The standard skew-adjoint generators satisfy $\|J_i\|=\ell$; set $A_i=J_i/\ell$ and use its word spaces $\mathcal J_q(f)$ and frames $F_q(f)$, including the empty word. All dimensions below are real.

\begin{theorem}[A random known-template class]\label{generic:thm:generic}
Let $\ell\ge4$, $1\le q_*\le\lfloor\ell/4\rfloor$, $D=(q_*+1)^2$, and $0<\delta<1$. Suppose
\begin{equation}\label{generic:eq:size}
 N\ge256D\{D\log9+\log(2/\delta)\}.
\end{equation}
Draw $f$ uniformly from the real unit sphere in $V_\ell$. With probability at least $1-\delta$, simultaneously for every integer $0\le q\le q_*$,
\[
 \dim\mathcal J_q(f)=(q+1)^2,
 \qquad \lambda_{(q+1)^2}(F_q(f))\ge(1/40)^q.
\]
Here $\lambda_j$ denotes the $j$th largest eigenvalue. The probability is over a template drawn once and then supplied to the predictor.
\end{theorem}

The following lemmas establish the uniform frame bounds used in the growing-rotation sequence.

\subsubsection{The operator filtration}
Equip $\operatorname{End}_{\R}(V_\ell)$ with the normalized Hilbert--Schmidt inner product $\langle S,T\rangle_{\rm av}=N^{-1}\tr(S^*T)$. Conjugation by the orthogonal representation is an orthogonal action on this operator space.

\begin{lemma}[Multiplicity-free operator decomposition]\label{generic:lem:operator}
Under conjugation the real operator space is the orthogonal direct sum
\[
 \operatorname{End}_{\R}(V_\ell)=\bigoplus_{L=0}^{2\ell}\mathcal T_L,
 \qquad \dim\mathcal T_L=2L+1,
\]
where $\mathcal T_L$ is a real degree-$L$ irreducible representation. The span of normalized generator words of length at most $q\le2\ell$ is precisely $\mathcal T_{\le q}=\bigoplus_{L=0}^q\mathcal T_L$ and has dimension $(q+1)^2$.

Let $\mathsf S_q$ be the operator-space frame formed by all these words, so
\[
 \mathsf S_q=\sum_{k=0}^q\sum_{i_1,\ldots,i_k}
    |A_{i_1}\cdots A_{i_k}\rangle\langle A_{i_1}\cdots A_{i_k}|,
\]
where bras use $\langle\cdot,\cdot\rangle_{\rm av}$. For $\ell\ge4$ and $1\le q\le\ell/4$,
\begin{equation}\label{generic:eq:operatorframe}
 \mathsf S_q\succeq\frac15(3/8)^q\Pi_{\le q},
\end{equation}
with $\Pi_{\le q}$ the orthogonal operator-space projector.
\end{lemma}
\begin{proof}
The decomposition is the classical Clebsch--Gordan rule for $V_\ell\otimes V_\ell^*$ \citep{hall2015lie}. Its integer-spin summands have real forms and multiplicity one, so their real dimensions are $2L+1$. It remains to identify the word filtration and establish its quantitative frame bound.

The generator triple transforms as degree one under conjugation. The equivariant multiplication map from its $k$fold tensor power has no weights, and hence no highest weight, above $k$. Every word of length at most $q$ therefore belongs to $\mathcal T_{\le q}$. Conversely write $L_i=iJ_i$ and $L_+=L_x+iL_y$. In the weight basis,
\[
 L_+e_k=\sqrt{\ell(\ell+1)-k(k+1)}\,e_{k+1}.
\]
The nonzero operator $(L_+/\ell)^L$ is killed by commutation with $L_+$ and has commutator weight $L$ under $L_z$. It is a highest-weight vector in $\mathcal T_L$. It is a linear combination of words of length $L$. That word span is invariant under conjugation, so contains the entire $\mathcal T_L$. This proves equality of spans.

Each fixed-length frame in $\mathsf S_q$ is invariant under conjugation: the adjoint rotation mixes the three generators orthogonally, and its tensor power mixes all ordered words orthogonally. Thus $\mathsf S_q$ is scalar on each $\mathcal T_L$, by multiplicity one and self-adjointness \citep{hall2015lie} (equivalently apply complex Schur's lemma).
For $1\le L\le q\le\ell/4$, put $B_L=(L_+/\ell)^L$. Restricting its squared Hilbert--Schmidt norm to input weights $-\lfloor\ell/2\rfloor\le k\le0$, every ladder factor squared divided by $\ell^2$ is at least $3/4$. There are $\lfloor\ell/2\rfloor+1\ge N/5$ such inputs, all within the representation throughout the ladder. Hence
\[
 \|B_L\|_{\rm av}^2\ge\tfrac15(3/4)^L.
\]
Expanding $B_L$ in $J_x/\ell,J_y/\ell$ gives $2^L$ ordered words, with coefficients of modulus one. Cauchy--Schwarz on the complexified operator Hilbert space gives $|B_L\rangle\langle B_L|\preceq2^L\mathsf S_q$. Evaluating this inequality at $B_L/\|B_L\|_{\rm av}$, and using that $\mathsf S_q$ is scalar on $\mathcal T_L$, bounds that scalar below by $\frac15(3/8)^L$. The scalar on $\mathcal T_0$ is at least one because the identity word has normalized norm one. Taking the smallest bound over $0\le L\le q$ proves (\ref{generic:eq:operatorframe}). This is an operator-frame statement before choosing $f$.
\end{proof}

\subsubsection{Random evaluation preserves this operator filtration}
\begin{lemma}[A random evaluation map]\label{generic:lem:evaluation}
Let $\mathcal T$ be a real $D$-dimensional subspace of operators on a real $N$-dimensional irreducible orthogonal representation. Assume $\mathcal T$ is invariant under conjugation and contains the identity. Let $T_1,\ldots,T_D$ be an orthonormal basis in normalized Hilbert--Schmidt norm. Fix $0<\delta<1$. Under the size inequality (\ref{generic:eq:size}) with these $N,D,\delta$, with probability at least $1-\delta$ for uniform unit $f$, the Gram matrix
\[
 G_f=(\langle T_a f,T_b f\rangle)_{a,b=1}^D
\]
has all eigenvalues between $1/3$ and $3$.
\end{lemma}
\begin{proof}
The positive self-adjoint operator $\sum_aT_a^*T_a$ commutes with the representation, because conjugation changes the orthonormal operator basis orthogonally. Irreducibility makes it scalar: each eigenspace of a commuting self-adjoint operator is invariant. Its trace is $ND$, so
\[
 \sum_aT_a^*T_a=DI.
\]
For a real unit coefficient vector $u$, write $T(u)=\sum_a u_aT_a$. Then $N^{-1}\tr(T(u)^*T(u))=1$ and, by vector Cauchy--Schwarz, $\|T(u)\|_{\rm op}^2\le D$.

Draw $g\sim N(0,I_N)$ and let $\widetilde G$ be the Gram matrix of $T_ag/\sqrt N$. For fixed unit $u$, the eigenvalues of $T(u)^*T(u)$ satisfy $0\le\lambda_j\le D$, $\sum_j\lambda_j=N$ and $\sum_j\lambda_j^2\le ND$. The weighted chi-square inequalities of \citet[Lemma 1]{laurent2000quadratic}, with $x=N/(256D)$, therefore give
\[
 \Pr\{|u^T(\widetilde G-I)u|>1/4\}\le2e^{-N/(256D)}.
\]
Take a $1/4$-net of the real unit sphere in dimension $D$ with at most $9^D$ points; the disjoint-ball volume argument supplies this size. A union bound and (\ref{generic:eq:size}) give the deviation bound simultaneously on the net with probability $1-\delta$. For a symmetric matrix $M$, approximating a maximizing unit eigenvector by a net point gives $\|M\|\le\sup_{u\text{ in net}}|u^TMu|+\frac12\|M\|$. Thus $\|\widetilde G-I\|\le1/2$.

The identity belongs to $\mathcal T$ and has normalized norm one, so this same event implies $1/2\le\|g\|^2/N\le3/2$. Normalizing $f=g/\|g\|$ therefore puts every eigenvalue of $G_f=(N/\|g\|^2)\widetilde G$ between $1/3$ and $3$. The zero vector has Gaussian probability zero, and this normalized Gaussian is uniform on the real sphere.
\end{proof}

\begin{proof}[Proof of Theorem~\ref{generic:thm:generic}]
Apply Lemma~\ref{generic:lem:evaluation} to $\mathcal T=\mathcal T_{\le q_*}$ of dimension $D$. On its probability-$1-\delta$ event, the evaluation map $E_f:T\mapsto Tf$ is injective on this subspace, with squared singular values between $1/3$ and $3$. The same lower bound holds on every nested $\mathcal T_{\le q}$. Lemma~\ref{generic:lem:operator} identifies the image with $\mathcal J_q(f)$, proving its rank.

By the definitions of adjoints with the normalized operator-space metric, $F_q(f)=E_f\mathsf S_q E_f^*$. For $q\ge1$, (\ref{generic:eq:operatorframe}) and the nonzero singular values of $E_f\Pi_{\le q}$ give
\[
 \lambda_{(q+1)^2}(F_q(f))\ge\frac1{15}(3/8)^q\ge(1/40)^q.
\]
The last inequality is $15^{q-1}\ge1$. For $q=0$, $F_0=ff^*$ has its only nonzero eigenvalue equal to one. All statements hold simultaneously on the single evaluation event.
\end{proof}

\subsection{Uniform separation and embedding of rotation orbits}\label{app:nonlinear}
Let $U_\ell:SO(3)\to O(V_\ell)$ be the real degree-$\ell$ irreducible representation, $N=2\ell+1$, and $f$ a known real unit vector. Rotation angle is $d(e,R)\in[0,\pi]$. A unit-axis infinitesimal rotation has operator norm exactly $\ell$, and a rotation of angle $\theta$ has character
\[
 \chi_\ell(\theta)=\sum_{j=-\ell}^{\ell}e^{ij\theta}
 =\frac{\sin((\ell+1/2)\theta)}{\sin(\theta/2)},
\]
with the continuous value $N$ at zero. The complex weight representation computes the trace of the real orthogonal operator as well.

We use the following consequence of \citet[Lemma 1]{laurent2000quadratic}: for $0\preceq D\preceq4I$, $\tr D\ge c_*N$, and uniform unit $f$, $\Pr\{f^*Df<c_*/4\}\le2e^{-c_2N}$, where $c_2=\min\{c_*/64,1/10\}$. Apply the weighted chi-square tails to $G^*DG$ and $\|G\|^2$ for $f=G/\|G\|$.

\begin{theorem}[Uniform separation of a generic rotation orbit]\label{nonlinear:thm:embedding}
There exist absolute $c,C,c'>0$ such that, for every integer $\ell\ge16$, with probability at least $1-C\ell^3e^{-c'\ell}$ over a uniform real template $f$,
\begin{equation}\label{nonlinear:eq:chord}
 c\min\{\ell d(e,R),1\}\le\|U_\ell(R)f-f\|
 \le2\min\{\ell d(e,R),1\}\quad\text{for all }R\in SO(3).
\end{equation}
On this event the stabilizer is trivial and the orbit is a smooth embedded three-dimensional compact submanifold of the unit sphere. The lower probability bound may be vacuous at finite small $\ell$; only its asymptotic convergence to one is asserted.
\end{theorem}
\begin{proof}
For a unit axis $u$, write $A_u=dU_\ell(X_u)/\ell$, so $\|A_u\|=1$ and $\|A_u-A_v\|=\|u-v\|$. For $r\in[0,\pi\ell]$ define
\[
 K(u,r)=\frac{e^{rA_u}-I}{\min\{r,1\}}\quad(r>0),
 \qquad K(u,0)=A_u,
 \qquad D(u,r)=K(u,r)^*K(u,r).
\]
These are real matrices; $\|K\|\le2$ by the skew-adjoint integral remainder and unitarity. We claim $\tr D(u,r)/N\ge c_*:=1/5000$ uniformly.

For $0<r\le4$, put $\theta=r/\ell$ and $M=\lfloor\ell/4\rfloor\ge\ell/8$. Since $j\theta\le1$ for $j\le M$ and $1-\cos x\ge x^2/4$ for $|x|\le1$,
\[
 \|U_\ell(R)-I\|_F^2
 =4\sum_{j=1}^{\ell}(1-\cos(j\theta))
 \ge\theta^2\sum_{j=1}^M j^2\ge\theta^2\ell^3/1536.
\]
Divide by $N\min\{r^2,1\}$, use $N\le3\ell$, and obtain a lower bound $1/4608$. The same bound holds at $r=0$ by continuity. For $r\ge4$, $\sin(\theta/2)\ge\theta/\pi$, so
\[
 |\chi_\ell(\theta)|/N\le\pi/(N\theta)\le\pi/8,
 \qquad\tr D/N=2(1-\chi_\ell/N)\ge2(1-\pi/8)>1.
\]
This proves the claim.

The family $D$ has an operator-norm net of cardinal at most $C_3\ell^3$ at every fixed positive resolution. Here are explicit regularity bounds ensuring this remains true near the identity. For $r\le1$, use
\[
 K(u,r)=\int_0^1 e^{srA_u}A_u\,ds.
\]
Duhamel's formula gives Lipschitz constants at most $3/2$ in $u$ and $1/2$ in $r$. For $r\ge1$, $K=e^{rA_u}-I$ has constants at most $\pi\ell$ in $u$ and one in $r$. The pieces agree at one. Therefore
\[
 \|D(u,r)-D(v,s)\|\le4(\pi\ell+2)\|u-v\|+4|r-s|.
\]
For any fixed $\delta>0$, take a Euclidean $S^2$ net with mesh $\delta/[8(\pi\ell+2)]$ and a net of $[0,\pi\ell]$ with mesh $\delta/8$. The usual area-packing argument gives at most $C_\delta\ell^3$ pairs; the displayed Lipschitz bound gives a $\delta$ operator net. This includes $r=0$.

Apply this Gaussian quadratic bound to every member of the net with $\delta=c_*/8$ and use a union bound. Except with probability $C\ell^3e^{-c'\ell}$, every net quadratic form is at least $c_*/4$. Since $f$ has norm one, extension to the full family loses at most $\delta$, so $f^*D(u,r)f\ge c_*/8$ everywhere. Take $c=\sqrt{c_*/8}$. The upper bound is deterministic from $\|K\|\le2$.

The lower bound excludes every nonidentity stabilizer. Taking $r\downarrow0$ shows $\|dU(X_u)f\|\ge c\ell$ for all unit axes, so the orbit map has derivative rank three. A free smooth compact-group orbit is an embedded compact homogeneous manifold, proving the last claim.
\end{proof}

\subsection{Pilot adaptation on the growing rotation sequence}\label{app:growingpilot}
\subsubsection{Observation model and uniform geometry}
For every sufficiently large degree $\ell$, choose a deterministic unit template $f_\ell$ from the joint frame and orbit-separation event constructed below. The template is fixed before observations and is known to the estimator. Let $U_\ell:SO(3)\to O(\R^{N_\ell})$ be the real degree-$\ell$ irreducible representation, $N_\ell=2\ell+1$. For an orthonormal basis of $\mathfrak{so}(3)$ under $-\tr(XY)/2$, put $A_i=dU_\ell(X_i)/\ell$. These templates satisfy the following bounds, with constants independent of $\ell$:
\begin{align}
 &\|A(t)\|\le\|t\|,\qquad A(t)=\sum_{i=1}^3t_iA_i,\qquad
 [A_i,A_j]=\ell^{-1}\sum_h c_{ijh}A_h,\label{gp:eq:generator}\\
 &F_j:=\sum_{|w|\le j}(A_wf_\ell)(A_wf_\ell)^T,
 \quad \operatorname{rank}F_j=(j+1)^2,\quad
 \lambda_{(j+1)^2}(F_j)\ge\eta^j,
 \quad1\le j\le\lfloor\ell^{1/5}\rfloor,\label{gp:eq:frame}\\
 &K_\ell:=(\langle A_if_\ell,A_jf_\ell\rangle)_{ij}
 \succeq I_3/9,\qquad K_\ell\preceq I_3,\label{gp:eq:metric}\\
 &c\min\{\ell d(e,R),1\}\le\|U_\ell(R)f_\ell-f_\ell\|
 \le2\min\{\ell d(e,R),1\},\quad R\in SO(3).\label{gp:eq:chord}
\end{align}
Here $F_j$ includes the empty word $f_\ell$, $\eta>0$ and $c>0$ are fixed, and $d(e,R)$ is the rotation angle. These properties follow directly from the random evaluation and orbit-separation results in the preceding two subsections. To see that they hold simultaneously, set $q_*=\lfloor\ell^{1/5}\rfloor$, $D=(q_*+1)^2$ and $\delta_\ell=e^{-\ell^{1/5}}$. The size condition in Lemma~\ref{generic:lem:evaluation} holds eventually: its right side is $O(\ell^{4/5}+\ell^{3/5})$, whereas $N_\ell=2\ell+1$. On that event the evaluation map $T\mapsto Tf$ has squared singular values in $[1/3,3]$ on the entire operator filtration through $q_*$. Theorem~\ref{generic:thm:generic} gives \eqref{gp:eq:frame} with $\eta=1/40$. Moreover, rotation invariance and the Casimir identity give
\[
 N_\ell^{-1}\operatorname{tr}\{A(t)^*A(t)\}
 =\frac{\ell+1}{3\ell}\|t\|^2.
\]
Applying the evaluation lower bound to $A(t)$ gives $t^TK_\ell t\ge\|t\|^2/9$; the generator norm gives the upper bound. Theorem~\ref{nonlinear:thm:embedding} supplies \eqref{gp:eq:chord} on an event of probability at least $1-C\ell^3e^{-c'\ell}$. A union bound makes the intersection nonempty for every sufficiently large $\ell$. Choose one template from it at each degree. Thus one deterministic sequence has all four properties, with constants independent of degree. The generator norm and Casimir identity below belong to the specified irreducible representation.

Set $\ell=\lfloor(\log n)^{10}\rfloor$, $m=\ell^2$, $k=\lfloor n^\beta\rfloor$, $r=n-k$, for integer $n\to\infty$ and fixed $0<\beta<1$. Observations, independently conditional on $g\in SO(3)$, are
\[
 Y_j=g+\Xi_j\quad(1\le j\le m),\qquad
 Z_0=U_\ell(g)f_\ell+k^{-1/2}\varepsilon_0,\qquad
 Z_1=U_\ell(g)f_\ell+r^{-1/2}\varepsilon_1.
\]
All entries of $\Xi_j$ and coordinates of $\varepsilon_i$ are independent standard Gaussians. A pilot-affine rule is $A(Y,Z_0,\omega)Z_1+b(Y,Z_0,\omega)$ with arbitrary Borel coefficients and independent randomization. Its minimax squared coefficient risk is $R_{\rm PA}(k,r)$. Source processing and pilot processing are unrestricted. Templates and representations are known. For fixed-affine risk $R_{\rm aff}(n)$, all target labels enter affinely conditional on the source.

At $f=f_\ell$ define $V_j=\operatorname{span}\{A_wf:1\le|w|\le j\}$, $V_0=0$, and $d_j=\dim V_j$. The normalized Casimir identity is
\begin{equation}\label{gp:eq:casimir}
 \sum_i A_i^2=-\frac{\ell+1}{\ell}I.
\end{equation}
Skew-adjointness and \eqref{gp:eq:metric} give $d_1=3$ and $f\perp V_1$. Equation~\eqref{gp:eq:casimir} puts $f\in V_2$, so \eqref{gp:eq:frame} gives $d_j=(j+1)^2$ for $j\ge2$ in its range. These spaces agree with nonempty chart derivatives: reordering words changes them by lower-order commutators, which are already included. Let $P_j(g)$ project onto $U_\ell(g)V_j$.

\begin{theorem}\label{gp:thm:main}
For the above sequence, fix $\beta\in(0,1)$ with $1/\beta\notin\mathbb N$ and put $q=\lfloor1/\beta\rfloor$. Then
\[
 nR_{\rm PA}(k,n-k)\longrightarrow d_q,
 \qquad d_1=3,\quad d_q=(q+1)^2\ (q\ge2).
\]
The same assertion holds for actual scalar labels under independent-noise fixed orthogonal blocks $X_0^TX_0=kI_{N_\ell}$ and $X_1^TX_1=rI_{N_\ell}$, with squared prediction loss under an isotropic test covariate. Both block sizes exceed $N_\ell$ eventually.
\end{theorem}

\subsubsection{Uniform upper bound without a tubular-radius assumption}
Let $\widetilde g$ be a Borel global minimizer of $\|Z_0-U_\ell(g)f\|$, and use
\[
 \widehat v=U_\ell(\widetilde g)f+
 P_q(\widetilde g)\{Z_1-U_\ell(\widetilde g)f\}.
\]
Existence follows from continuity and compactness; the measurable minimum theorem supplies a Borel selection. The constant-rank projector is Borel, for instance by the Moore--Penrose formula applied to the finite word matrix. No uniqueness of the pilot fit is required. Conditional main-noise variance is exactly $d_q/r$.

By orthogonality, bounds are uniform in the true $g$, so take $g=e$. The minimizing property gives $\|U_\ell(\widetilde g)f-f\|\le2\|\varepsilon_0\|/\sqrt k$. On $\|\varepsilon_0\|\le c\sqrt k/4$, \eqref{gp:eq:chord} implies $\ell d(e,\widetilde g)\le2\|\varepsilon_0\|/(c\sqrt k)\le1/2$. The relative logarithm therefore has a normalized coordinate $u$ with $\|u\|\le2\|\varepsilon_0\|/(c\sqrt k)$. The exponential expansion around the fitted point has all its terms of orders $1,\ldots,q$ in $U_\ell(\widetilde g)V_q$. For a skew-adjoint generator, the integral exponential remainder has norm at most $\|u\|^{q+1}/(q+1)!$. Thus the squared residual is at most $C_q\|\varepsilon_0\|^{2q+2}/k^{q+1}$. On the complement it is at most $4$, since both coefficients have unit norm and $I-P_q$ is a contraction. Gaussian norm concentration and $N_\ell=o(k)$ bound this complement's probability by $C e^{-c_1 k}$ eventually. The exact chi-square moments give
\begin{equation}\label{gp:eq:upper}
 \sup_g\E_g\|\widehat v-U_\ell(g)f\|^2
 \le\frac{d_q}{r}+
 C_q\frac{(N_\ell+2q)^{q+1}}{k^{q+1}}+Ce^{-c_1 k}.
\end{equation}
All constants may depend on $q,c,\beta$ but not on $n,\ell,g$. Since $N_\ell$ is polylogarithmic and $\beta(q+1)>1$, multiplying the last two terms by $n$ gives zero in the limit. Also $k/n\to0$. This proves the upper bound in Theorem~\ref{gp:thm:main}.

\subsubsection{Growing-source posterior localization}
Give $g$ the normalized Haar prior and write $C_0=\Cov(U_\ell(g)f\mid Y,Z_0)$. Conditional affine square completion and left equivariance yield the exact identity, for every finite $n$,
\begin{equation}\label{gp:eq:identity}
 R_{\rm PA}(k,r)=\E\tr\{C_0(I+rC_0)^{-1}\}.
\end{equation}
Indeed the posterior mean $\mu$ gives optimal coefficients $A=rC_0(I+rC_0)^{-1}$, $b=(I-A)\mu$. This conditional Bayes risk lower-bounds the worst-case risk of any Borel randomized rule. Simultaneous left rotation of the source and both targets preserves the experiment, transforms $C_0$ orthogonally, and makes this rule equivariant. Its frequentist risk is constant in $g$, attaining the Bayes lower bound. Compactness gives all required moments. Identity~\eqref{gp:eq:identity} uses no fixed-dimension limit.

For posterior analysis also take true $g=e$, allowed by the same invariance of covariance eigenvalues. Put $\overline Y=I+W/\ell$, where $W$ has nine independent standard Gaussian entries, and $Z_0=f+\varepsilon/\sqrt k$. Let $E_\ell=(A_1f,A_2f,A_3f)$ and $a=E_\ell^T\varepsilon$. The coordinates of $a$ have covariance $K_\ell$, whose eigenvalues lie in $[\kappa,1]$ for a fixed $\kappa>0$ and large $\ell$. For fixed $L$, define
\[
 \mathcal E_n(L)=\{\|a\|\le L,\ \|\varepsilon\|\le\sqrt{N_\ell}+\log n,
 \ \|W\|_F\le\log n\}.
\]
Then $\liminf_n\Pr(\mathcal E_n(L))\ge1-\epsilon_L$, where $\epsilon_L\to0$ as $L\to\infty$. 

Choose fixed $0<\delta<\min\{1,\pi\}/2$ and the chart
\[
 R(u)=\exp\Bigl(\sum_i u_iX_i/\ell\Bigr),\qquad
 h_\ell(u)=U_\ell(R(u))f=e^{A(u)}f,\quad \|u\|<\delta.
\]
Haar density is $c_H\ell^{-3}J(u/\ell)du$, where $J$ is the smooth positive exponential-coordinate Jacobian with $J(0)=1$, bounded above/below on these balls independently of $\ell$. The chart is injective because rotation logarithms are unique there; \eqref{gp:eq:chord} also implies a trivial stabilizer. The chart on $SO(3)$ and its image orbit are thus one-to-one. Set $T=\sqrt k\,u$ in the chart and $T=0$ on its complement; this defines a posterior random variable everywhere.

\begin{lemma}[Uniform local moments with a moving Gaussian mean]\label{gp:lem:moments}
For every fixed polynomial $P$ in three variables and fixed $L$, uniformly over observations in $\mathcal E_n(L)$,
\[
 \E[P(T)\mid Y,Z_0]-\E[P(G_\ell)]\longrightarrow0,
 \qquad G_\ell\sim N(K_\ell^{-1}a,K_\ell^{-1}).
\]
Moreover the posterior mass outside the chart is at most
$C_L\ell^3 k^{3/2}e^{-c_2k}$ eventually. All fixed polynomial moments of the chart coordinate are uniformly bounded on these events.
\end{lemma}
\begin{proof}
Relative to $R=e$, the source log likelihood is
\[
 \ell^2(\tr R-3)+\ell\langle W,R-I\rangle_F.
\]
On $R=R(u)$ the first term is nonpositive and $O(\|u\|^2)$; the second is $O(\|W\|_F\|u\|)$. Both vanish uniformly on bounded $t$-sets with $u=t/\sqrt k$ and observations in $\mathcal E_n(L)$.

The expansion $h_\ell(u)-f=E_\ell u+R_2(u)$, with $\|R_2(u)\|\le\|u\|^2/2$, gives pilot log likelihood
\[
 \sqrt k\langle\varepsilon,h_\ell(t/\sqrt k)-f\rangle
 -\frac k2\|h_\ell(t/\sqrt k)-f\|^2
 =a^Tt-\tfrac12t^TK_\ell t+o(1)
\]
uniformly on bounded sets, since $(\sqrt{N_\ell}+\log n)/\sqrt k\to0$. The Haar factor $J(t/(\ell\sqrt k))\to1$ uniformly there.

For the whole chart, the chord bound and the same remainder bound make the combined log likelihood at most
\[
 L\|t\|+\frac{\|\varepsilon\|}{2\sqrt k}\|t\|^2
 -\frac{c^2}{2}\|t\|^2+C\frac{\|W\|_F}{\sqrt k}\|t\|
 \le C_L-c_3\|t\|^2.
\]
The bounded-set expansion on $\|t\|\le1$ gives an unscaled normalizer at least $c_L\ell^{-3}k^{-3/2}$. Outside the chart, the chord is at least $c\delta$ and the pilot log ratio is at most $-c_4k$. The global source log ratio is at most $C\ell\|W\|_F=o(k)$, yielding outside mass at most $C_L\ell^3k^{3/2}e^{-c_2k}$.

For fixed $L$, Gaussian means and covariances range over a compact set. The envelope $C_L(1+\|t\|^{\deg P})e^{-c_3\|t\|^2}$ now gives uniform convergence of numerator and denominator, as in Lemma~\ref{lem:laplaceM}. The outside contribution is $P(0)$ times the exponentially small mass. This proves the stated fixed-degree moment limits and bounds.
\end{proof}

\subsubsection{A uniform lower bound for joint derivative layers}
For fixed $q$, choose any orthonormal column blocks $B_j$ spanning $W_j=V_j\cap V_{j-1}^\perp$, and put $B=(B_1,\ldots,B_q)$. Their total number of columns is the fixed $d_q$ once $\ell$ is sufficiently large. Define the homogeneous vector polynomials
\[
 p_j(t)=\frac1{j!}B_j^TA(t)^jf,
 \qquad p(t)=(p_1(t),\ldots,p_q(t)).
\]
All their coefficient norms are bounded independently of $\ell$, since $q$ and the number of generator words are fixed and every normalized generator has norm at most one.

\begin{lemma}[Nondegenerate joint polynomial covariance]\label{gp:lem:polynomial}
For each fixed $q,L$, there is $b_{q,L}>0$, independent of $\ell$ and of the orthonormal block choices, such that for $\|a\|\le L$,
\[
 \Cov(p(G_\ell))\succeq b_{q,L}I_{d_q},
 \qquad G_\ell\sim N(K_\ell^{-1}a,K_\ell^{-1}).
\]
\end{lemma}
\begin{proof}
For $v\in W_1$, the tangent Gram \eqref{gp:eq:metric} gives
$\sum_i|\langle v,A_if\rangle|^2\ge\kappa\|v\|^2$.
For $v\in W_2$, the first-order terms vanish but the empty word need not. By \eqref{gp:eq:casimir},
\[
 |\langle v,f\rangle|^2\le3\sum_i|\langle v,A_i^2f\rangle|^2.
\]
Thus the full frame inequality \eqref{gp:eq:frame}, restricted to $V_2$, implies
$\sum_{|w|=2}|\langle v,A_wf\rangle|^2\ge\eta^2\|v\|^2/4$.
For $j\ge3$ and $v\in W_j$, all shorter words, including $f\in V_2$, vanish in the inner products. Hence
\begin{equation}\label{gp:eq:exactframe}
 \sum_{|w|=j}|\langle v,A_wf\rangle|^2\ge\gamma_j\|v\|^2,
 \quad \gamma_1=\kappa,\ \gamma_2=\eta^2/4,\ \gamma_j=\eta^j\ (j\ge3).
\end{equation}
In \eqref{gp:eq:exactframe}, $v$ belongs to $V_j$, the range of $F_j$, so the smallest nonzero eigenvalue applies.

When paired with $v\in W_j$, swapping two adjacent generators contributes a length-$(j-1)$ word by \eqref{gp:eq:generator}, which vanishes. Therefore all permutations of each multiplicity type $\alpha$ give the same scalar, and the polynomial $\langle v,A(t)^jf\rangle/j!$ has coefficient $\langle v,A_{w_\alpha}f\rangle/\alpha!$. Its squared coefficient norm is at least $1/(j!)^2$ times the left side of \eqref{gp:eq:exactframe}. For a linear combination $\sum_j z_j^Tp_j(t)$, coefficients at distinct total degrees occupy disjoint entries. Its nonconstant coefficient norm squared is consequently at least
$\min_{j\le q}\{\gamma_j/(j!)^2\}\sum_j\|z_j\|^2$.

The covariance matrix of all nonconstant monomials of degrees $1,\ldots,q$ under a nonsingular Gaussian is positive definite: zero variance would make a nonconstant polynomial constant on all of $\R^3$, since the Gaussian has positive density. These covariance matrices vary continuously in mean and covariance by finite Gaussian moment formulas. For $\|a\|\le L$ and $\kappa I\preceq K_\ell\preceq I$, their parameters form a compact set, giving a uniform positive smallest eigenvalue. Combining this fact with the coefficient bound proves the result, including cross-degree covariance. Summing isolated layer variances would not suffice.
\end{proof}

\subsubsection{Covariance compression and the class lower bound}
Let $S_k$ be block diagonal with blocks $k^{j/2}I_{\dim W_j}$. On the chart, all lower-order terms vanish after projection to $W_j$, and the exponential remainder gives
\[
 k^{j/2}B_j^T\{h_\ell(T/\sqrt k)-f\}
 =p_j(T)+\rho_j(T),\qquad
 \|\rho_j(T)\|\le C_j\|T\|^{j+1}/\sqrt k.
\]
Lemma~\ref{gp:lem:moments} bounds the conditional second moment of the rightmost error by $C_{j,L}/k$. Off the chart, the squared norm of the scaled left side is at most $4k^j$, and its posterior contribution is at most
$C_L k^{q+3/2}\ell^3e^{-c_2k}=o(1)$. As the coefficient norms of the polynomials are uniformly bounded and their number is fixed, moment convergence implies, uniformly on $\mathcal E_n(L)$,
\[
 S_kB^TC_0BS_k=\Cov(p(G_\ell))+o(1)
\]
in operator norm. Covariance is unchanged by subtracting the fixed $f$. Lemma~\ref{gp:lem:polynomial} yields, for sufficiently large $n$ depending on fixed $L$,
\[
 B^TC_0B\succeq\frac{b_{q,L}}2S_k^{-2}
 \succeq\frac{b_{q,L}}2k^{-q}I.
\]
Compression interlacing therefore gives $\lambda_{d_q}(C_0)\ge b_{q,L}k^{-q}/2$ on $\mathcal E_n(L)$. By \eqref{gp:eq:identity} and nonnegativity of all other eigenvalue contributions,
\[
 nR_{\rm PA}\ge
 \Pr(\mathcal E_n(L))\frac{n d_q}{r}
 \frac{r b_{q,L}k^{-q}/2}{1+r b_{q,L}k^{-q}/2}.
\]
Since $\beta q<1$, we have $r/k^q\to\infty$. Taking $n\to\infty$ first gives
$\liminf_n nR_{\rm PA}\ge(1-\epsilon_L)d_q$.
Then $L\to\infty$ proves the lower bound $d_q$. Together with \eqref{gp:eq:upper} this proves the sequence assertion in Theorem~\ref{gp:thm:main}.

For actual labels with $X_i^TX_i=n_iI$, $Z_i=X_i^Ty_i/n_i$ has exactly the corresponding Gaussian law. Orthogonal residual label components contain only independent Gaussian noise, independent of both sufficient statistics and the parameter. Allowing them cannot beat the sequence minimax bound because arbitrary independent randomization is already allowed; averaging main-block residual noise preserves affinity and reduces squared loss. Conversely the displayed rule is implemented from the sufficient statistics. Isotropic prediction loss is coefficient loss. Finally $k,r\gg N_\ell$ gives existence of the required fixed orthogonal block designs eventually. This proves the regression assertion.

\paragraph{Comparison with fixed-affine prediction.}
The frame profile holds through $q_*=\lfloor\ell^{1/5}\rfloor\asymp(\log n)^2$. With $m=\ell^2$, $\alpha=1$ and $Q\log Q=\log n$, we have $Q=o(q_*)$. Theorem~\ref{affine:thm:risk} therefore gives $R_{\rm aff}\sim Q^2/n$ on these same predetermined templates, source observations and target labels. Combining it with Theorem~\ref{gp:thm:main} yields, for each fixed noncritical $\beta\in(0,1)$,
\[
 \frac{R_{\rm aff}(n)}{R_{\rm PA}(\lfloor n^\beta\rfloor,n-\lfloor n^\beta\rfloor)}
 \sim\frac{Q^2}{d_q}\longrightarrow\infty.
\]
For $\beta>1/2$, $d_q=3$: a vanishing pilot fraction removes a diverging fixed-affine cost. The scalar-label interpretation follows from Appendix~\ref{app:affine}; its design condition holds since $N_\ell^2/n\to0$.

\section{Finite-budget readouts and risk certification}\label{app:finitecomputation}\label{app:globalcertificate}
Local asymptotic rules rely on identifying a neighborhood of the target. For an ambiguous finite pilot, we instead retain the full set of plausible locations. Assigning an affine rule to each pilot cell allows us to bound risk over the continuous parameter set.
\subsection{Finite-budget rule}
Fix $n>k>0$, $r=n-k$, a known compact parameter set $M\subset\R^2$, and independent observations $Z_0=v+G_0/\sqrt{k}$, $Z_1=v+G_1/\sqrt r$, with standard Gaussian $G_i$. A fixed finite rectangular partition $\{C_j\}$ covers $\R^2$, including unbounded edge rectangles. For each cell store a real matrix $A_j$ and vector $b_j$, and use $\widehat v=A_j Z_1+b_j$ if $Z_0\in C_j$. Boundary ties can be assigned arbitrarily. This is Borel and affine in the entire main block.

One way to construct the table is to choose a finitely supported prior on $M$, compute the mean $m_j$ and covariance $S_j$ of $V$ conditional on $Z_0\in C_j$ whenever that event has positive prior-predictive mass, and set
\[
 A_j=rS_j(I+rS_j)^{-1},\qquad b_j=(I-A_j)m_j.
\]
Assign arbitrary finite coefficients to zero-mass cells. Prior optimization designs the rule offline. The upper certificate below applies directly to its stored binary coefficients and is independent of optimizer convergence.

\subsection{Exact risk and continuum bound}
Write $D_j=I-A_j$. At a fixed parameter $v$ the normalized risk is exactly
\begin{equation}\label{globalcert:eq:risk}
 F(v)=n\mathbb E_v\|\widehat v-v\|^2
 =\sum_jp_j(v)g_j(v),\qquad
 g_j(v)=n\|b_j-D_jv\|^2+\frac nr\|A_j\|_F^2.
\end{equation}
For $C_j=(a_x,b_x]\times(a_y,b_y]$, its probability is
\[
 p_j(v)=\prod_{h\in\{x,y\}}[\Phi(\sqrt k(b_h-v_h))-\Phi(\sqrt k(a_h-v_h))].
\]
Thus main noise and pilot noise are integrated analytically, with no simulation or Gaussian quadrature in this identity.

\begin{theorem}\label{globalcert:thm:cover}
Let $v(\theta)$ be a $2\pi$-periodic $C^2$ curve. Suppose uniformly in $\theta,j$,
\[
 \|v'\|\le V_1,\quad\|v''\|\le V_2,\quad
 \|D_j\|_{\rm op}\le d_0,\quad\|b_j-D_jv\|\le B_0,\quad\|A_j\|_F^2\le a_0.
\]
Define
\[
 G_0=nB_0^2+na_0/r,\quad G_1=2nB_0d_0V_1,
 \quad G_2=2n(d_0^2V_1^2+B_0d_0V_2),
\]
\[
 H=G_2+2G_1\sqrt k V_1+G_0(\sqrt2 kV_1^2+\sqrt k V_2).
\]
For any equally spaced $L$ phases $\theta_i$, including any fixed phase shift,
\[
 \sup_\theta F(v(\theta))\le\max_iF(v(\theta_i))+
 \frac H8(2\pi/L)^2.
\]
\end{theorem}
\begin{proof}
Write $g(z,\theta)=g_j(v(\theta))$ for $z\in C_j$; cells are independent of $\theta$. Direct differentiation gives $|g|\le G_0$, $|g_\theta|\le G_1$, $|g_{\theta\theta}|\le G_2$. The Gaussian density score for varying $\theta$ is
\[
 s=k(z-v)^Tv',\qquad s_\theta=k(z-v)^Tv''-k\|v'\|^2.
\]
The second derivative of its integral is
$F''=\mathbb E[g_{\theta\theta}+2g_\theta s+g(s^2+s_\theta)]$.
Differentiation under the Lebesgue integral is valid twice: the curve and its first two derivatives are bounded, the coefficients are a finite bounded table, and on the compact phase domain each integrand derivative is bounded by a constant times $(1+\|z\|^2)\exp(-k\|z\|^2/4)$, which is integrable. Cell boundaries have Lebesgue measure zero and never move.
Under the true pilot law, $s=\sqrt k G^Tv'$, so $\mathbb E|s|\le\sqrt k V_1$. If $v'\ne0$, writing its normalized Gaussian projection as $W$ gives
\[
 s^2+s_\theta=k\|v'\|^2(W^2-1)+\sqrt k G^Tv''.
\]
Cauchy--Schwarz and $\mathbb E(W^2-1)^2=2$ bound its absolute mean by $\sqrt2 kV_1^2+\sqrt kV_2$. At $v'=0$ the same bound follows directly from the remaining term. Hence $|F''|\le H$. A periodic continuous function attains its maximum; at a maximizing phase its derivative is zero. Taylor's integral remainder to a nearest grid point, at distance at most $\pi/L$ on the circle, gives the result.
\end{proof}

\subsection{Nonconvex-curve certificate}
The curve is
\[
 v(\theta)=(\tfrac{23}{20}\cos\theta+\tfrac3{20}\cos3\theta,
 \tfrac{17}{20}\sin\theta+\tfrac3{20}\sin3\theta).
\]
Here $\|v\|\le1.3$, $V_1=\sqrt{1.6^2+1.3^2}$ and $V_2=\sqrt{2.5^2+2.2^2}$ are valid conservative bounds. The exploratory configuration fixes $n=1024,k=16,L=16384$ and 102 intervals on each pilot axis. The saved endpoints and coefficients are interpreted as exact dyadic real numbers. The verifier checks every entry of $A,D$ has absolute value below $1.000001$ and each component of $b$ below $2$. Consequently $d_0=2.000002$, $a_0=4.000009$ and $B_0=5.600003$ suffice: $\|b\|<3$ and $\|v\|\le1.3$.

The polynomial $g_j(v)$ has six features $(v_x^2,v_xv_y,v_y^2,v_x,v_y,1)$. Its coefficients, in this order, are
\[
 \begin{aligned}
 &n(D^TD)_{11},\quad 2n(D^TD)_{12},\quad n(D^TD)_{22},\\
 &-2n(D^Tb)_1,\quad -2n(D^Tb)_2,\quad n\|b\|^2+n\|A\|_F^2/r.
 \end{aligned}
\]
 Arb enclosures \citep{johansson2017arb} at 100-bit precision verify every saved coefficient against this exact formula to absolute error $10^{-8}$. The stored coefficients have magnitude less than $10000$.

At every one of the $L$ exact phases $(2i+1)\pi/L$, Arb trigonometric and error-function enclosures verify each of the six floating features and each of the 204 one-dimensional cell probabilities to absolute error $10^{-12}$. Unbounded edge CDF values are exactly zero and one. This includes trigonometric and CDF evaluation error, not just summation error.

To bound floating-point summation error, set $m=102$, $e_p=e_f=10^{-12}$, $e_c=10^{-8}$. Replacing the two exact probability vectors, each of sum one, changes their product in $\ell_1$ by at most $2me_p+m^2e_p^2$. Coefficient and feature replacement therefore contributes at most
\[
 6(4+e_f)\{e_c(1+me_p)^2+10000(2me_p+m^2e_p^2)\}
 +6e_f\,10000 <0.00005.
\]
The two length-$m$ dot products, multiplication by a feature, and final six-term sum, in IEEE double round-to-nearest arithmetic, have error at most
\[
 \gamma_{2m+16}\,6(4+e_f)m^2(1+e_p)^2\,10000<0.00007,
 \quad\gamma_q=qu/(1-qu),\quad u=2^{-53}.
\]
This is the standard absolute dot-product bound \citep{higham2002accuracy}, which also allows fused multiply-add. Intermediate magnitudes exclude overflow; accumulating underflow errors adds less than $10^{-280}$ here. Thus the fixed margin $0.001$ safely covers both input and arithmetic error. The verifier independently recomputes grid risk directly from $A,b$.

The largest computed grid risk is below $1.713365$, and the covering term in Theorem~\ref{globalcert:thm:cover} is below $0.081025$. Rounding both upward and including the arithmetic margin gives
\[
 \sup_\theta F(v(\theta))\le1.713365+0.081025+0.001=1.795390<1.81.
\]
This upper bound improves on both all-label OLS, with normalized risk $2$, and main-only OLS, with normalized risk $2n/r=128/63$.

The partition contains 10,404 cells, including 404 unbounded edge cells. Independent confirmation uses 64 fixed phases with 128 pilot/main pairs each, yielding conditional mean risk $1.711\pm.010$ and actual loss $1.736\pm.022$; these averages are distinct from the continuous worst-case certificate.

\section{Simulation protocols and results}\label{app:protocols}
The simulations test the derivative-risk staircase, curvature and normal-error laws, quadratic recovery with known or learned geometry, and the source accuracy needed for configuration gains.
\subsection{Budget exponents on a harmonic curve}\label{app:budgetstaircase}
We test the risk staircase on $h(t)=(\cos t,\sin t,\cos2t,\sin2t)$, whose first three derivative spaces have dimensions $1,2,3$. The grid uses $n=10^j$ for $j=4,6,8,10,12,14,16$ and $\beta\in\{.28,.30,.36,.40,.45,.55,.65\}$, with $k=\lfloor n^\beta\rfloor$ and $r=n-k$. Each cell contains 512 independent Gaussian pilot observations at each of 16 equally spaced phases, totaling 401,408 pilots. NumPy's \texttt{default\_rng} is initialized through \texttt{SeedSequence} with tuple $(13920260925,i_n,i_\beta)$; the indices are zero-based in the listed grid order, and observations are drawn in phase-major order. These simulations generate Gaussian sufficient statistics directly: $n$ controls observation precision. Main-block noise is integrated analytically.

Both readouts use the same pilot projection $p=h(\widehat t)$. Derivative projection retains $q=\lfloor1/\beta\rfloor$ directions. The quadratic readout is $p+Ta+Ha^2/2-H/(2r)$, where $T=h'(\widehat t)/\sqrt5$, $H=h''(\widehat t)/5$, and $a=T^\top(Z_1-p)$. The comparison at $\beta=.40$ was specified before simulation. Risks are averaged equally over the fixed phases; standard errors reflect independent pilots within each phase. Figure~\ref{fig:criticalprediction}a compares the seven exponents at $n=10^6$ and $10^{16}$.

At $\beta=.40$, as $n$ increases from $10^4$ to $10^{16}$, normalized affine risk decreases from $2.0122\pm.0003$ to $2.000016\pm.000001$, while quadratic risk decreases from $1.0275\pm.0008$ to $1.000016\pm.000001$ (mean $\pm$ SE). The three derivative-projection levels are visible across the exponent grid. At the smallest pilot budget ($n=10^4,\beta=.28,k=13$), occasional distant pilot fits instead produce risk $15.353\pm7.152$; increasing precision localizes the pilot and reveals the third-order level.

Pilot projection uses a 256-point periodic search with Newton refinement, checked against a denser grid and stationary-root solutions.

\subsection{Curvature and normal-error experiments}\label{app:gridrisk}
\paragraph{Critical-curvature protocol.}\label{app:criticalnumerics}
We preselect 16 equally spaced circle phases, those 16 plus the four curvature zeros for the nonconvex curve, and a $4\times4$ torus grid. Each phase has 32 independent pilots and one main block per pilot. The 27 configurations use $n=1024,4096,16384$ and $k=c\sqrt n$, $c=1/2,1,2$. The confirmation uses 14,976 pilots independent of exploration data. NumPy \texttt{SeedSequence} tuples are $(9952026,s,i_M,i_n,i_c)$, with $s=101,201$ for pilot and main blocks. Model indices follow circle, nonconvex curve, torus; all grid indices are zero-based in the listed order. Exploration uses root seed 9952025 with the same indexing.

Posterior calculations use a uniform prior on each angle (uniform phase, not arclength, on the nonconvex curve). Circular factors use Bessel moments; the curve uses full-period quadrature with refinement and shifted-grid diagnostics. Nearest-point fitting on the curve compares stationary polynomial roots and checks a dense grid. 

\paragraph{Normal-offset protocol.}
For each $n\in\{4096,16384\}$, set $k=\sqrt n$ and test $\varrho\in\{.5,1,2\}$. Circle base points use phases $j\pi/8$, $j=0,\ldots,15$; the nonconvex curve adds its four curvature-zero phases. At each base point $h(t)$, use both offsets $u=\pm\varrho\,(-h'_2(t),h'_1(t))/\|h'(t)\|$. Torus base angles range over $\{0,\pi/2\}^2$. At $x=(x_1,x_2,x_3,x_4)$, its unit normal axes are $e_1=(x_1,x_2,0,0)$ and $e_2=(0,0,2x_3,2x_4)$; test $u=\pm\varrho e_1,\pm\varrho e_2$ separately. Every target is $x+u/\sqrt n$, so all offsets lie on the radius boundary. The circle, curve and torus have $J=32,40,16$ targets per setting, each with 32 independent pilot/main pairs, totaling 16,896 pairs. Seed 9962026 and separate model, budget, radius and block indices define the random streams.

Given a pilot-fitted affine rule $(A,b)$ at target $v_j$, integrate main noise to obtain $R_{j\ell}=n\{\|Av_j+b-v_j\|^2+\|A\|_F^2/(n-k)\}$. Report $J^{-1}\sum_j\overline R_j$ with SE $J^{-1}\sqrt{\sum_j s_j^2/32}$, where $s_j^2$ is the sample variance across pilots; realized-loss summaries use the same weights. Dotted lines average the pointwise limiting risk derived after \eqref{robustproof:eq:biaslimit} over these same targets. Both torus curvature eigen-directions are tested, including a direction attaining the worst-offset limit; the displayed equal-direction average evaluates the full specified test set.

\begin{figure}[tbp]\centering
\includegraphics[width=\linewidth]{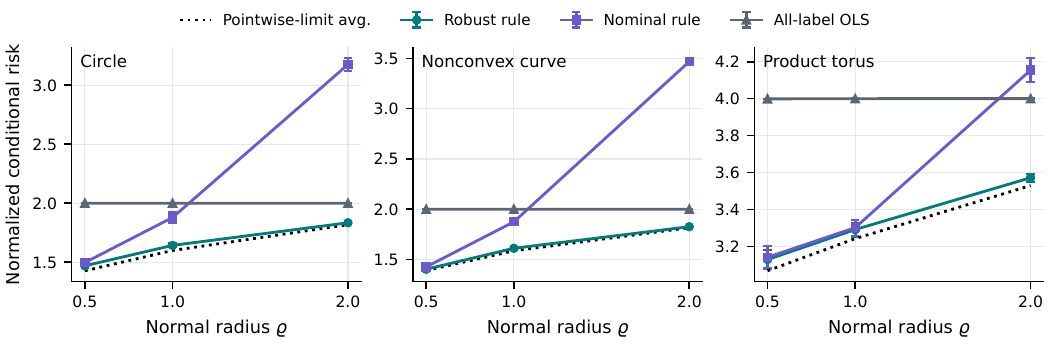}
\caption{Normal model error at $n=16384,k=128$. Conditional fixed-target risks with pilot-sampling SEs. The horizontal axis shows $\varrho$. The dotted curve averages the pointwise limit over the tested offsets; it need not equal the worst-direction minimax limit.}\label{fig:robustprediction}
\end{figure}

At $n=16384,k=128,\varrho=2$, the largest estimated target risks are $1.894$, $3.798$ and $1.900$ for circle, torus and curve, respectively; the corresponding same-grid theoretical peaks are $1.818$, $3.529$ and $1.836$. These finite-grid maxima complement the equal-target risk curves in Figure~\ref{fig:robustprediction}; they do not bound the continuous supremum.

\paragraph{Independent high-repetition confirmation.}
An independent confirmation uses root seed 20260928, 2,048 pilots per target and two budgets with $n/k^2=1$: 16 targets each for circle and torus, and 64 equally spaced phases plus four curvature zeros for the curve. Its \texttt{SeedSequence} tuples are $(20260928,i_M,n,i_t)$, with the model order above and zero-based target indices in increasing phase order, or lexicographic angle order for the torus. All 409,600 pilot sufficient statistics are retained; main noise is integrated analytically. Table~\ref{tab:gridconfirmation} reports means and sampled peaks, whose grid and sampling errors are distinct from a continuous supremum. Independent spectral evaluation and sampled main-noise losses check the conditional-risk calculation. Means report pilot-sampling SEs; peaks are maxima of the target means. Same-grid theoretical means are 1.333 (circle), 1.312 (68-point curve) and 3.000 (torus). The theoretical curve mean is 1.273 on the 20-point grid used in Table~\ref{tab:criticalablation}; that table reports empirical risks.

\begin{table}[htbp]\centering\small
\caption{Independent fixed-grid confirmation with 2,048 pilots per target.}\label{tab:gridconfirmation}
\begin{tabular}{@{}lrrrr@{}}\toprule
Model & $n$ & Empirical mean & Empirical peak & Theory peak\\\midrule
Circle & 16384 & $1.347\pm0.005$ & 1.392 & 1.333\\
Circle & 262144 & $1.335\pm0.004$ & 1.395 & 1.333\\
Curve & 16384 & $1.336\pm0.002$ & 1.586 & 1.522\\
Curve & 262144 & $1.316\pm0.002$ & 1.546 & 1.522\\
Torus & 16384 & $3.052\pm0.008$ & 3.109 & 3.000\\
Torus & 262144 & $3.024\pm0.008$ & 3.084 & 3.000\\
\bottomrule\end{tabular}\end{table}

\subsection{Quadratic recovery with learned geometry}\label{app:quadraticexperiment}
\subsubsection{Data, source cost, and held-out tasks}
The protocol was fixed before generating observations on CPU. The eight-dimensional construction uses a fixed $8\times4$ orthonormal matrix $U$, obtained by QR of a standard Gaussian matrix with seed 100101. The true coefficients are
\[
 B=[c,U_1/\sqrt2,U_2/\sqrt2,bU_3/\sqrt2,bU_4/\sqrt2],
 \quad c=\operatorname{linspace}(-.15,.15,8),\quad b\in\{1,.3\}.
\]
The feature vector is $\phi(t)=(1,\sqrt2\cos t,\sqrt2\sin t,\sqrt2\cos2t,\sqrt2\sin2t)^T$, so $\|\phi(t)\|^2=5$. Methods learn all coefficients from $Y_j=B\phi(2\pi j/m)+.02\epsilon_j$, with $m\in\{128,512,2048\}$ and independent standard Gaussian vectors $\epsilon_j$. The design obeys $\Phi^T\Phi=mI_5$, so $W=Y^T\Phi/m$ and the pointwise source variance is $\nu=5(.02)^2/m$. The known feature family and known noise variance are part of the experiment. Oracle controls additionally receive $B$; the other rules receive $W$ and target observations.

Each cell uses 128 independent source cohorts and 16 target phases $2\pi(j+.37)/16$, which do not coincide with source phases. For $n=4096,16384$, target statistics have precisions $k=\sqrt n$ and $r=n-k$, independently of the source and each other. Target observations are generated as Gaussian sufficient statistics. A source cohort costs $8m$ responses at source noise $.02$ and is shared across 16 tasks. All methods receive the same source allocation; target noise has unit standard deviation.

Random streams use seed 10120260914 followed by the shape, budget, source-size, and cohort indices and a stream index. Streams 0, 1, and 2 generate source, pilot, and main noise. The 1,536 cohorts and 24,576 target pairs are new observations.

\subsubsection{Rules and numerical fitting}
Let $p$ minimize distance from $Z_0$ to the learned curve numerically, let $T=h'(\widehat t)/\|h'(\widehat t)\|$, and let
\[
 H=\frac{h''}{\|h'\|^2}-\frac{h'(h'^Th'')}{\|h'\|^4},
 \quad P=TT^T,\quad Q=I-P,\quad K=HH^T/2.
\]
All derivatives use the learned coefficients unless the method is explicitly an oracle. The nominal affine rule has $\mu=p+H/(2k)$, $S=(r/k^2)K$ on the normal space, and output $\mu+[P+S(I+S)^{-1}Q](Z_1-\mu)$. The source-noise-aware affine rule replaces $S$ by $S+r\nu Q$. The nominal quadratic rule is \eqref{eq:quadraticreadout}; its source-noise-aware version mixes it with $Z_1$ using weight $r\nu/(1+r\nu)$. The quadratic weight agrees with Theorem~\ref{thm:learnedquadratic} for this constant-norm feature family. The experiment uses numerical projections without the theorem's regularity guard; the source-noise-aware affine rule is an empirical extension.

The remaining rules are full-target OLS $\bar Z$; projection $q$ of $\bar Z$ on the learned curve; joint nonlinear output $(q+n\nu\bar Z)/(1+n\nu)$; and oracle nominal affine and quadratic outputs. This joint formula follows by profiling the Gaussian quadratic objective in $B$ at each phase: since $\|\phi(t)\|^2=5$, its residual weight is independent of phase. The phase minimization is numerical. The oracle rules are diagnostic and have more information than learned methods.

All fits use a fixed 1,024-point full-period grid, then 24 Newton iterations clipped to $.05$ radians per step. A 512-point grid confirms numerical stability on the same observations.

\subsubsection{Risk estimates and paired comparisons}\label{app:learnedstatistics}
For realized loss $n\|\widehat x-x\|^2$, average the 16 tasks within each source cohort, then report the mean and SE across 128 independent cohorts. Paired 95\% intervals use mean $\pm1.96$ SE and are pointwise across cells. Table~\ref{tab:learnedcomplete} gives all 12 settings: source-aware affine ($A$), source-aware quadratic ($Q$) and joint nonlinear ($J$), using the same observations. Every interval favors $Q$ over $A$ and $J$ over $Q$.

\begin{table}[htbp]\centering\small
\setlength{\tabcolsep}{3pt}
\caption{Learned-geometry risks and paired differences across all settings.}\label{tab:learnedcomplete}
\begin{tabular}{@{}rrr rrr rr@{}}\toprule
$b$ & $n$ & $m$ & Affine & Quadratic & Joint & $Q-A$ [95\% CI] & $Q-J$ [95\% CI]\\\midrule
1 & 4096 & 128 & 1.677 & 1.431 & 1.407 & $-0.246$ $[-0.280,-0.212]$ & $0.024$ $[0.009,0.039]$\\
1 & 4096 & 512 & 1.368 & 1.123 & 1.089 & $-0.245$ $[-0.280,-0.210]$ & $0.034$ $[0.020,0.047]$\\
1 & 4096 & 2048 & 1.277 & 1.012 & 0.991 & $-0.265$ $[-0.312,-0.219]$ & $0.020$ $[0.007,0.033]$\\
1 & 16384 & 128 & 2.573 & 2.397 & 2.383 & $-0.176$ $[-0.206,-0.145]$ & $0.015$ $[0.005,0.024]$\\
1 & 16384 & 512 & 1.652 & 1.415 & 1.399 & $-0.237$ $[-0.275,-0.198]$ & $0.016$ $[0.006,0.027]$\\
1 & 16384 & 2048 & 1.343 & 1.105 & 1.094 & $-0.238$ $[-0.274,-0.202]$ & $0.011$ $[0.001,0.020]$\\
0.3 & 4096 & 128 & 1.847 & 1.489 & 1.449 & $-0.358$ $[-0.401,-0.316]$ & $0.040$ $[0.023,0.057]$\\
0.3 & 4096 & 512 & 1.593 & 1.232 & 1.186 & $-0.361$ $[-0.408,-0.315]$ & $0.046$ $[0.029,0.063]$\\
0.3 & 4096 & 2048 & 1.481 & 1.081 & 1.032 & $-0.400$ $[-0.450,-0.350]$ & $0.049$ $[0.033,0.066]$\\
0.3 & 16384 & 128 & 2.724 & 2.432 & 2.402 & $-0.292$ $[-0.329,-0.256]$ & $0.030$ $[0.017,0.042]$\\
0.3 & 16384 & 512 & 1.740 & 1.418 & 1.403 & $-0.322$ $[-0.360,-0.283]$ & $0.016$ $[0.004,0.027]$\\
0.3 & 16384 & 2048 & 1.512 & 1.124 & 1.111 & $-0.388$ $[-0.428,-0.348]$ & $0.013$ $[0.002,0.025]$\\
\bottomrule\end{tabular}\end{table}

\paragraph{Finite-grid readout check.}
The finite search in Appendix~\ref{app:finitegrid} uses $G_k=\lceil4\pi\sqrt{10k}\rceil$ points (318 or 450), with guards $\|W\|_F\le6$ and $\sigma_{\min}(W)\ge.05$. Reusing all 1,536 source cohorts and 24,576 target pairs, every guard accepts and mean normalized risks differ from numerical quadratic fitting by at most $.001017$. Quadratic still improves on affine in all 12 cells, and joint nonlinear remains better than quadratic. At $b=.3,n=4096,m=512$, the paired increase is $.001017$ [$.000270,.001764$]; intervals average tasks within source cohorts as above.

\subsection{Matched-input quadratic confirmation}\label{app:matchedreadout}
The protocol was fixed before generating 32,768 independent Gaussian pilot/main pairs on CPU. Four known models are the unit circle; the planar curve $(1.15\cos t+.15\cos3t,.85\sin t+.15\sin3t)$; $(2\cos t,\sin t,.4\sin2t)$; and the product of circles of radii $1,.7$. Curves use 16 equally spaced phases and the product uses a $4\times4$ grid. Each of 16 cells has 128 independent repetitions at each phase, with $n\in\{4096,16384\}$ and $k\in\{\sqrt n,\sqrt n/4\}$. We generate the Gaussian sufficient statistics directly.

At the same pilot projection $p$, let $T=[e_1,\ldots,e_d]$ have orthonormal tangent columns, $P=TT^T$, and $H_i=\mathrm{II}_p(e_i,e_i)$. Curves have $d=1$; on the product torus we use the two circle tangents, for which the mixed second fundamental forms vanish. Write $H=\sum_i H_i$, $K=\frac12\sum_iH_iH_i^T$, $S=rK/k^2$, $A=P+S(I+S)^{-1}$, and $\mu=p+H/(2k)$. Compare $\mu+A(Z-\mu)$ with $p+Tc+\frac12\sum_iH_ic_i^2-H/(2r)$, where $c=T^T(Z-p)$, separately for $Z=Z_1$ and $Z=\bar Z$. Both quadratic versions retain the same $r$ correction. Their finite risks are measured directly; the aggregate version is connected to the main-block theorem by the full-aggregate argument in Appendix~\ref{app:quadratic}. Controls delete exactly the quadratic term or exactly the centering term, and include both OLS inputs and projection of $\bar Z$ (11 rules total).

Circle and product projections are exact block normalizations. Other projections use a 4,096-point full-period grid and 24 Newton steps clipped to $.05$ radians; a 2,048-point rerun is a stability diagnostic. Seed streams are $[20260914102,\text{model},\text{budget},\text{pilot},\text{stream}]$, with separate pilot and main streams.

For each paired normalized loss difference, the mean averages the fixed phases equally. With within-phase sample variances $s_j^2$, the standard error is $\sqrt{\sum_{j=1}^{16}s_j^2/128}/16$. All 32 prespecified quadratic-minus-affine comparisons have ordinary and Bonferroni-32 normal-approximation intervals; coverage is approximate. The largest upper endpoint among the 16 square-root-budget Bonferroni intervals is $-.167$. Among the 16 small-pilot contrasts, eight Bonferroni intervals are below zero and eight cross zero. Six small-pilot means are positive, corresponding to three settings on both inputs. The quadratic term improves all 32 mean comparisons against its deletion control. Full-target projection has lower mean in all 32, with 29 ordinary paired intervals excluding zero. These are fixed-grid average risks; all method losses, including OLS comparisons, are available with the saved predictions.

\begin{table}[htbp]\centering\small
\caption{Matched-input quadratic-minus-affine normalized risks. Positive values favor affine.}
\begin{tabular}{@{}lr rrrr@{}}\toprule
& &\multicolumn{2}{c}{$k=\sqrt n$}&\multicolumn{2}{c}{$k=\sqrt n/4$}\\
Model & $n$ & Main & Aggregate & Main & Aggregate\\\midrule
circle & 4096 & -0.346 & -0.343 & -0.556 & -0.533\\
circle & 16384 & -0.297 & -0.296 & -0.842 & -0.838\\
wavy & 4096 & -0.326 & -0.324 & 2.359 & 2.381\\
wavy & 16384 & -0.346 & -0.347 & -0.118 & -0.119\\
nonhomogeneous & 4096 & -0.224 & -0.223 & 0.595 & 0.617\\
nonhomogeneous & 16384 & -0.235 & -0.233 & -0.633 & -0.625\\
torus & 4096 & -0.759 & -0.748 & 9.991 & 10.115\\
torus & 16384 & -0.828 & -0.826 & -1.190 & -1.160\\
\bottomrule\end{tabular}
\end{table}

\subsection{Testing the conditional-moment gain criterion}\label{app:gainvalidation}
We isolate the effect of source estimation in a model with known conditional means and input covariance. Let $Z$ have two equiprobable states, $U\mid Z\sim N(0,I_2)$, and $X=T_ZU+\varepsilon$, with independent $\varepsilon\sim N(0,\tfrac14 I_2)$. Set $T_0=\operatorname{diag}(1,b)$ and $T_1=\operatorname{diag}(b,1)$, using $b=0$ or $.35$ and rank cap one. Each state has $m$ independent source pairs; their average $XU^T$ estimates $T_Z$. The best fixed rank-one matrix is $[\E T_Z]_1$, even when its intercept may depend arbitrarily on the pilot. Its excess risk over the oracle configured rule is $G_1=1-(1+b)^2/4$, and the oracle configured risk is $1/2+b^2$.

Gaussian fourth moments give $\delta=\{3(1+b^2)+1\}/m$ and $\mathcal E_1=b^2$, so the sufficient gain bound is available exactly. Using root seed 20260926 and separate streams for each model, sample size and cohort, we use 512 independent source cohorts at each $m\in\{4,8,16,32,64,128,256,512,1024,4096\}$ and integrate test risk analytically. Table~\ref{tab:gainvalidation} reports representative budgets. The first tested budgets with positive guaranteed gains are $m=32$ and $128$ for the two models; the measured gains are $.6276\pm.0040$ and $.5104\pm.0010$. Positive gains can occur earlier, showing that the criterion supplies a conservative source-accuracy requirement. Across all 10,240 cohorts, no realized moment-error bound was violated. This experiment tests the gain criterion with exact means and input covariance; the captured-view experiments separately evaluate source-fitted readouts.

\begin{table}[htbp]\centering\small
\caption{Source accuracy and configuration gain.}\label{tab:gainvalidation}
\begin{tabular}{@{}rrrr@{}}\toprule
$b$ & $m$ per state & Guaranteed mean gain & Measured mean gain $\pm$ SE\\\midrule
0 & 8 & $-1.2500$ & $.2423\pm.0203$\\
0 & 32 & $.2500$ & $.6276\pm.0040$\\
0 & 128 & $.6250$ & $.7201\pm.0009$\\
.35 & 8 & $-2.6738$ & $-.0296\pm.0227$\\
.35 & 32 & $-.5188$ & $.4002\pm.0048$\\
.35 & 128 & $.1493$ & $.5104\pm.0010$\\\bottomrule
\end{tabular}
\end{table}
The guaranteed column is $G_1-4\sqrt{\mathcal E_1\delta}-4\delta$; a negative value leaves the sign of the actual gain undetermined. Standard errors describe variation across source cohorts. Total source size is $2m$.

\section{Captured-view protocols, results and ablations}\label{app:additionalresults}
These experiments evaluate prediction from sparse pixels using source-fitted conditional moments. Matched fixed controls share the configured readout's source model, observations and rank cap, isolating matrix adaptation.

\subsection{Controlled object collections}
\subsubsection{COIL-20: source models and matched readouts}\label{app:measuredviews}
On COIL-20 \citep{nene1996coil}, all methods share object identity and source views, while target pose is hidden. They predict unobserved pixels from the same pilot and main observations; captured images receive no added noise or synthetic transformations.

\paragraph{Views and observations.}
The original processed archive contains 20 objects with 72 poses each.
We average each $4\times4$ block of the $128\times128$ grayscale image to
form a $32\times32$ response, and divide by 255 without imagewise normalization.
For every object, even pose indices form the 36-view source set; indices
$1\bmod4$ form the 18-view validation set and indices $3\bmod4$ the 18-view
test set. Thus 360 captured test views are excluded from source fitting and
parameter selection. Three masks, fixed before evaluation, uniformly select
16 pilot positions and 64 disjoint main positions. The other 944 positions
are targets. The same masks apply to all objects and views.
To reproduce them, flatten the $32\times32$ grid in row-major order with zero-based indices and run NumPy's \texttt{default\_rng(seed).choice(1024,80,replace=False)} for seeds 20261020, 20261021 and 20261022. Keep the sampled order: the first 16 indices are pilot pixels and the next 64 are main pixels.

\paragraph{Learning and configuring the response model.}
Let $\phi_h(\theta)=(1,\cos\theta,\sin\theta,\ldots,\cos h\theta,\sin h\theta)$.
Source least squares fits the coefficient map $W\phi_h(\theta)$, with known
source angles. A 720-angle uniform quadrature and isotropic working residual
variance define a response prior. The variance is the source leave-one-view-out
mean squared residual, computed with the exact linear-model leverage formula,
lower-bounded by $255^{-2}$. Validation selects a multiplier from
$\{0.5,1,2,4\}$ and degree $h\in\{3,6,9\}$. This variance describes source-model
prediction uncertainty; no instrument-noise estimate enters the experiment.

Given the 16 pilot responses, posterior quadrature weights give the feature
mean $\bar\phi(z)$ and covariance $V_\phi(z)$. For coefficient submatrices
$W_X,W_U$ at target and main positions,
\[
 m_X=W_X\bar\phi,\quad m_U=W_U\bar\phi,\quad
 C=W_XV_\phi W_U^T,\quad S=W_UV_\phi W_U^T+\sigma^2I.
\]
The rank-$R$ configured rule is
$m_X+[CS^{-1/2}]_RS^{-1/2}(U-m_U)$.
The fixed-main control uses the corresponding optimal rank-$R$ matrix from
$\mathbb EC$ and $\mathbb ES$ under the fitted prior and retains the same
nonlinear $m_X,m_U$. Source-prior averages use 4,096 stratified antithetic
pilot draws per object, mask and candidate. Thin QR of $W_X$ computes the
full-image rank-constrained objective in feature coordinates exactly.
Both rules export a matrix of rank at most $R$ before observing main values.

Validation independently selects shared settings across the 20 objects and
three masks for configured, fixed-main, pilot-only and all-input nonlinear
rules. Configured and fixed-main both select degree nine and multiplier one
at both ranks; consequently their pilot means coincide. Pilot-only selects
multiplier $0.5$, and the all-input nonlinear reference selects multiplier four.
The latter updates quadrature weights using all 80 input positions and belongs
to a larger nonlinear-label class. Offline source data comprise 720 complete
reference views, and validation uses another 360 views; these costs are
separate from the 80 observed positions per target task.

\paragraph{Evaluation and results.}
We evaluate rank caps two and eight on all 20 objects and three masks. Model settings are selected on validation views before test evaluation.
For object $j$, let $L_{j,a}$ average target-pixel MSE over its 18 test poses
and three masks for method $a$. Reported relative gain against control $b$
is $20^{-1}\sum_j(1-L_{j,\rm cfg}/L_{j,b})$; it differs from a ratio of
pooled losses. Descriptive 95\% intervals use 10,000 object-cluster bootstrap resamples, keeping poses and masks together \citep{efron1979bootstrap}. Table~\ref{tab:measuredviews} reports mean MSE ($\times10^3$) and relative gains on the same 360 test views at both ranks.\label{app:measuredresults}
\begin{table}[ht]\centering\normalsize
\setlength{\tabcolsep}{5pt}\renewcommand{\arraystretch}{1.12}
\caption{COIL-20 reconstruction at two readout ranks.}\label{tab:measuredviews}
\begin{tabular}{@{}lrr@{}}\toprule
Quantity & Primary cap 2 & Secondary cap 8\\\midrule
Configured MSE & 3.280 & 3.185\\
Fixed-main MSE & 3.777 & 3.426\\
Pilot-only MSE & 4.060 & 4.060\\
All-input nonlinear MSE & 3.142 & 3.142\\
Gain over fixed main & $14.83\%\ [10.54,19.10]$ & $5.86\%\ [1.56,9.39]$\\
Objects improved over fixed main & 19/20 & 17/20\\\bottomrule
\end{tabular}
\end{table}

The smaller configuration gain at rank eight indicates that a larger fixed matrix recovers more useful directions.

\paragraph{Validation-based readout selection}\label{app:validationselection}
We select between the configured and fixed matrices using source validation. For each object, aggregate the
matched-fixed minus configured loss across masks for each validation pose.
Following the block-resampling approach for dependent data \citep{lahiri2003resampling}, take the 2.5th percentile of 10,000 circular block-bootstrap means, with
block length three. A positive value selects configuration; otherwise use
the matched fixed matrix. This offline choice exports one of the original
matrices, so the online rank cap and pilot means are preserved. The rule and threshold were fixed before evaluating new budget cells; the 36-source/64-main anchor reuses the initial COIL-20 evaluation.
\subsubsection{COIL-100: transfer across captured objects}\label{app:prospectivecollection}
We evaluate the fixed readout and validation criterion on
COIL-100 \citep{nene1996coil100}. The transfer protocol was specified before accessing this collection. Fourier degree nine, the source leave-one-out
variance multiplier one, rank caps two and eight, and the validation
selection threshold transfer directly from COIL-20. Pilot-only and
all-input nonlinear controls retain their previously selected multipliers
$0.5$ and four. No hyperparameter is selected using COIL-100 losses.

\paragraph{Collection and source-only identity screening.}
COIL-100 has 100 objects with 72 color views each. Pillow's fixed RGB-to-grayscale conversion precedes the same $4\times4$ block averaging and division by 255. We retain the COIL-20 pose-index split (36 source, 18 validation, 18 test), three masks, 16 pilot and 64 main pixels, and 944 targets. Object identity and source angles are known; target pose is hidden.

The COIL collections share some objects. Before any validation or test
evaluation, we inspected only pose-zero source atlases and fixed a list
of 33 clear or possible counterparts, conservatively including ambiguous
cars, cups, wooden shapes and lidded pots. The primary endpoint retains
all 100 objects; a prespecified secondary analysis reports the other 67.
The saved atlases and mapping document visual similarity rather than independently verified object provenance. Both analyses use
exactly the same algorithm and thresholds.

\paragraph{Evaluation.}
Each object's source views independently determine its response fit, residual variance and 4,096-draw prior integration. The validation rule and all readout choices are fixed before test evaluation. Gains use the COIL-20 object-cluster bootstrap and rank conventions.

\label{app:prospectiveresults}
Table~\ref{tab:prospectivetransfer} reports per-object gains (percent, 95\% intervals) for configuration and validation selection. Selection retains two negative test gains at each rank; its mean gain is lower than unselected configuration at rank two and higher at rank eight. 
\begin{table}[!htb]\centering\normalsize
\setlength{\tabcolsep}{5pt}\renewcommand{\arraystretch}{1.12}
\caption{Configuration and validation-based selection on COIL-100.}
\label{tab:prospectivetransfer}
\begin{tabular}{@{}lrr@{}}\toprule
& Rank cap 2 & Rank cap 8\\\midrule
\multicolumn{3}{l}{All 100 objects}\\
Configured vs fixed & 16.30 [13.81,18.66] & 7.83 [4.87,10.48]\\
Selected vs fixed & 15.54 [13.18,17.84] & 9.21 [7.71,10.82]\\
\midrule
\multicolumn{3}{l}{Source-screened 67-object subset}\\
Configured vs fixed & 17.44 [14.36,20.47] & 9.12 [5.65,12.11]\\
Objects improved & 64/67 & 60/67\\
Selected vs fixed & 16.01 [12.82,19.14] & 9.53 [7.54,11.65]\\\bottomrule
\end{tabular}
\end{table}

\subsection{Natural captures: models, resolution and readout capacity}\label{app:modernviews}
\paragraph{Data and confirmation design.}
We use original RGB captures from the official CO3D single-sequence release and the MVImgNet distribution in SuperGaussian \citep{shen2024supergaussian}, selecting sequences by category, name and frame availability before evaluating losses. Development uses eight CO3D sequences from apple, backpack, ball and banana, and twelve MVImgNet sequences from bag, vessel, telephone and pillow. Confirmation uses disjoint categories and sequences: CO3D baseballbat, baseballglove, bench, bicycle, book, bottle, bowl and broccoli (16 sequences); MVImgNet pot, helmet, guitar, earphone, computer keyboard, cap, camera and basket (24 sequences). Thus confirmation evaluates transfer of the calibration settings to new categories, with each sequence's response fitted from its own source frames.

From 72 equally spaced CO3D frames per sequence, we remove constant images and exact duplicates in decoded RGB or grayscale inputs, retaining original time coordinates. The resulting 36--72 frames per sequence retain all categories. Even retained indices form source, $1\bmod4$ validation and $3\bmod4$ test. The source/validation/test counts are 220/108/108 for development and 439/216/216 for confirmation, with no cross-split content overlap. MVImgNet uses the same index rule: three sequences per category with at least 28 frames, 725 frames total and 169 test frames. BOX downsampling produces $32\times32$ grayscale frames; the RGB extension preserves aspect ratio. Three fixed masks allocate 16 pilot, 64 main and 944 target pixels. Predictors observe sequence identity and sampled pixels, without target frame positions, camera parameters or object masks.

\paragraph{Conditional residual model.}
For normalized ordered frame position $t\in[0,1]$, fit $f(t)$ with features $1,\cos(\pi t),\ldots,\cos(9\pi t)$ using source frames. Let $E$ be their leave-one-out residual matrix and $s^2=\max\{\operatorname{mean}(E^2),(1/255)^2\}$. We use $\Omega=\alpha E^TE/m+\eta s^2I$ and a uniform prior on 720 midpoint positions. For pilot, main and target pixel sets $P,M,T$, the component conditional means and covariances are
\[
 \mu_A(t,z)=f_A(t)+\Omega_{AP}\Omega_{PP}^{-1}(z-f_P(t)),\qquad
 V_{AB}=\Omega_{AB}-\Omega_{AP}\Omega_{PP}^{-1}\Omega_{PB},
 \quad A,B\in\{M,T\}.
\]
Posterior weights are proportional to the Gaussian pilot likelihood with covariance $\Omega_{PP}$. Total expectation and covariance yield the conditional means, $C(z)$ and $S(z)$ in \eqref{eq:conditionalreadout}. A thin QR factorization computes target moments in the span of the fitted responses and residuals; the final singular-value truncation enforces the chosen rank cap. The fixed control averages $C$ and $S$ over 4,096 source-predictive pilots and shares the same conditional means.

The grid $\alpha\in\{.1,.5,1\}$, $\eta\in\{.05,.25,1\}$ is selected using development validation losses. Configured and fixed methods select independently and choose the same settings: $(.5,1)$ for CO3D and $(.1,1)$ for MVImgNet. These settings remain fixed throughout confirmation. For the rank-two confirmation, new validation frames are used by the prespecified readout-selection rule, using blocks of three frames and a positive lower 2.5th-percentile gain endpoint. Main-table intervals use 10,000 whole-sequence bootstrap resamples and describe variation within the selected cohorts.

In the $32\times32$ grayscale control, mean per-sequence configuration gains are $4.38\%$ on CO3D and $10.25\%$ on MVImgNet. Reweighting the same sequence-level gains equally across categories gives $4.50\%$ and $10.25\%$, respectively; CO3D has unequal sequence counts per category. Table~\ref{tab:capturedmain} uses sequence weighting. Validation-based selection yields $4.03\%$ [$2.63,5.48$] on CO3D and $10.22\%$ [$7.42,13.29$] on MVImgNet.

A post-confirmation component deletion holds the selected $\eta$ fixed and sets $\alpha=0$. Calibration reduces MSE relative to this deletion by $8.89\%$ on CO3D and $2.52\%$ on MVImgNet, supporting the role of residual correlation beyond scalar variance adjustment.

\paragraph{Resolution and color controls.}
On the same 24 MVImgNet sequences, rank-two configuration gains at 16/64 are $8.24\%$ [$5.94,10.61$] for $32\times32$ RGB, $7.69\%$ [$5.66,9.77$] for $64\times64$ grayscale and $7.15\%$ [$5.13,9.26$] for $64\times64$ RGB. Together, these square-resized controls distinguish color and resolution effects; the evaluation below also preserves aspect ratio. At rank eight on $64\times64$ RGB, source-selected 64/16 increases MSE by $4.13\%$ relative to 16/64; development calibration reduces MSE relative to this source choice by $4.01\%$ [$2.81,5.33$]. This comparison separates transfer of configuration gains from the accuracy of budget ranking.

\paragraph{Aspect-preserving RGB evaluation.}
We resize original MVImgNet captures to long edges 256 and 512 with BOX filtering, rounding the short edge to the nearest pixel. There is no crop, stretch or padding. At long edge 512, 22 sequences are $288\times512$, one is $230\times512$ and one is $512\times288$. The same 24 sequences and frame splits enter every setting. Each of three masks maps its 80 original locations through normalized coordinates. At 512, a second setting appends 240 fixed random locations, giving 320 observations and approximately the same sampling density as 256/80. Each observed RGB location supplies all three channels, and rank constrains the joint-channel readout. MSE averages all unobserved channels, then frames, masks and sequences. Table~\ref{tab:moderncontrols} uses MSE $\times10^3$, rank two and a pilot fraction of $1/5$ for configured and fixed readouts. Linear and nonlinear references use all observed RGB values; they are unrestricted by the rank-two cap.

Source coefficients and residuals are refitted at each resolution with the same degree nine and $(\alpha,\eta)=(.1,1)$. For $\Omega=FF^T+\nu I$, Gaussian conditioning uses $H=(I+F_P^TF_P/\nu)^{-1}$ in residual coefficient space. Both conditional means and cross moments lie in the span of the fitted responses and residuals. Target Gram matrices evaluate full-image squared loss without forming a target-by-target covariance or dropping pixels. Fixed readouts average 4,096 source-predictive pilots; source risks use 512 antithetic pilots. The Gaussian sufficient statistics give the same posterior law without generating every observed channel separately.

\paragraph{Quality references at larger resolutions.}
Table~\ref{tab:moderncontrols} gives quality references for the aspect-preserving RGB extension. The all-input nonlinear reference computes its posterior mean from all observed RGB values. The linear reference uses source sample means and covariances with the same $\eta s^2$ diagonal regularizer.

\begin{table}[htbp]\centering\small
\caption{Quality references on aspect-preserving RGB frames.}\label{tab:moderncontrols}
\begin{tabular}{@{}rrrrrr@{}}\toprule
Long edge & Locations & Configured & Fixed & Linear & Nonlinear\\\midrule
256&80&8.723&9.191&8.250&8.775\\
512&80&10.086&10.602&9.464&10.167\\
512&320&9.923&10.237&8.447&9.557\\
\bottomrule\end{tabular}\end{table}

\paragraph{Readout capacity.}
Table~\ref{tab:graycapacity} varies the rank at 16 pilot and 64 main grayscale pixels. Source fits, residual parameters, masks and targets remain fixed; all-input references share the source model and observations.
\begin{table}[htbp]\centering\small
\caption{Readout capacity on $32\times32$ grayscale captures.}\label{tab:graycapacity}
\begin{tabular}{@{}lrr@{}}\toprule
Predictor (MSE $\times10^3$) & CO3D & MVImgNet\\\midrule
Pilot conditional mean &10.324&3.665\\
All-input linear &8.309&3.165\\
All-input nonlinear &8.495&3.076\\
Configured, rank one &9.453&3.172\\
Configured, rank two &9.125&3.070\\
Configured, rank four &8.747&3.000\\
Configured, rank eight &8.369&2.950\\
Matched fixed, rank two &9.526&3.326\\\bottomrule
\end{tabular}\end{table}

\paragraph{Selection of reconstruction examples.}
For Figure~\ref{fig:capturedexamples}, we select the lower-median object/sequence by aggregate gain, break ties by identifier, and show its lower-median test frame under mask zero. Observed pixels are copied identically and excluded from losses. Difference maps show fixed minus configured absolute error, averaged across RGB channels, using shared RdBu colors under $\operatorname{asinh}(\Delta/.001)$ for $\Delta\in[-.1,.1]$; ticks report $\Delta$. All metrics use unclipped predictions.

\subsection{Source data and model capacity}\label{app:sourceonline}
On COIL-20, take 12, 18 or 36 source views at pose-index spacings six, four or two, and retain the original validation/test split. The smaller source libraries are nested within the 36-view library. Keep 16 pilot pixels and use the first 16, 32 or 64 main positions; all settings predict the same 944 targets, excluding unused reserved inputs.

Validation selects each method's settings from the original grids, restricted to $2h+1<$ source count for a defined leave-one-out fit. The allowed degrees are therefore $\{3\}$, $\{3,6\}$ and $\{3,6,9\}$. Table~\ref{tab:sourceonline} reports mean per-object relative MSE reductions (\%) for the 64-main slice. Matched fixed controls share the configured model and pilot means; independent controls select their own model. The validation-selected readout is compared with the matched control.

\begin{table}[ht]\centering\normalsize
\setlength{\tabcolsep}{5pt}\renewcommand{\arraystretch}{1.12}
\caption{Source-view sensitivity with 16 pilot and 64 main pixels.}\label{tab:sourceonline}
\begin{tabular}{@{}r rrr rrr@{}}\toprule
&\multicolumn{3}{c}{Rank cap 2}&\multicolumn{3}{c}{Rank cap 8}\\
Source & Matched & Independent & Selected & Matched & Independent & Selected\\\midrule
12&3.41&3.41&3.29&$-0.53$&$-0.49$&0.30\\
18&13.12&11.97&13.39&4.96&4.96&5.90\\
36&14.83&14.83&14.81&5.86&5.86&6.92\\\bottomrule
\end{tabular}
\end{table}

\paragraph{Fixed-capacity source control.}
The preceding sweep changes both source precision and model capacity. To isolate precision, fix $h=3$, variance multiplier one, the 16 pilot pixels and each rank cap. Table~\ref{tab:controlledsource} reports the 64-main slice of the same source/main grid. More source views reduce both methods' errors, but the rank-eight configured model remains worse than its matched fixed control. Thus a larger relative configuration gain in the preceding sweep cannot be attributed solely to more accurate fitting.

\begin{table}[htbp]\centering\small
\caption{Fixed-capacity source control ($h=3$, 16 pilot, 64 main).}\label{tab:controlledsource}
\begin{tabular}{@{}rrrrl@{}}\toprule
Sources & Rank & Configured MSE & Fixed MSE & Gain (\%) [95\%]\\\midrule
12 & 2 & 10.963 & 11.248 & 3.41 [1.21,5.47]\\
12 & 8 & 10.696 & 10.672 & -0.53 [-2.43,0.87]\\
18 & 2 & 9.995 & 10.170 & 2.45 [-0.07,4.72]\\
18 & 8 & 9.761 & 9.585 & -2.43 [-4.97,-0.45]\\
36 & 2 & 9.517 & 9.646 & 2.11 [-0.66,4.59]\\
36 & 8 & 9.331 & 9.082 & -3.33 [-6.02,-1.07]\\
\bottomrule\end{tabular}
\end{table}
MSE columns are multiplied by $10^3$; gains average paired object-level relative reductions.

\subsection{Allocating a fixed target-observation budget}
All allocations partition the same observed locations and retain the same target pixels. Source-model scores and validation choices are frozen before test evaluation. Gains average object/sequence-level relative MSE reductions; intervals use 10,000 whole-unit bootstrap resamples. Excess risk is measured relative to each unit's best tested allocation.
\subsubsection{Fixed-total allocation on COIL-20}
For each original mask, concatenate its 16 pilot and 64 main positions and split this same ordered set at $k\in\{4,8,16,32,48,64\}$. Thus the observed set and the 944 target pixels are identical across allocations. We fix 36 source views, degree nine, variance multiplier one and rank two. For each object and mask, 256 stratified antithetic draws from the fitted 720-angle model approximate the expected conditional risk
\[
 \widehat{\mathcal R}(k)=|T|^{-1}\mathbb E_Z
 \bigl[\tr\{W_T V(Z)W_T^T\}-\|[C(Z)S(Z)^{-1/2}]_2\|_F^2\bigr].
\]
Here $V(Z)$ is the conditional feature covariance and $T$ indexes targets. The fixed control averages covariance over the same source draws. All-input nonlinear prediction is allocation-invariant (maximum MSE discrepancy below $10^{-12}$). These scores test the conditional-covariance mechanism on the actual pixel design.

Figure~\ref{fig:sourceonline} shows the measured curves. Predicted and measured rankings have mean within-object Spearman correlation $0.703$ [0.606,0.797]. Source risk selects $k=64$ for every object, improving on $k=16$ by $4.90\%$ [0.39,10.57]. Validation selects the common $k=48$; the source choice gains $0.47\%$ [$-0.42$,1.91] over it, leaving superiority to validation unresolved.

\subsubsection{Fixed-total allocation on natural grayscale captures}
Figure~\ref{fig:sourceonline} uses pilot counts $8,16,32,48,64$ on the same 16 CO3D and 24 MVImgNet sequences. Rank caps $1,2,4,8$ are evaluated with unchanged source fits, residual parameters, masks and targets. Source risks average 512 antithetic pilots.

At rank two, source risk selects 64/16 throughout. Relative to 16/64, gains are $7.35\%$ [$4.57,10.03$] for CO3D and $2.23\%$ [$0.23,4.36$] for MVImgNet. Mean within-sequence ranking correlations are $0.844$ [$0.656,0.969$] and $0.429$ [$0.129,0.712$]. Source-selected excess over each sequence's best tested allocation is $0.52\%$ and $1.30\%$; relative to per-sequence validation selection, gains are $0.30\%$ [$-0.09,0.92$] and $-0.57\%$ [$-1.63,0.35$]. 

\subsubsection{Development-calibrated RGB allocation}
For each setting and rank $R\in\{2,8\}$, candidate pilot fractions are $1/5,2/5,4/5$. Let $\rho_{jk}$ and $V_{jk}$ be the source-predicted and validation risks for development sequence $j$ at fraction $k$, with reference $k_0=1/5$ and $q_j=\rho_{jk_0}>0$. We estimate the normalized discrepancy
\[
 c_{jk}=\frac{V_{jk}-V_{jk_0}-(\rho_{jk}-\rho_{jk_0})}{q_j}.
\]
Using the twelve development sequences, choose $\lambda\in\{0,.25,.5,.75,1,2\}$ by leave-one-sequence-out validation: estimate $\overline c_k$ from the other eleven and minimize the held-out validation risk divided by reference risk, with ties toward smaller $\lambda$. Refit $\overline c_k$ on all twelve and freeze it. Evaluation sequences use
\[
 \widehat k=\arg\min_k\{(\rho_k-\rho_{k_0})/\rho_{k_0}+\lambda\overline c_k\}.
\]
At ranks two/eight, the selected weights are $2/.75$, $2/.5$ and $0/.25$ for 256/80, 512/80 and 512/320. Evaluation-sequence validation losses are used only for the validation-selection baseline; all methods retain the same source models and frame splits.

At rank eight, calibration reduces mean excess risk from $4.66\%$ to $.20\%$, $5.65\%$ to $.48\%$, and $3.58\%$ to $.37\%$ across those settings. Gains over target-sequence validation are $.83\%$ [$.18,1.65$], $.23\%$ [$-.67,1.04$] and $.31\%$ [$-.16,.88$]. Rank eight chooses $1/5$ except for two sequences at 512/80, which choose $2/5$ and $4/5$; rank two chooses $1/5,1/5,4/5$ across settings. These are empirical cross-category results; Proposition~\ref{prop:riskselection} gives the error condition for a guarantee.

\paragraph{Development-fixed control.}
A post-hoc control selects a single fraction per setting and rank by mean development validation MSE, with ties toward smaller fractions, using the same frozen candidate losses. Its choices coincide with calibration in five of six setting--rank pairs, producing identical predictions. At rank eight and 512/80, it chooses $1/5$ for all sequences and has MSE $9.552\times10^{-3}$ versus calibrated $9.596\times10^{-3}$; the calibrated relative gain is $-.32\%$ [$-.94,.00$]. Thus most calibration benefit comes from correcting a shared ranking bias. Pilot-dependent matrix configuration remains isolated by the matched comparisons in Table~\ref{tab:capturedmain}.

\subsection{Readout implementation and resource costs}\label{app:allocationcost}
The exact conditional method constructs a matrix for each pilot. A precomputed implementation instead selects among source-fitted affine maps.

\subsubsection{Exact conditional readouts}
We implement the readouts in NumPy and SciPy \citep{harris2020numpy,virtanen2020scipy}. Factor the configured matrix as $DA$, with $A\in\mathbb R^{2\times64}$ and $b=m_X-DAm_U$. The acquisition side receives 128 coefficients, accumulates $s=AU$, and returns two scalars for host decoding $b+Ds$. The nonlinear baseline also streams: writing its degree-nine features as $\phi(\theta)=(1,\psi(\theta))$, the likelihood depends on all 80 pixels through $t=W_{O,1:}^Ty_O\in\mathbb R^{18}$. The constant-feature inner product and $\|y_O\|^2$ cancel in normalized posterior weights, leaving 18 accumulators. Both implementations reproduce the original predictions within $10^{-12}$ over 1,080 test tasks. The nonlinear variance multiplier is four, its original validation-selected setting.

\begin{table}[htbp]\centering\small
\caption{Resources and host timings for one 80-pixel task. Counts describe the two implementations; times are CPU microbenchmark medians.}\label{tab:readoutresources}
\begin{tabular}{@{}lrr@{}}\toprule
Quantity & Configured rank two & Nonlinear sufficient statistic\\\midrule
Main-stage accumulators & 2 & 18\\
Main-stage MACs per pixel & 2 & 18\\
Accumulation MACs per task & 128 & 1,440\\
Coefficient scalars at acquisition side & 128 & 1,440\\
Upstream scalars per task & $16+2$ & 18\\
New downstream coefficients per task & 128 & 0\\
Feedback after pilot acquisition & Required & None\\
Host pilot configuration ($\mu$s) & 436.2 & None\\
Host decoding ($\mu$s) & 1.20 & 23.13\\\bottomrule
\end{tabular}
\end{table}
Source fitting and decoding run on the host. The configured acquisition side buffers 16 pilot values while the host computes its matrix; the nonlinear implementation preloads its coefficients.

On an Intel(R) Core(TM) Ultra 7 270K Plus CPU (one thread, float64), median source fitting, leave-one-out variance estimation and static-plan construction take 1.320 ms per object. These source computations can be shared across that object's tasks, whereas the 436.2-microsecond configuration depends on each target's pilot. Median decoding takes 1.20 microseconds for configuration and 23.13 for nonlinear prediction. NumPy accumulation microbenchmarks take 0.183 and 0.285 microseconds, respectively.

\paragraph{Complete online CPU timing.}
We time complete calls from 80 resident values to 944 predictions, including configuration, aggregation and decoding. All 1,080 tasks receive nine interleaved repeats after warm-up on one pinned core, using float64 and one BLAS thread. The configured readout takes a median 448.6 microseconds, compared with 28.5 for nonlinear prediction; the respective 95th percentiles are 458.1 and 29.1. The mean object-level time ratio is 15.76 [15.72,15.81]. Their MSEs remain $3.280\times10^{-3}$ and $3.142\times10^{-3}$, with prediction differences below $1.8\times10^{-12}$. Sensing, communication and energy are outside these measurements.

\paragraph{Equivalent computation and nonlinear decoding.}
Precomputing static templates and target coefficients reduces median time to 142.8 microseconds for configuration and 19.6 for nonlinear prediction, with respective 95th percentiles of 147.4 and 22.8. For configuration, a Cholesky solve and the leading eigenvectors of $FS^{-1}F^T$ replace covariance whitening and SVD; here $F=RVC_M$ in thin target QR coordinates. The full task set, precision and nine interleaved repeats are unchanged, and prediction differences remain below $1.3\times10^{-12}$.

A further control retains the configured $A$, pilot and two summaries $AU$, but uses their conditional posterior mean with summary-noise covariance $\sigma^2AA^T$. With source variance multiplier one unchanged, its MSE is $3.230\times10^{-3}$, compared with $3.280\times10^{-3}$ for affine decoding. It improves on 11/20 objects, with mean gain $3.46\%$ [$-.10,7.47$]. Complete median time is 187.8 microseconds. This control isolates nonlinear decoding at the same summary capacity.

\paragraph{State and feedback costs.}
Configuration uses two accumulators and 128 task-dependent coefficients, versus 18 and 1,440 preloaded coefficients for the nonlinear statistic; it adds the pilot buffer and one feedback dependency.

For an illustrative serial latency model, let $t_{\rm MAC}$ be a common acquisition-side cost per multiply--accumulate and let $T_{\rm fb},T_{\rm down},T_{\rm load}$ denote additional feedback, coefficient transmission and loading costs. Ignoring shared acquisition and source costs, saving $1,440-128=1,312$ MACs compensates the extra host work only if
\[
 1,312\,t_{\rm MAC}>414.3\,\mu\mathrm{s}
       +T_{\rm fb}+T_{\rm down}+T_{\rm load}.
\]
The $414.3$-microsecond term combines stage medians; with zero communication and loading cost this serial model requires $t_{\rm MAC}>.316\,\mu\mathrm{s}$. Hardware parallelism and pipeline overlap change this condition.

\paragraph{Numerical checks.}
Independent centered-feature, Cholesky and dense-conditioning checks agree within $2\times10^{-12}$ and verify rank caps. Increasing prior integration from 4,096 to 32,768 pilots changes mean gains from $14.826\%$ to $14.812\%$ (COIL-20), $4.378\%$ to $4.376\%$ (CO3D) and $10.249\%$ to $10.251\%$ (grayscale MVImgNet), with unchanged win counts.

\subsubsection{Precomputed pilot-affine libraries}\label{app:precomputedconstruction}
The source model also permits precomputing a readout library, leaving pilot-based routing and affine prediction for online execution. For each object and observation mask, we select 48 pilot locations among the same 80 observed pixels and fit a library of $K=32$ affine maps. Let $z_P\in\R^{48}$ and $z_M\in\R^{32}$ contain the pilot and main values. The prediction is
\begin{equation}\label{eq:precomputedreadout}
 j=g(z_P),\qquad
 \widehat X=b_j+D_j(W_{j,P}z_P+W_{j,M}z_M),
 \quad D_j\in\R^{944\times2},\quad W_{j,M}\in\R^{2\times32}.
\end{equation}
All library entries are fitted from source simulations. The pilot selects $j$ and fixes the intercept $b_j+D_jW_{j,P}z_P$ and main matrix $D_jW_{j,M}$ before the main values arrive. Thus the rule is pilot-affine with main rank at most two. The finite library restricts the available coefficients relative to the conditional optimizer; its approximation error is evaluated separately below.

\paragraph{Source selection and fitting.}
Write the fitted degree-nine observation curve as $a+C^T\psi(\theta)$, with $C\in\R^{18\times80}$, and its target curve as $a_T+F\psi(\theta)$. For a candidate pilot set $P$, the design proxy is
\[
 V_P=(2I+\nu^{-1}C_PC_P^T)^{-1},\qquad
 \tr(F^TFV_P).
\]
Starting from the empty set, we greedily add the pixel giving the largest reduction in this proxy until $|P|=48$. Here $\nu$ is four times the source leave-one-out residual variance, lower-bounded before multiplication by $(1/255)^2$. The proxy uses the uniform-phase covariance $I/2$ of the Fourier features; selection depends on source fits, not target pixel values.

For each object--mask pair, we simulate 4,096 training and 1,024 independent holdout observations. Phases are sampled uniformly from the 720-point source grid. Added Gaussian noise has source residual standard deviation multiplied by $0,.5,1$, or $2$, with equal counts. The common regression target is the all-input source posterior mean with variance multiplier four, expressed in an orthonormal basis of the target coefficient space. We cluster these targets into 32 groups, fit linear discriminant scores with a shared within-group covariance, and assign simulations using those scores. In each assigned region, covariance-weighted reduced-rank ridge regression fits the affine map. Configured routing uses whitened pilot statistics; nonlinear routing uses all 80 pixels through their 18-dimensional statistics. Both sides use the same simulation data, target clusters, three training seeds, and grids for discriminant ridge $\{.001,.01,.1\}$ and regression ridge $\{10^{-4},.01,.1\}$. Their source holdout errors select the two ridge parameters. For the nonlinear library, the region can change with main observations, so rank two describes each local map rather than the full predictor's main dependence.

\paragraph{Random streams and numerical conventions.}
Reuse the masks in Appendix~\ref{app:measuredviews}. For object identifier $o$, mask index $m\in\{0,1,2\}$ and fitted-seed index $s\in\{0,1,2\}$, NumPy PCG64 uses $1410000+100o+m$ for training observations and an offset of 30000 for holdout observations. Draw phase indices, shuffle the balanced noise multipliers, then draw Gaussian noise. Clustering uses seed $1440000+1000o+100m+7s+K$, one $k$-means++ initialization and 30 Lloyd updates. Replace empty clusters with the farthest training targets; final clusters must be nonempty.

Pilot whitening scales the right singular vector of $C_P$ associated with $\sigma_j$ by $(\nu+\sigma_j^2/2)^{-1/2}$, suppressing values up to machine epsilon times $\max(18,|P|)\sigma_1$. Each ridge multiplies its input's mean coordinate variance over all training simulations. Discriminant scores include empirical log class frequencies; empty assigned regions use all simulations for local regression. Search ridge grids in the stated order and retain the first holdout-loss minimizer. Both COIL development and frozen ALOI evaluation use these conventions.

\paragraph{Development and implementation.}
COIL-20 development selected 48 pilot and 32 main observations, with 32 rank-two maps, after comparing neural, local and hierarchical readouts. On 1,080 tasks, the configured and nonlinear libraries have MSEs $.0031791$ and $.0031665$, respectively, with mean object-risk ratio $1.0008$ [.9980,1.0038]. Their online times are $.7588$ and $.8156\,\mu$s, giving a ratio of $.9304$ [.9250,.9356]. Shuffled and cycled inputs give ratios of $.9527$ [.9479,.9578] and $.9522$ [.9463,.9578]. These are development results; faster rank-one libraries missed the same reference-accuracy tolerance.

Both libraries use float64 native C. Timing on source inputs selects between equivalent direct and factored routing implementations, with offsets and decoder matrices precomputed. Calls include indexing, routing, main aggregation, output allocation and decoding. These finite-library predictors use a 48/32 split, whereas the exact readout above uses 16/64.

\subsubsection{Frozen evaluation on new objects}\label{app:aloieval}
We fixed the architecture, comparison families and evaluation protocol before downloading the ALOI views \citep{geusebroek2005aloi}. Forty objects were selected from the 1,000 identifiers before inspecting their images, and all were retained. Their identifiers are 28, 137, 145, 174, 193, 199, 205, 259, 264, 279, 320, 329, 339, 345, 395, 401, 441, 443, 455, 473, 511, 517, 586, 600, 624, 652, 704, 731, 737, 752, 787, 851, 868, 903, 921, 923, 955, 957, 984 and 993. The grayscale view archive provides 72 poses per object. We resize the full $192\times144$ images to $32\times32$ by box averaging and divide the resulting 8-bit values by 255. With zero-based pose indices, the 36 even poses fit the source curve, indices $1\bmod4$ supply 18 validation views, and indices $3\bmod4$ supply 18 test views. Three fixed masks retain 80 observed and 944 target pixels. Object identity is known, and each new object receives its own source fit; target pose is hidden. This yields 2,160 test tasks and three fitted seeds per task.

The configured architecture and the nonlinear $K=32$ rank-two library are frozen from COIL development. Additional nonlinear candidates have local rank zero or one, or use the full source posterior mean. The original exact rank-two configured readout with source-selected 64/16 allocation is the accuracy reference, with its variance multiplier one unchanged. Validation requires the upper endpoint of the 95\% interval for the mean object-risk ratio to this reference to be at most $1.01$, together with the same tolerance on each seed's aggregate MSE. Eligible nonlinear families are ordered by complete online time. On ALOI, the reference-risk upper endpoints are $1.1885$ for the configured library and $2.6247,1.2374,1.2125,1.1998$ for nonlinear ranks zero, one, two and the full posterior mean. Hence validation produces no eligible family. The full posterior mean, which has the smallest upper endpoint among nonlinear candidates, is retained as a diagnostic; the frozen rank-two pair is evaluated as prespecified.

\paragraph{Accuracy and aggregation.}
We average losses over seeds, masks and views within each object, then average either object MSEs or their paired ratios. Intervals use 10,000 paired object resamples. Table~\ref{tab:aloirisk} reports all families. The frozen rank-two pair has nearly equal risk, but the configured library exceeds the $1.01$ exact-reference tolerance. Averaging ratios weights objects differently from averaging MSEs: object 441, for example, has MSE $3.27\times10^{-5}$ against the reference's $1.41\times10^{-5}$, giving a ratio of $2.316$.

\begin{table}[htbp]\centering\small
\caption{All ALOI accuracy comparisons. Ratios divide the configured library's risk by the listed comparator's risk within each object, then average objects.}\label{tab:aloirisk}
\begin{tabular}{@{}lrr@{}}\toprule
Predictor & MSE ($\times10^3$) & Configured/comparator risk [95\%]\\\midrule
Configured library & .5413 & ---\\
Nonlinear library, local rank zero & .6966 & .7286 [.6715,.7792]\\
Nonlinear library, local rank one & .5444 & .9881 [.9739,.9978]\\
Nonlinear library, local rank two & .5410 & .9995 [.9978,1.0009]\\
Full nonlinear posterior mean & .5330 & 1.0251 [1.0131,1.0375]\\
Exact configured reference, 64/16 & .5434 & 1.0361 [.9808,1.1182]\\\bottomrule
\end{tabular}\end{table}

\paragraph{Complete online timing.}
On the same Intel CPU as above, one pinned core executes float64 kernels with one BLAS thread. Models and inputs are resident. Each method receives three warm-up calls followed by nine randomly interleaved measurements per input. A second prespecified condition cycles through different inputs over nine passes. We take task medians, average within objects and across seeds, and bootstrap the paired object ratios. The frozen rank-two pair gives $.7725$ versus $.8194\,\mu$s and $.8306$ versus $.8871\,\mu$s in the two conditions (Table~\ref{tab:aloitiming}). The full posterior mean takes about $10.4\,\mu$s, with lower error; that timing contrast is not an equal-accuracy comparison.

Precomposing each decoder to reuse routing statistics preserves both models and their source-selected routing variants, with maximum prediction change $5.32\times10^{-14}$. Table~\ref{tab:aloitiming} reports paired replays under both input orders; symmetric reuse retains about $5\%$ savings.

\begin{table}[htbp]\centering\small
\caption{ALOI complete online calls for the frozen rank-two pair. Times in $\mu$s average task medians. ``Cycled'' alternates inputs across nine passes; ``repeated'' interleaves nine calls at each input. Replay rows follow the original evaluation.}\label{tab:aloitiming}
\begin{tabular}{@{}llrrl@{}}\toprule
Implementation & Order & Configured & Nonlinear & Time ratio [95\%]\\\midrule
Original evaluation & Repeated & .7725 & .8194 & .9429 [.9389,.9470]\\
 & Cycled & .8306 & .8871 & .9366 [.9301,.9427]\\\midrule
Replay: both original & Repeated & .7423 & .7962 & .9324 [.9287,.9359]\\
 & Cycled & .8044 & .8670 & .9280 [.9235,.9323]\\
Replay: both reuse statistics & Repeated & .7607 & .8004 & .9505 [.9471,.9537]\\
 & Cycled & .8214 & .8661 & .9485 [.9443,.9527]\\
Replay: original configured, & Repeated & .7642 & .8225 & .9292 [.9256,.9327]\\
\quad reused nonlinear & Cycled & .8252 & .8883 & .9292 [.9253,.9332]\\\bottomrule
\end{tabular}\end{table}

\paragraph{Numerical checks.}
All exported libraries agree with their source-level implementation within $1.44\times10^{-15}$. Fixed-pilot affinity and staged main-readout checks agree within $10^{-15}$; all configured main maps have rank at most two. Dense conditional calculations reproduce the exact 64/16 reference within $1.94\times10^{-13}$. Saved predictions reproduce every reported risk, and all source, validation and test frames are disjoint.

\subsubsection{Source costs and separated execution}\label{app:precomputedcost}
\paragraph{Source construction and reuse.}
We separately rebuild the two fixed rank-two families with the same source data and ridge grids, counting source-curve fitting, simulation, posterior targets, clustering, method-specific fitting and export. For an independently deployed object--mask--seed context, mean measured construction costs are $133.01$ ms for configuration and $129.53$ ms for the nonlinear library, an excess of $3.47$ ms. These values count common work for each independently deployed context rather than dividing shared work among three experimental seeds. NumPy, SciPy and Torch each use one thread.

The excess construction cost breaks even after about 61,000--74,000 calls per unchanged context using the original savings. Symmetric statistic reuse adds $.1029$ ms net precomputation, giving about 80,000--90,000 calls. These totals exclude validation/search, serialization, installation and cold starts. Inference arrays occupy $.746$ MiB for the configured library and $.750$ MiB for the nonlinear library.

\paragraph{Acquisition and communication.}
Equation~\eqref{eq:precomputedreadout} can be split between acquisition and host execution. The host receives the 48 pilot values, selects $j$, and prepares the intercept. The acquisition side computes $W_{j,M}z_M$ using two accumulators and 64 multiply--accumulates, then returns two scalars for decoding. The nonlinear library can instead receive the common 18-dimensional linear statistic for its routing and local maps, requiring 1,440 acquisition-side multiply--accumulates. The routing and readout matrices of all 360 fitted rank-two nonlinear libraries have joint linear rank 18, and this statistic suffices to reproduce their predictions.

With float64 transmission, configuration uploads 400 bytes and either downloads the $2\times32$ main matrix (512 bytes) or uses a preloaded bank and a one-byte index. The latter requires 16 KiB of acquisition-side coefficients, versus 11.25 KiB for the nonlinear statistic. The nonlinear summary uploads 144 bytes without feedback. In a serial execution model, let $H$ be the host-time difference, $F_{\rm fb}$ the added feedback and scheduling delay, $c$ the acquisition-side time per multiply--accumulate, and $B_u,B_d$ the link rates in bits per second. The latency difference against the nonlinear summary path is
\[
 \Delta T=H+F_{\rm fb}+\frac{2048}{B_u}
       +\frac{4096}{B_d}-1376c,
\]
with 4096 replaced by 8 for the preloaded bank. The resident-input CPU difference cannot be substituted for $H$, since the CPU calls include accumulation as well as host work.

The actual ALOI observations admit a more compact exact encoding: every observed value is an 8-bit integer divided by 255. Sending all 80 raw pixels therefore costs 80 bytes. Configuration uploads 48 raw pilot bytes and two float64 main summaries, totaling 64 bytes. With a preloaded bank and one-byte feedback, the net payload reduction is 15 bytes per task. Relative to raw upload, the serial difference becomes
\[
 \Delta T=H_{\rm raw}+F_{\rm fb}-\frac{128}{B_u}
       +\frac{8}{B_d}+64c.
\]
This encoding reproduces all 172,800 observed test values exactly. The equations account for payload and arithmetic; physical acquisition, link latency and energy are unmeasured.

\subsubsection{Direct native comparison with Gaussian readouts}\label{app:nativegp}
We compare the frozen libraries with source-feature Gaussian rules on the previously inspected 40-object ALOI cohort, using the same 80 observations and 944 targets. The GP covariance is fitted from the same 36 source views. For each Gaussian model, 18 validation views per object select a global nugget ratio from $10^{-6},\ldots,1$. The full GP and all three constrained models, with main ranks $2,8,16$, select $.1$. The constrained models use the library's fixed split of 48 pilot and 32 main pixels; the full GP uses all observations. We freeze parameters and implementation choices before computing test comparisons.

Both libraries reuse their routing statistics. We compile the libraries and the dense and factored GP maps in one float64 C extension, using identical flags and dot-product kernels. Timing on source inputs selects the factored full GP over native dense and NumPy/BLAS alternatives. One pinned CPU core runs nine randomized, interleaved repeats per input and library seed, under repeated-input and cycled-input orders. Calls include allocation and all prediction work from resident inputs to 944 outputs. Intervals use 10,000 paired object resamples, with the three library seeds retained as replicates within each object.

\begin{table}[htbp]\centering\small
\caption{Common-kernel ALOI comparison. CPU times ($\mu$s) average task medians over 2,160 tasks and three frozen library seeds. Gaussian ranks constrain the conditional main map.}\label{tab:nativegp}
\begin{tabular}{@{}lrrr@{}}\toprule
Predictor & MSE ($\times10^3$) & Repeated & Cycled\\\midrule
Configured library, $R=2$ & .5413 & .836 & .920\\
All-input nonlinear library & .5410 & .880 & .963\\
Gaussian, $R=2$ & .8403 & 4.007 & 4.026\\
Gaussian, $R=8$ & .8334 & 4.022 & 4.040\\
Gaussian, $R=16$ & .8311 & 4.019 & 4.039\\
Full GP, factored & .8310 & 4.037 & 4.057\\
Full GP, native dense & .8310 & 5.787 & 5.797\\
Full GP, NumPy/BLAS & .8310 & 6.428 & 6.432\\\bottomrule
\end{tabular}\end{table}

The configured library has a mean object-risk ratio of $.5373$ [.4627,.6133] relative to full GP. It improves on 39/40 objects and reduces aggregate MSE by $34.9\%$. The paired MSE difference is $-.2896\times10^{-3}$ [$-.4018,-.1937$]$\times10^{-3}$. The corresponding mean object-time ratios are $.2071$ [.2059,.2083] for repeated and $.2269$ [.2258,.2281] for cycled inputs. Relative to the nonlinear library, the corresponding ratios are $.9493$ [.9455,.9533] and $.9563$ [.9527,.9599]. Frozen library losses reproduce exactly; all GP native paths agree with direct Gaussian prediction within $3.1\times10^{-14}$. The factorization of the combined pilot/main GP map has rank 35. These online gains complement the source-construction and exact-reference accuracy results above.

\subsection{External Gaussian models and readout capacity}\label{app:gpcomparison}
The external comparison asks how much prediction accuracy a Gaussian source model retains at different main-readout capacities. We evaluate standard Gaussian process (GP) regression \citep{rasmussen2006gaussian}, followed by optimal rank-constrained readouts of its source-feature model. All use the same 20 objects, 36 source/18 validation/18 test views per object, three masks, 80 observed pixels and 944 targets as Appendix~\ref{app:measuredviews}. Target pose remains hidden. Each GP receives all source images for its object, with no cross-object pretraining or additional target information. The capacity analysis was specified after the complete GP results were known; both are supplementary analyses on the previously evaluated collection. Table~\ref{tab:gpcapacitymain} summarizes the capacity comparison.

\begin{table}[htbp]\centering\small
\caption{COIL-20 prediction from the same 80 pixels. MSE ($\times10^3$) averages objects. Uncapped GP main ranks are 24--35 (source-feature) and 64 (spatial).}\label{tab:gpcapacitymain}
\begin{tabular}{@{}lrrr@{}}\toprule
Predictor & Rank 2 & Rank 8 & Uncapped\\\midrule
Configured & 3.280 & 3.185 & ---\\
Matched fixed & 3.777 & 3.426 & ---\\
Source-feature Gaussian & 5.696 & 3.869 & 3.195\\
Spatial GP & --- & --- & 12.490\\
All-input nonlinear & --- & --- & 3.142\\\bottomrule
\end{tabular}\end{table}

Let $m$ be the pixelwise mean of the 36 source images, $O$ the 80 observed positions and $T$ the targets. Both baselines return the exact posterior mean
\[
 \widehat x_T=m_T+K_{TO}(K_{OO}+\nu I)^{-1}(y_O-m_O).
\]
The kernel and mean are fixed before observing the target responses. Thus the main dependence is affine, although its matrix is not constrained to rank two. The nugget $\nu$ models working residual uncertainty; no artificial observation noise is added. Cholesky solves implement the predictor, and all reported predictions are unclipped.

\paragraph{Kernels and validation.}
The spatial GP uses squared-exponential or Mat\'ern-$5/2$ covariance on pixel coordinates, with isotropic length scale in $\{1,2,3,4,6,8,12\}$ pixels. Its amplitude $s^2$ is the mean source sample variance across pixels, lower-bounded by $(1/255)^2$. The source-feature GP uses the linear kernel $K_{pq}=f_p^Tf_q$, with $f_p=(x_1(p)-m_p,\ldots,x_{36}(p)-m_p)/\sqrt{35}$; this is the source sample covariance. Both search $\nu/s^2\in\{10^{-6},10^{-5},\ldots,1\}$. Each family selects one global configuration by equal-object validation MSE over all three masks and freezes it before test evaluation. The selected spatial kernel is Mat\'ern-$5/2$ with length three; both selected nugget ratios are $0.1$. The source-feature GP is a single Gaussian model, independent of the original Fourier latent-angle mixture, pilot posterior and conditional reduced-rank regression.

\begin{table}[htbp]\centering\small
\caption{COIL-20 external comparison on shared data and masks. MSE is the equal-object mean, averaging frames and masks within each object. Main ranks for GPs are numerical ranks of their exported target-by-main matrices across the 60 object--mask pairs. The original matched fixed control shares the configured model and nonlinear pilot means.}\label{tab:gpcomparison}
\begin{tabular}{@{}lrr@{}}\toprule
Predictor & Main dependence / rank & MSE ($\times10^3$)\\\midrule
Configured & Affine / 2 & 3.280\\
Matched fixed & Affine / 2 & 3.777\\
All-input nonlinear & Nonlinear & 3.142\\
Spatial GP & Affine / 64 & 12.490\\
Source-feature GP & Affine / 24--35 & 3.195\\\bottomrule
\end{tabular}
\end{table}

\paragraph{Paired results.}
We resample the 20 objects 10,000 times, keeping each object's frames and masks together. Relative to configured rank two, the spatial GP's mean MSE difference (GP minus configured) is $9.210\times10^{-3}$ with a 95\% interval $[6.924,11.475]\times10^{-3}$; configuration improves all 20 objects. For the source-feature GP, the difference is $-.085\times10^{-3}$ with interval $[-.272,.084]\times10^{-3}$, and the GP improves 13 objects. The configured method's mean within-object relative gain against this GP is $-12.80\%$ [$-25.62,-2.33$]; this averages ratios and differs from the ratio of the two mean MSEs. These intervals describe the evaluated collection. The source-feature GP shows that a larger fixed main matrix can be competitive, while the matched rank-two comparison isolates the benefit of pilot-dependent matrix configuration.

\paragraph{Optimal Gaussian readouts at fixed rank.}
Partition the observations into the same 16 pilot values $Z$ and 64 main values $U$, and write $X$ for the 944 targets. Under the fitted source-feature Gaussian model, let $m_X(z),m_U(z)$ be the conditional means, $C=\Cov(X,U\mid Z)$ and $S=\Cov(U\mid Z)$. The nugget makes $S$ positive definite. The optimal readout with main rank at most $R$ is
\[
 \widehat X_R=m_X(Z)+B_R\{U-m_U(Z)\},\qquad
 B_R=[CS^{-1/2}]_R S^{-1/2}.
\]
This is reduced-rank regression under the Gaussian model, using covariance-weighted approximation rather than direct truncation of the full GP coefficient matrix. The conditional covariances do not depend on the pilot values, so $B_R$ is fixed. Both conditional means still use every pilot observation. At $R=64$, the rule equals the full source-feature GP.

We evaluate all $R\in\{1,2,4,8,16,32,64\}$. Each rank independently selects a global nugget ratio from the original seven-point grid using validation MSE, before test evaluation. Every rank selects $0.1$. The configured and matched fixed entries at ranks two and eight in Table~\ref{tab:gpcapacitymain} are the original frozen results, with no new tuning.

\begin{table}[htbp]\centering\small
\caption{Complete Gaussian capacity curve on COIL-20. Each entry is the equal-object test MSE after validation selection at that rank.}\label{tab:gpcapacityfull}
\begin{tabular}{@{}lrrrrrrr@{}}\toprule
Main-rank cap & 1 & 2 & 4 & 8 & 16 & 32 & 64\\\midrule
MSE ($\times10^3$) & 6.421 & 5.696 & 4.716 & 3.869 & 3.338 & 3.199 & 3.195\\\bottomrule
\end{tabular}
\end{table}

At rank two, the paired MSE difference (Gaussian minus configured) is $2.416\times10^{-3}$ with a 95\% object-bootstrap interval $[1.707,3.138]\times10^{-3}$. Configuration improves 19/20 objects, with mean within-object relative gain $40.95\%$ [$32.68,49.21$]. At rank eight the difference is $.685\times10^{-3}$ with interval $[.442,.940]\times10^{-3}$, and the relative gain is $13.89\%$ [$3.86,21.91$], with 18/20 improvements. Increasing the fixed Gaussian matrix's capacity closes the mean-MSE gap. Since its source model also differs, these comparisons characterize the capacity tradeoff; the original matched fixed control remains the comparison that isolates matrix adaptation.

The implementation uses CPU float64 with one thread. A feature-space Bayesian linear-regression check agrees with the full GP solve to $1.5\times10^{-13}$. The rank-constrained implementation reproduces full GP predictions within $5.3\times10^{-14}$ and satisfies the conditional excess-risk identity given by the discarded squared singular values within $2.5\times10^{-14}$. The exported main maps obey the rank cap and are affine for a fixed pilot; source, validation and test views are disjoint. All validation candidates, selections and per-object test losses are retained with the experiment.

\subsection{Pilot localization and geometric covariance on captured views}\label{app:geometrybridge}
The conditional rule in Section~\ref{sec:configured} uses the uncertainty left by the pilot. We examine how the geometry of the fitted COIL-20 curves explains this uncertainty and the resulting readout. This supplementary diagnostic was specified after the original COIL results were known. It reuses all 20 objects, three masks and 18 test poses, with $k\in\{4,8,16,32,48,64\}$ pilot pixels drawn in the original order from the same 80 observations. The resulting $20\times3\times18\times6=6,480$ tasks retain 944 targets, rank two, and the original degree-nine models fitted to 36 source views with variance multiplier one. No object, model, budget or predictor is selected using the diagnostic.

\paragraph{Exact posterior and local probes.}
Let $f(\theta)$ denote the fitted image curve, and $f_X$ its target coordinates. The original 720-phase posterior $p(\theta\mid Z)$ gives the exact conditional means and covariances within this working model. Write $\bar\theta$ for its circular mean, $\Delta$ for the angle difference wrapped to $[-\pi,\pi)$, $r=(\mathbb E[\Delta^2\mid Z])^{1/2}$ for angular RMS, and $s^2=\operatorname{Var}(\Delta\mid Z)$. Derivatives below are evaluated at $\bar\theta$. With $P_N$ the orthogonal projector perpendicular to $f'_X$, the exact target normal variance and its second-order Gaussian prediction are
\[
 N_{\rm exact}=\operatorname{tr}\{P_N\operatorname{Cov}(f_X(\theta)\mid Z)\},
 \qquad N_G=\frac{s^4}{2}\|P_N f''_X\|^2.
\]
We compare their ratio $N_G/N_{\rm exact}$ and the full covariance approximation
\[
 \Sigma_G=s^2 f'f'^T+\frac{s^4}{2}f''f''^T.
\]
To distinguish Taylor truncation from the Gaussian moment approximation, we also compute $T_q=\operatorname{Cov}(\sum_{j=1}^q f^{(j)}\Delta^j/j!\mid Z)$ for $q=1,2,3$, using the exact posterior polynomial moments. Each probe retains the original exact conditional means and replaces only the signal covariance in the rank-two readout; the main-observation noise term is unchanged. These probes diagnose the covariance approximation, rather than introducing complete alternative predictors with newly estimated means.

\paragraph{Localization and approximation error.}
The RMS bins were fixed before computing the diagnostic, and all are reported in Table~\ref{tab:geometrybins}. In the $r<.1$ bin, comprising 3,476 tasks across all 20 objects, the median $N_G/N_{\rm exact}$ is $1.006$; the median of the 20 object-specific medians is $1.008$. The median relative target-covariance error of $\Sigma_G$ is $5.11\%$. Local derivatives thus explain the normal uncertainty when the pilot localizes the fitted posterior. For diffuse posteriors, distant phases contribute to covariance and the local expansion can overestimate it by orders of magnitude.

\begin{table}[htbp]\centering\small
\setlength{\tabcolsep}{5pt}
\caption{All prespecified angular-RMS bins. The last five columns are task medians; covariance error is relative Frobenius error on target coordinates. Every bin contains all 20 objects. These are descriptive summaries of repeated tasks.}\label{tab:geometrybins}
\begin{tabular}{@{}lrrrrrr@{}}\toprule
RMS (radians) & Tasks & $N_G/N_{\rm exact}$ & $\Sigma_G$ error & $T_1$ error & $T_2$ error & $T_3$ error\\\midrule
$[0,.1)$ & 3476 & 1.006 & .0511 & .0547 & .0499 & .00430\\
$[.1,.25)$ & 704 & 3.427 & 2.215 & 1.692 & 8.290 & 47.59\\
$[.25,.5)$ & 451 & 20.00 & 20.22 & 6.638 & 82.61 & 1831\\
$[.5,1)$ & 602 & 215.9 & 240.1 & 23.05 & 934.7 & 39656\\
$[1,\pi)$ & 1247 & 2115 & 2990 & 83.77 & 2520 & 155305\\\bottomrule
\end{tabular}\end{table}

\begin{samepage}
\paragraph{Consequences for prediction.}
We evaluate each probe's conditional risk under the original exact posterior, and separately measure its held-out image MSE. In the localized bin, the excess of mean conditional risk over the optimal rank-two rule, divided by that rule's mean risk, is $6.61\%$ for $\Sigma_G$, $9.05\%$ for $T_1$, $46.70\%$ for $T_2$ and $103.85\%$ for $T_3$. Thus a smaller median covariance error does not imply smaller average prediction risk: the readout also depends on the main covariance and its inverse. Retaining more Taylor terms does not consistently improve the predictor.\par
\end{samepage}

Table~\ref{tab:geometrybudgets} gives every budget. Increasing the pilot makes localization more frequent, but neither held-out MSE nor the benefit of a higher-order probe is monotone. At $k=4$, the Gaussian probe has MSE $11.063\times10^{-3}$ versus $5.435\times10^{-3}$ for the exact posterior readout. At $k=64$ these become $3.218\times10^{-3}$ and $3.172\times10^{-3}$, while the cubic probe gives $3.274\times10^{-3}$.

\begin{table}[htbp]\centering\small
\setlength{\tabcolsep}{6pt}
\caption{Full COIL-20 budget scan for the covariance probes. Each row contains 1,080 tasks. MSE ($\times10^3$) averages poses and masks within objects, then weights objects equally. ``Local'' is the fraction with angular RMS below $.1$ radians. All probes retain the exact posterior means.}\label{tab:geometrybudgets}
\begin{tabular}{@{}rrrrrrr@{}}\toprule
$k$ & Local (\%) & Exact & $\Sigma_G$ & $T_1$ & $T_2$ & $T_3$\\\midrule
4 & 1.30 & 5.435 & 11.063 & 11.570 & 11.063 & 12.149\\
8 & 11.85 & 3.671 & 5.269 & 5.521 & 5.268 & 5.798\\
16 & 44.44 & 3.280 & 3.651 & 3.701 & 3.652 & 3.783\\
32 & 78.52 & 3.163 & 3.224 & 3.236 & 3.219 & 3.251\\
48 & 90.09 & 3.189 & 3.208 & 3.211 & 3.216 & 3.225\\
64 & 95.65 & 3.172 & 3.218 & 3.209 & 3.217 & 3.274\\\bottomrule
\end{tabular}\end{table}

\paragraph{Numerical checks and interpretation.}
The exact readout reproduces every original object-by-budget MSE within $1.6\times10^{-16}$. Its conditional-risk calculation agrees with target variance minus the two largest squared singular values of the whitened cross-covariance within $9.1\times10^{-17}$. A separate algebraic implementation checks derivatives, normal variance and both covariance constructions on 180 tasks, with maximum relative discrepancy below $2.5\times10^{-12}$. Computation uses CPU float64 with one BLAS thread.

This diagnosis connects localization, curvature, conditional moments and readout behavior in the same source-fitted model and observation protocol. It is a post-hoc mechanism analysis on previously inspected data. The normal-variance ratio and conditional risks refer to that fitted model; held-out MSE refers to captured images. The geometric minimax constants and budget exponents are tested by the Gaussian experiments in Appendix~\ref{app:budgetstaircase}--\ref{app:matchedreadout}.

\subsection{Conditional geometry on independent captured images}\label{app:predictivegeometry}\label{app:independentgeometry}
We test whether source conditional covariance predicts real-image uncertainty and whether adaptive predictive directions improve fixed-rank prediction. After development on 100 ALOI objects, we froze the protocol and selected 200 further objects by hash order, excluding all 140 previously used objects. Each supplies 36 even-indexed source and 36 odd-indexed evaluation views, resized to $32\times32$ grayscale pixels. Three fixed masks define 80 observed and 944 target pixels. We vary the pilot budget over $k\in\{4,8,16,32,48,64\}$, with $k=16$ as the primary setting. The rank-two readouts use degree-nine source Fourier curves, 720 phases and source leave-one-out working variance floored at $(1/255)^2$. Expanded protocols, full tables and case plots accompany the code under \texttt{evidence/}.

\paragraph{Covariance prediction.}
To construct an evaluation reference, we place a uniform prior on the 36 held-out images $x_j$ and add independent Gaussian observation noise. The resulting pilot-only weights are $p_j(z)\propto\exp\{-\|z-x_{j,Z}\|^2/(2\sigma^2)\}$. The real target pixels determine the reference covariance $C_{\rm data}(z)$ and are used only for evaluation. Two noise draws per view and mask are shared across budgets. The source model independently predicts the full covariance $C_{\rm src}(z)$ using known $\sigma$. The control $\bar C_{\rm data}$ averages reference covariances over 72 queries per object/mask/budget/noise level: it is the evaluation-informed optimal constant matrix for squared Frobenius loss.

Let $E_o^{\rm src},E_o^{\rm const}$ be each object's mean squared covariance errors over 216 queries. The preset primary test requires lower equal-object mean error and a majority of objects improving; both criteria pass at $k=16$ (Table~\ref{tab:predictivecovariance}). Mean Frobenius alignment at $\sigma=.10$ is $.923$. Intervals use 10,000 object bootstraps. Reported gains compare mean errors. Per-object error ratios and results for every budget are retained in \texttt{evidence/predictive\_covariance.csv}, since small denominators and diffuse small-pilot posteriors can make those ratios unstable.

\begin{table}[htbp]\centering\small
\setlength{\tabcolsep}{5pt}
\caption{Primary covariance test on 200 independent ALOI objects, $k=16$, 43,200 queries per noise level. Errors are equal-object mean squared Frobenius errors; gain compares these means.}\label{tab:predictivecovariance}
\begin{tabular}{@{}rllrr@{}}\toprule
$\sigma$ & Errors (source / constant) & Gain (\%), 95\% CI & Mean ratio & Wins\\\midrule
.10 & .9972 / 2.5668 & 61.15 [53.53,68.68] & .477 & 189/200\\
.05 & .8456 / 1.4809 & 42.90 [32.04,53.03] & .480 & 180/200\\\bottomrule
\end{tabular}\end{table}

\paragraph{Adaptive predictive directions.}
On unperturbed images, write $C(z)=\Cov(X,U\mid z)$, $S(z)=\Cov(U\mid z)$ and $K(z)=C(z)S(z)^{-1}C(z)^T$ under the source model. For a fixed rank-two target projector $P$, the optimal matrix is $PC(z)S(z)^{-1}$, with mean risk reduction $\operatorname{tr}\{P\E K(Z)\}$. The source-optimal fixed-subspace control is therefore
\[
 P_* = \text{projector onto the leading two eigenvectors of }\E_{\rm src}K(Z),
 \qquad B_{\rm sub}(z)=P_*C(z)S(z)^{-1}.
\]
We estimate the expectation from 2,048 source-only simulations with stratified phases and antithetic working noise, before loading evaluation images. Both methods retain rank two, conditional means and pilot-adaptive coefficients; only full configuration changes the target subspace. At $k=16$, full configuration achieves a mean within-object gain of $25.62\%$ [23.88,27.42], with all 200 objects improving, meeting the preset prediction criterion. Against the matched-fixed matrix the gain is $27.48\%$ [25.60,29.38], with 199/200 improvements.
\begin{table}[htbp]\centering\small
\setlength{\tabcolsep}{5pt}
\caption{Unperturbed captured-image prediction on the same 200 objects. Each row has 21,600 tasks; MSE ($\times10^3$) weights objects equally. Gain and its 95\% object-bootstrap interval compare full configuration with the fixed-subspace control. Every method has main rank two and shares the conditional means.}\label{tab:predictivesubspace}
\begin{tabular}{@{}rrrrlr@{}}\toprule
$k$ & Configured & Fixed subspace & Fixed matrix & Gain (\%) & Wins\\\midrule
4 & 1.9315 & 2.2717 & 2.2801 & 8.07 [6.65,9.56] & 197\\
8 & 0.9496 & 1.3183 & 1.3401 & 26.66 [24.57,28.82] & 200\\
16 & 0.7326 & 0.9561 & 0.9792 & 25.62 [23.88,27.42] & 200\\
32 & 0.4987 & 0.5898 & 0.6037 & 19.00 [17.01,20.99] & 196\\
48 & 0.4427 & 0.4846 & 0.4951 & 10.65 [9.15,12.24] & 190\\
64 & 0.4127 & 0.4247 & 0.4292 & 3.95 [2.99,4.97] & 180\\
\bottomrule\end{tabular}
\end{table}

\paragraph{Full covariance versus local approximation.}
A separately prespecified test on the preceding 100 objects supports using the full source covariance. At $k=16$, its mean within-object gain over first order is $55.50\%$ [51.89,59.05], whereas second order increases risk by $5.55\%$ [2.87,8.38]. Neither second-order approximation improves on first order against the independent local covariance reference. The complete covariance and prediction tests, including every budget and localization bin, are in \texttt{evidence/independent\_covariance.csv}, \texttt{evidence/independent\_prediction.csv} and the extended protocols.

\subsection{Prospective prediction of the nonlinear budget}\label{app:budgetprediction}
For pilot $Z_k$, remaining main pixels $U_k$ and target $X$, write $C_k=\Cov(X,U_k\mid Z_k)$, $S_k=\Cov(U_k\mid Z_k)\succ0$, $T_k=C_kS_k^{-1/2}$, and let $s_j$ denote decreasing singular values. The optimal rank-$R$ conditional readout in \eqref{eq:conditionalreadout} has risk

\begin{equation}\label{eq:budgetforecast}
 \Psi_R(k)=\E\operatorname{tr}\Cov(X\mid Z_k)
             -\E\sum_{j=1}^R s_j(T_k)^2,
 \qquad \Delta_R(k)=\Psi_R(k)-\Psi_R(64),
\end{equation}

The centered conditional loss is $\operatorname{tr}\Cov(X\mid Z_k)+\|BS_k^{1/2}\|_F^2-2\langle BS_k^{1/2},T_k\rangle$; minimizing retains the leading $R$ singular components. With $U=X+N(0,I/r)$ and no rank cap, each target-covariance eigenvalue contributes $\lambda/(1+r\lambda)$, recovering \eqref{eq:bayesbridge}. Geometry controls how this spectrum scales with $k$; here the full source-fitted spectrum gives finite-budget forecasts.

Let $Q$ have orthonormal columns spanning the source target Fourier coefficients. Every prediction lies in this subspace, so

\begin{equation}\label{eq:budgetfloor}
 \E\|\widehat X_k-X\|^2
 =\E\|Q^T\widehat X_k-Q^TX\|^2
  +\E\|(I-QQ^T)X\|^2.
\end{equation}

The second term cancels from budget differences, although in-span model error and posterior errors remain. We therefore forecast $\Delta_R(k)$ and compare it with risk differences on real targets.

\paragraph{Frozen protocol and controls.}
Development on the 100 previously inspected objects in Appendix~\ref{app:independentgeometry} fixed the risk-difference endpoint, tolerances, controls and code before inspecting 200 further hash-selected objects, excluding all 340 earlier ALOI objects. Each object supplies 36 source and 36 evaluation views. Rank-two readouts use three fixed 80-pixel masks, 944 targets and budgets $k\in\{4,8,16,32,48,64\}$. Degree-nine source curves use a 720-phase prior and known Gaussian observation noise $\sigma=.10$ (primary) or $.20$.

For each object, mask and noise level, we compute the forecast and budget decision from 2,048 source-only simulations before loading evaluation images. Evaluation uses 16 pilot-noise draws per real view, shares the 80 noisy observations across budgets and integrates main-noise loss analytically. All objects and budgets are retained. Forecast errors average the five nonreference budgets and masks within objects; NRMSE divides by the RMS actual risk difference. All intervals use 10,000 object bootstraps.

The leading-direction ablation retains only the largest full-image conditional-covariance direction in its forecast, while keeping exact means, the actual full readout and main-noise loss. Three stronger controls use development losses to fit a scalar correction to this forecast, budget-specific coefficients multiplying source target variance, or a common risk-difference curve. Full geometry uses no loss calibration. At primary noise, its NRMSE upper endpoint is below the preset $.35$ threshold, and paired forecast-error improvement intervals against all three calibrated controls are positive (Table~\ref{tab:budgetforecasts}).

\begin{table}[H]\centering\small
\setlength{\tabcolsep}{6pt}
\caption{Forecasts of the real risk difference relative to $k=64$. NRMSE normalizes by the RMS of actual differences across five budgets, three masks and 200 objects. Intervals resample objects. The last column counts objects where full geometry has smaller mean squared forecast error at $\sigma=.10$. Calibrated controls use only development evaluation losses.}\label{tab:budgetforecasts}
\begin{tabular}{@{}llll@{}}\toprule
Forecast & NRMSE, $\sigma=.10$ & NRMSE, $\sigma=.20$ & Full wins\\\midrule
Full geometry & 0.151 [0.098,0.201] & 0.076 [0.062,0.091] & ---\\
Leading direction & 0.967 [0.963,0.971] & 0.958 [0.952,0.965] & 198/200\\
Calibrated direction & 0.714 [0.675,0.757] & 0.777 [0.721,0.852] & 199/200\\
Source total variance & 0.530 [0.487,0.582] & 0.442 [0.402,0.479] & 199/200\\
Common budget curve & 0.770 [0.736,0.804] & 0.801 [0.769,0.834] & 199/200\\
\bottomrule\end{tabular}\end{table}

\begin{figure}[H]\centering
\includegraphics[width=\linewidth]{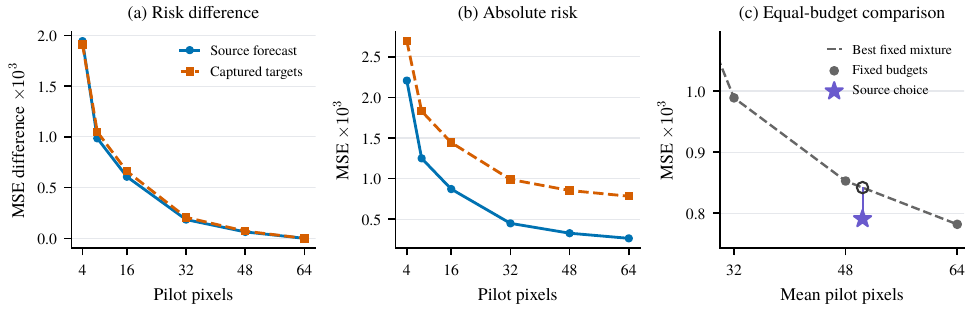}
\caption{\textbf{Prospective budget prediction on 200 captured-image objects.} All panels use $\sigma=.10$ and equal-object means. (a) Source-predicted and actual risk differences relative to $k=64$. (b) Absolute risks retain a source-model offset. (c) The source-selected budget is compared with the best fixed-budget mixture at the same average pilot count; the plot shows the larger-budget portion of that frontier. Total observations stay at 80. Tables~\ref{tab:budgetforecasts} and \ref{tab:budgetdecisions} give uncertainty.}\label{fig:budgetprediction}
\end{figure}

\paragraph{Budget decisions.}
The source-only rule chooses the smallest $k$ satisfying $\widehat\Psi_2(k)\le1.10\widehat\Psi_2(64)$. The comparator is the best data-independent mixture of fixed budgets at the same mean $k$, allowed to use evaluation risks. An optimal mixture needs at most two support points. We search every pair of budgets and recompute the optimum within each bootstrap.

At $\sigma=.10$, mean $k$ falls to $50.43$, saving $21.21\%$ [18.00,24.68] of pilot use, with mean within-object risk ratio $1.0172$ [1.0144,1.0204] versus $k=64$. Equal-budget MSE improves by $6.09\%$ [4.84,7.58] over the oracle mixture. The corresponding interval endpoints satisfy all preset decision criteria: fewer pilots, mean ratio below $1.10$ and positive equal-budget gain. The tolerance is also met by $99.0\%$ of individual objects, although the selection criterion concerns average risk. Table~\ref{tab:budgetdecisions} compares both allocation rules and noise levels. Complete source/actual risks for every budget are in \texttt{evidence/budget\_risk\_curves.csv}.

\begin{table}[htbp]\centering\small
\setlength{\tabcolsep}{4pt}
\caption{Source-only budget choices with tolerance $.10$. Risk ratios are computed within objects before averaging, relative to each object's fixed-$64$ risk. Gain compares equal-object mean MSE with the oracle fixed-budget mixture at the same mean $k$. Every interval is a 95\% object-bootstrap interval.}\label{tab:budgetdecisions}
\begin{tabular}{@{}rlrll@{}}\toprule
$\sigma$ & Forecast & Mean $k$ & Risk ratio & Equal-budget gain (\%)\\\midrule
0.10 & Full geometry & 50.43 & 1.017 [1.014,1.020] & 6.09 [4.84,7.58]\\
0.10 & Leading direction & 28.23 & 1.441 [1.357,1.536] & 5.87 [-0.46,11.06]\\
0.20 & Full geometry & 42.04 & 1.024 [1.021,1.027] & 12.55 [10.19,14.83]\\
0.20 & Leading direction & 15.67 & 1.436 [1.372,1.503] & 10.14 [6.61,13.83]\\
\bottomrule\end{tabular}\end{table}

\subsection{Captured-signal risk forecasts}\label{app:capturedlaws}
\paragraph{Signals, observations and source fit.}
After development on four Washington RGB-D objects \citep{lai2011rgbd}, we selected 40 others by deterministic order before inspecting their images. Video 2 supplies one rotation per object; every fourth frame is held out, yielding 6,805 source and 2,254 evaluation frames. Official interpolated poses delimit the rotation and initialize fitting. Source segmentation masks define a fixed crop; $32\times32$ grayscale images are projected onto the first two source principal components, retaining $26.5\%$--$73.3\%$ of image variation, and normalized to unit mean squared source length. The target is the two-coordinate vector of a real held-out frame. Independent Gaussian vector observations have unit noise, giving pilot/main mean covariances $I_2/k,I_2/(n-k)$. Thus $n$ counts vector observations, or $2n$ scalar responses, rather than photographs; this is a controlled denoising task separate from sparse-pixel completion.

Source Fourier curves alternate nearest-point projection and least squares for 12 rounds. Internal validation selects the smallest degree in $\{3,5,9,13,17,21\}$ whose normal-distance error is within $1.2$ times the minimum. We then refit the selected curve on all source frames. Models and forecasts are frozen before target decoding. A uniform curve-parameter prior on 4,096 quadrature points yields posterior moments $\mu(z),C(z)$ and the affine readout $\widehat v=\mu+A(Z_1-\mu)$, with $A=rC(I+rC)^{-1}$ and $r=n-k$. Its main-noise-integrated normalized loss is $n\|(I-A)(\mu-v)\|^2+(n/r)\|A\|_F^2$, averaged over 256 antithetic pilot draws per frame, shared across budgets.

\paragraph{Forecast and prospective screen.}
Let $s$ be the number of source frames, $x_i$ their nearest points on the fitted curve, and $\lambda(x)=\|\mathrm{II}_x\|^2/2$ the normal curvature eigenvalue. Theorem~\ref{thm:criticalmain} motivates
\[
 L(n,k)=\frac nr\left[1+\frac1{s}\sum_{i=1}^{s}
 \frac{r\lambda(x_i)/k^2}{1+r\lambda(x_i)/k^2}\right].
\]
No coefficient is fitted to target risks. We use $n\in\{1024,4096,16384\}$ and $k/\sqrt n\in\{1/4,1/2,3/4,1,3/2,2,3,4\}$; the five ratios from $1/2$ through $2$ define primary endpoints. A scale passes if source-only posterior-affine risk differs from $L$ by at most $.15$ across those budgets (up to 48 source locations, 128 antithetic draws each), and source validation residuals satisfy
\[
 \max_{k/\sqrt n\in\{1/2,3/4,1,3/2,2\}}
 n\,\operatorname{mean}_{i}\frac{e_i^2}{(1+r\lambda_i/k^2)^2}\le .20.
\]
Requiring two passing scales admits 15/40 objects, covering 37 object--scale pairs. This development-fixed screen is a finite-window diagnostic, not a target-error confidence bound. Every object is evaluated. Relative forecast error averages $|nR-L|/(nR)$ over central budgets and eligible scales within objects. Its preset criterion requires at least six objects, mean error at most $15\%$ and a 95\% upper endpoint at most $20\%$. Object bootstraps use 10,000 resamples.

\paragraph{Risk forecasts across scales.}
Within the qualified window, mean relative forecast error is $4.62\%$ [3.82,5.69], versus $15.30\%$ [12.79,17.87] over all 40 objects and scales. Mean absolute normalized-risk errors are $.0781$ [.0567,.1103] and $.2938$ [.2373,.3541], respectively. Thus risk prediction passes its criterion within the screened window.

\begin{figure}[htbp]\centering
\includegraphics[width=\linewidth]{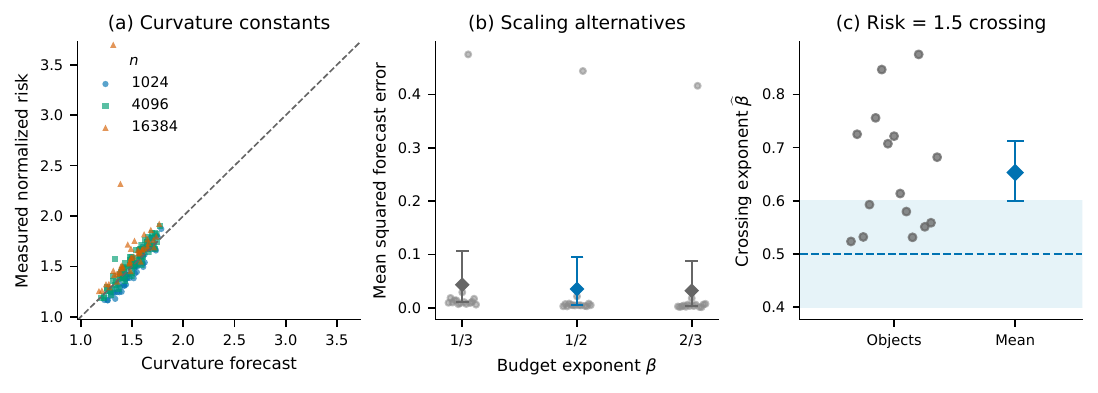}
\caption{\textbf{Curvature prediction and the separate exponent test.} (a) All central-budget risks from source-qualified objects on eligible scales. (b) Object-level squared forecast errors for exponent references matched at $n=4096$; diamonds and bars give means and 95\% object-bootstrap intervals. (c) Each object's measured risk-crossing exponent; the shaded band is the prespecified equivalence range $[.4,.6]$.}\label{fig:capturedlaws}
\end{figure}

Cross-scale prediction is a distinct endpoint. Exponent alternatives $\beta=1/3,2/3$ replace $r/k^2$ by $(r/k^2)(n/4096)^{2\beta-1}$, matching the curvature forecast at the middle scale. The square-root forecast fits better than $1/3$, while $2/3$ fits better over this finite range (Figure~\ref{fig:capturedlaws}b). Interpolating the first downward crossing of measured $nR=1.5$ in $\log k$ and regressing $\log k$ on $\log n$ gives mean exponent $.6530$ [.5996,.7107] over all 15 qualified objects. Its 95\% interval is not contained in the preset equivalence range $[.4,.6]$. The captured signals therefore support finite-window risk agreement but do not establish the square-root exponent.

The complete 40-object table, six cases chosen before evaluation and paired off-curve diagnostics are retained in \texttt{evidence/}. These records include every screen outcome and measured budget, with the expanded fitting and analysis protocol.

Verification confirms disjoint source and evaluation frames and that forecasts precede target decoding. It replays all 13,848,576 conditional losses (float32 discrepancy at most $1.14\times10^{-6}$), checks 300 independent solves, and doubles quadrature (risk change at most $1.65\times10^{-10}$). Expanded fitting, screening and verification details accompany the full records.

\subsection{Accuracy and resources on a common image task}\label{app:rankresources}
COIL-20 uses 16 pilot pixels, 64 main pixels and 944 targets. For $B_R=DA$, the main encoder retains $R$ summaries with $64R$ MACs and coefficients; a dense decoder uses $944R$ MACs.

\begin{table}[htbp]\centering\small
\setlength{\tabcolsep}{4pt}
\caption{Accuracy, main-encoder resources and complete online time on the same COIL-20 task. MSE is the equal-object mean. Time averages task medians from 15 interleaved repeats. Resources count a dense factor encoder; GP coefficients are reusable, whereas configured coefficients change with the pilot.}\label{tab:rankresources}
\begin{tabular}{@{}lrrrrr@{}}\toprule
Predictor & MSE ($\times10^3$) & Summaries & Main MACs & Coefficients & Total ($\mu$s)\\\midrule
Configured, $R=2$ & 3.280 & 2 & 128 & 128 & 73.36\\
Configured, $R=8$ & 3.185 & 8 & 512 & 512 & 83.66\\
Gaussian, $R=2$ & 5.696 & 2 & 128 & 128 & 7.24\\
Gaussian, $R=8$ & 3.869 & 8 & 512 & 512 & 7.29\\
Full GP, factored & 3.195 & 24--35 & 1536--2240 & 1536--2240 & 7.53\\\bottomrule
\end{tabular}
\end{table}

At rank eight, the configured-minus-full-GP MSE difference is $-.0107\times10^{-3}$, with paired 95\% object-bootstrap interval $[-.137,.107]\times10^{-3}$; 8/20 objects favor configuration. At each matched rank, configuration improves on Gaussian prediction; the Fourier fixed-matrix control separately isolates matrix adaptation.

\paragraph{CPU protocol.}
The 1,080 frozen tasks share source/validation splits, degree-nine models (variance multiplier one) and GP nugget ratio $.1$. Timing uses one pinned Intel Core Ultra 7 270K Plus core, float64, one BLAS thread, three warm-ups and 15 randomized interleaved repeats. Calls cover 80 resident inputs to 944 predictions, including configuration, aggregation and decoding; target-independent factors are precomputed.

The extended protocols report stage timings and dense GP results. Predictions and task MSEs agree with the original implementations within $3.0\times10^{-9}$ and $5.4\times10^{-12}$, respectively; fixed-pilot affinity residuals are below $2.1\times10^{-9}$.

\paragraph{Storage and transfer.}
With FP32 storage, main coefficients occupy 512 bytes at rank two and 2048 at rank eight, compared with $6144$--$8960$ for full GP. Summaries require 8, 32 and $96$--$140$ bytes, respectively. GP coefficients remain resident; each pilot changes the configured matrix, whose transfer exceeds the 256 bytes needed to upload all 64 main values. These counts quantify capacity requirements \citep{duarte2008single,czajkowski2018realtime,hoshi2022realtime}, while the timings above measure complete CPU computation.


\begin{thebibliography}{54}
\providecommand{\natexlab}[1]{#1}
\providecommand{\url}[1]{\texttt{#1}}
\expandafter\ifx\csname urlstyle\endcsname\relax
  \providecommand{\doi}[1]{doi: #1}\else
  \providecommand{\doi}{doi: \begingroup \urlstyle{rm}\Url}\fi

\bibitem[Aamari \& Levrard(2019)Aamari and Levrard]{aamari2019rates}
Eddie Aamari and Cl{\'e}ment Levrard.
\newblock Nonasymptotic rates for manifold, tangent space and curvature estimation.
\newblock \emph{The Annals of Statistics}, 47\penalty0 (1):\penalty0 177--204, 2019.
\newblock \doi{10.1214/18-AOS1685}.
\newblock URL \url{https://arxiv.org/abs/1705.00989}.

\bibitem[Aizenbud \& Sober(2025)Aizenbud and Sober]{aizenbud2025localgeometry}
Yariv Aizenbud and Barak Sober.
\newblock Estimation of local geometric structure on manifolds from noisy data.
\newblock \emph{Journal of Machine Learning Research}, 26\penalty0 (64):\penalty0 1--89, 2025.
\newblock URL \url{https://www.jmlr.org/papers/v26/25-0183.html}.

\bibitem[Arias-Castro et~al.(2013)Arias-Castro, Cand{\`e}s, and Davenport]{ariascastro2013adaptive}
Ery Arias-Castro, Emmanuel~J. Cand{\`e}s, and Mark~A. Davenport.
\newblock On the fundamental limits of adaptive sensing.
\newblock \emph{IEEE Transactions on Information Theory}, 59\penalty0 (1):\penalty0 472--481, 2013.
\newblock \doi{10.1109/TIT.2012.2215837}.
\newblock URL \url{https://arxiv.org/abs/1111.4646}.

\bibitem[Baraniuk \& Wakin(2009)Baraniuk and Wakin]{baraniuk2009projections}
Richard~G. Baraniuk and Michael~B. Wakin.
\newblock Random projections of smooth manifolds.
\newblock \emph{Foundations of Computational Mathematics}, 9\penalty0 (1):\penalty0 51--77, 2009.
\newblock \doi{10.1007/s10208-007-9011-z}.

\bibitem[Bickel \& Li(2007)Bickel and Li]{bickel2007local}
Peter~J. Bickel and Bo~Li.
\newblock Local polynomial regression on unknown manifolds.
\newblock In \emph{Complex Datasets and Inverse Problems: Tomography, Networks and Beyond}, volume~54 of \emph{IMS Lecture Notes--Monograph Series}, pp.\  177--186. Institute of Mathematical Statistics, 2007.
\newblock URL \url{https://arxiv.org/abs/0708.0983}.

\bibitem[Bunea et~al.(2011)Bunea, She, and Wegkamp]{bunea2011rank}
Florentina Bunea, Yiyuan She, and Marten~H. Wegkamp.
\newblock Optimal selection of reduced rank estimators of high-dimensional matrices.
\newblock \emph{The Annals of Statistics}, 39\penalty0 (2):\penalty0 1282--1309, 2011.
\newblock \doi{10.1214/11-AOS876}.
\newblock URL \url{https://arxiv.org/abs/1004.2995}.

\bibitem[Butler \& Levit(2007)Butler and Levit]{butler2007bayesian}
Leo~T. Butler and Boris Levit.
\newblock A bayesian approach to the estimation of maps between riemannian manifolds.
\newblock \emph{Mathematical Methods of Statistics}, 16\penalty0 (4):\penalty0 281--297, 2007.
\newblock \doi{10.3103/S1066530707040011}.
\newblock URL \url{https://arxiv.org/abs/0705.2540}.

\bibitem[Czajkowski et~al.(2018)Czajkowski, Pastuszczak, and Koty{\'n}ski]{czajkowski2018realtime}
Krzysztof~M. Czajkowski, Anna Pastuszczak, and Rafa{\l} Koty{\'n}ski.
\newblock Real-time single-pixel video imaging with fourier domain regularization.
\newblock \emph{Optics Express}, 26\penalty0 (16):\penalty0 20009--20022, 2018.
\newblock \doi{10.1364/OE.26.020009}.

\bibitem[Donoho(1994)]{donoho1994recovery}
David~L. Donoho.
\newblock Statistical estimation and optimal recovery.
\newblock \emph{The Annals of Statistics}, 22\penalty0 (1):\penalty0 238--270, 1994.
\newblock \doi{10.1214/aos/1176325367}.
\newblock URL \url{https://web.stanford.edu/dept/statistics/cgi-bin/donoho/wp-content/uploads/2018/08/SEOR.pdf}.

\bibitem[Donoho et~al.(1990)Donoho, Liu, and MacGibbon]{donoho1990hyperrectangles}
David~L. Donoho, Richard~C. Liu, and Brenda MacGibbon.
\newblock Minimax risk over hyperrectangles, and implications.
\newblock \emph{The Annals of Statistics}, 18\penalty0 (3):\penalty0 1416--1437, 1990.
\newblock \doi{10.1214/aos/1176347758}.
\newblock URL \url{https://doi.org/10.1214/aos/1176347758}.

\bibitem[Du et~al.(2021)Du, Hu, Kakade, Lee, and Lei]{du2021fewshot}
Simon~S. Du, Wei Hu, Sham~M. Kakade, Jason~D. Lee, and Qi~Lei.
\newblock Few-shot learning via learning the representation, provably.
\newblock In \emph{International Conference on Learning Representations}, 2021.
\newblock URL \url{https://openreview.net/forum?id=pW2Q2xLwIMD}.

\bibitem[Duarte et~al.(2008)Duarte, Davenport, Takhar, Laska, Sun, Kelly, and Baraniuk]{duarte2008single}
Marco~F. Duarte, Mark~A. Davenport, Dharmpal Takhar, Jason~N. Laska, Ting Sun, Kevin~F. Kelly, and Richard~G. Baraniuk.
\newblock Single-pixel imaging via compressive sampling.
\newblock \emph{IEEE Signal Processing Magazine}, 25\penalty0 (2):\penalty0 83--91, 2008.
\newblock URL \url{https://mdav.ece.gatech.edu/publications/ddtlskb-spm-2008.pdf}.

\bibitem[Eckart \& Young(1936)Eckart and Young]{eckart1936approximation}
Carl Eckart and Gale Young.
\newblock {The Approximation of One Matrix by Another of Lower Rank}.
\newblock \emph{Psychometrika}, 1\penalty0 (3):\penalty0 211--218, 1936.
\newblock \doi{10.1007/bf02288367}.

\bibitem[Efron(1975)]{efron1975curvature}
Bradley Efron.
\newblock Defining the curvature of a statistical problem (with applications to second order efficiency).
\newblock \emph{The Annals of Statistics}, 3\penalty0 (6):\penalty0 1189--1242, 1975.
\newblock \doi{10.1214/aos/1176343282}.

\bibitem[Efron(1979)]{efron1979bootstrap}
Bradley Efron.
\newblock Bootstrap methods: Another look at the jackknife.
\newblock \emph{The Annals of Statistics}, 7\penalty0 (1):\penalty0 1--26, 1979.
\newblock \doi{10.1214/aos/1176344552}.

\bibitem[Federer(1959)]{federer1959curvature}
Herbert Federer.
\newblock {Curvature measures}.
\newblock \emph{Transactions of the American Mathematical Society}, 93\penalty0 (3):\penalty0 418--491, 1959.
\newblock \doi{10.1090/s0002-9947-1959-0110078-1}.

\bibitem[Fefferman et~al.(2018)Fefferman, Ivanov, Kurylev, Lassas, and Narayanan]{fefferman2018manifold}
Charles Fefferman, Sergei Ivanov, Yaroslav Kurylev, Matti Lassas, and Hariharan Narayanan.
\newblock Fitting a putative manifold to noisy data.
\newblock In \emph{Proceedings of the 31st Conference On Learning Theory}, volume~75 of \emph{Proceedings of Machine Learning Research}, pp.\  688--720, 2018.
\newblock URL \url{https://proceedings.mlr.press/v75/fefferman18a.html}.

\bibitem[Garnelo et~al.(2018)Garnelo, Rosenbaum, Maddison, Ramalho, Saxton, Shanahan, Teh, Rezende, and Eslami]{garnelo2018conditional}
Marta Garnelo, Dan Rosenbaum, Christopher Maddison, Tiago Ramalho, David Saxton, Murray Shanahan, Yee~Whye Teh, Danilo Rezende, and S.~M.~Ali Eslami.
\newblock Conditional neural processes.
\newblock In \emph{Proceedings of the 35th International Conference on Machine Learning}, volume~80 of \emph{Proceedings of Machine Learning Research}, pp.\  1704--1713. PMLR, 2018.
\newblock URL \url{https://proceedings.mlr.press/v80/garnelo18a.html}.

\bibitem[Genovese et~al.(2012)Genovese, Perone-Pacifico, Verdinelli, and Wasserman]{genovese2012manifold}
Christopher Genovese, Marco Perone-Pacifico, Isabella Verdinelli, and Larry Wasserman.
\newblock Minimax manifold estimation.
\newblock \emph{Journal of Machine Learning Research}, 13:\penalty0 1263--1291, 2012.
\newblock URL \url{https://jmlr.org/papers/v13/genovese12a.html}.

\bibitem[Geusebroek et~al.(2005)Geusebroek, Burghouts, and Smeulders]{geusebroek2005aloi}
Jan-Mark Geusebroek, Gertjan~J. Burghouts, and Arnold W.~M. Smeulders.
\newblock The amsterdam library of object images.
\newblock \emph{International Journal of Computer Vision}, 61\penalty0 (1):\penalty0 103--112, 2005.
\newblock URL \url{https://ivi.fnwi.uva.nl/isis/publications/2005/GeusebroekIJCV2005/GeusebroekIJCV2005.pdf}.

\bibitem[Gill \& Levit(1995)Gill and Levit]{gill1995vantrees}
Richard~D. Gill and Boris~Y. Levit.
\newblock {Applications of the van Trees Inequality: A Bayesian Cramér-Rao Bound}.
\newblock \emph{Bernoulli}, 1\penalty0 (1/2):\penalty0 59--79, 1995.
\newblock \doi{10.2307/3318681}.

\bibitem[Gordon et~al.(2020)Gordon, Bruinsma, Foong, Requeima, Dubois, and Turner]{gordon2020convolutional}
Jonathan Gordon, Wessel~P. Bruinsma, Andrew Y.~K. Foong, James Requeima, Yann Dubois, and Richard~E. Turner.
\newblock Convolutional conditional neural processes.
\newblock In \emph{International Conference on Learning Representations}, 2020.
\newblock URL \url{https://openreview.net/forum?id=Skey4eBYPS}.

\bibitem[Grigor'yan(1997)]{grigoryan1997}
Alexander Grigor'yan.
\newblock Gaussian upper bounds for the heat kernel on arbitrary manifolds.
\newblock \emph{Journal of Differential Geometry}, 45:\penalty0 33--52, 1997.
\newblock URL \url{https://www.math.uni-bielefeld.de/~grigor/superg.pdf}.

\bibitem[Hall(2015)]{hall2015lie}
Brian~C. Hall.
\newblock \emph{{Lie Groups, Lie Algebras, and Representations: An Elementary Introduction}}.
\newblock Springer International Publishing, 2 edition, 2015.
\newblock \doi{10.1007/978-3-319-13467-3}.

\bibitem[Harris et~al.(2020)Harris, Millman, van~der Walt, Gommers, Virtanen, Cournapeau, et~al.]{harris2020numpy}
Charles~R. Harris, K.~Jarrod Millman, Stéfan~J. van~der Walt, Ralf Gommers, Pauli Virtanen, David Cournapeau, et~al.
\newblock {Array programming with NumPy}.
\newblock \emph{Nature}, 585\penalty0 (7825):\penalty0 357--362, 2020.
\newblock \doi{10.1038/s41586-020-2649-2}.

\bibitem[Harrison et~al.(2018)Harrison, Sharma, and Pavone]{harrison2018alpaca}
James Harrison, Apoorva Sharma, and Marco Pavone.
\newblock Meta-learning priors for efficient online bayesian regression.
\newblock \emph{arXiv preprint arXiv:1807.08912}, 2018.
\newblock URL \url{https://arxiv.org/abs/1807.08912}.

\bibitem[Higham(2002)]{higham2002accuracy}
Nicholas~J. Higham.
\newblock \emph{{Accuracy and Stability of Numerical Algorithms}}.
\newblock Society for Industrial and Applied Mathematics, 2 edition, 2002.
\newblock \doi{10.1137/1.9780898718027}.

\bibitem[Hoshi et~al.(2022)Hoshi, Shimobaba, Kakue, and Ito]{hoshi2022realtime}
I.~Hoshi, T.~Shimobaba, T.~Kakue, and T.~Ito.
\newblock Real-time single-pixel imaging using a system on a chip field-programmable gate array.
\newblock \emph{Scientific Reports}, 12:\penalty0 14097, 2022.
\newblock \doi{10.1038/s41598-022-18187-8}.

\bibitem[Isserlis(1918)]{isserlis1918moments}
Leon Isserlis.
\newblock On a formula for the product-moment coefficient of any order of a normal frequency distribution in any number of variables.
\newblock \emph{Biometrika}, 12\penalty0 (1--2):\penalty0 134--139, 1918.
\newblock \doi{10.1093/biomet/12.1-2.134}.

\bibitem[Izenman(1975)]{izenman1975reduced}
Alan~Julian Izenman.
\newblock Reduced-rank regression for the multivariate linear model.
\newblock \emph{Journal of Multivariate Analysis}, 5\penalty0 (2):\penalty0 248--264, 1975.
\newblock \doi{10.1016/0047-259X(75)90042-1}.

\bibitem[Johansson(2017)]{johansson2017arb}
Fredrik Johansson.
\newblock {Arb}: Efficient arbitrary-precision midpoint-radius interval arithmetic.
\newblock \emph{IEEE Transactions on Computers}, 66\penalty0 (8):\penalty0 1281--1292, 2017.
\newblock URL \url{https://fredrikj.net/math/arbpaper.pdf}.

\bibitem[Kiefer \& Wolfowitz(1960)Kiefer and Wolfowitz]{kiefer1960equivalence}
J.~Kiefer and J.~Wolfowitz.
\newblock The equivalence of two extremum problems.
\newblock \emph{Canadian Journal of Mathematics}, 12:\penalty0 363--366, 1960.
\newblock \doi{10.4153/CJM-1960-030-4}.
\newblock URL \url{https://doi.org/10.4153/CJM-1960-030-4}.

\bibitem[Kim et~al.(2019)Kim, Mnih, Schwarz, Garnelo, Eslami, Rosenbaum, Vinyals, and Teh]{kim2019attentive}
Hyunjik Kim, Andriy Mnih, Jonathan Schwarz, Marta Garnelo, Ali Eslami, Dan Rosenbaum, Oriol Vinyals, and Yee~Whye Teh.
\newblock Attentive neural processes.
\newblock In \emph{International Conference on Learning Representations}, 2019.
\newblock URL \url{https://openreview.net/forum?id=SkE6PjC9KX}.

\bibitem[Kpotufe(2011)]{kpotufe2011knn}
Samory Kpotufe.
\newblock {k-NN} regression adapts to local intrinsic dimension.
\newblock In \emph{Advances in Neural Information Processing Systems}, volume~24, 2011.
\newblock URL \url{https://arxiv.org/abs/1110.4300}.

\bibitem[Lahiri(2003)]{lahiri2003resampling}
S.~N. Lahiri.
\newblock \emph{{Resampling Methods for Dependent Data}}.
\newblock Springer New York, 2003.
\newblock \doi{10.1007/978-1-4757-3803-2}.

\bibitem[Lai et~al.(2011)Lai, Bo, Ren, and Fox]{lai2011rgbd}
Kevin Lai, Liefeng Bo, Xiaofeng Ren, and Dieter Fox.
\newblock A large-scale hierarchical multi-view {RGB-D} object dataset.
\newblock In \emph{IEEE International Conference on Robotics and Automation}, 2011.
\newblock URL \url{https://rgbd-dataset.cs.washington.edu/publications.html}.

\bibitem[Laurent \& Massart(2000)Laurent and Massart]{laurent2000quadratic}
B{\'e}atrice Laurent and Pascal Massart.
\newblock Adaptive estimation of a quadratic functional by model selection.
\newblock \emph{The Annals of Statistics}, 28\penalty0 (5):\penalty0 1302--1338, 2000.
\newblock \doi{10.1214/aos/1015957395}.

\bibitem[Le~Cam(1956)]{lecam1956asymptotic}
Lucien Le~Cam.
\newblock On the asymptotic theory of estimation and testing hypotheses.
\newblock In \emph{Proceedings of the Third Berkeley Symposium on Mathematical Statistics and Probability}, volume~1, pp.\  129--156. University of California Press, 1956.
\newblock URL \url{https://digicoll.lib.berkeley.edu/record/112827/files/math_s3_v1_article-11.pdf}.

\bibitem[Lee(2013)]{lee2013smooth}
John~M. Lee.
\newblock \emph{Introduction to Smooth Manifolds}.
\newblock Springer, 2 edition, 2013.
\newblock \doi{10.1007/978-1-4419-9982-5}.

\bibitem[Nene et~al.(1996{\natexlab{a}})Nene, Nayar, and Murase]{nene1996coil}
Sameer~A. Nene, Shree~K. Nayar, and Hiroshi Murase.
\newblock Columbia object image library ({COIL-20}).
\newblock Technical Report CUCS-005-96, Columbia University, 1996{\natexlab{a}}.
\newblock URL \url{https://www1.cs.columbia.edu/CAVE/software/softlib/coil-20.php}.

\bibitem[Nene et~al.(1996{\natexlab{b}})Nene, Nayar, and Murase]{nene1996coil100}
Sameer~A. Nene, Shree~K. Nayar, and Hiroshi Murase.
\newblock Columbia object image library ({COIL-100}).
\newblock Technical Report CUCS-006-96, Columbia University, 1996{\natexlab{b}}.
\newblock URL \url{https://www.cs.columbia.edu/CAVE/software/softlib/coil-100.php}.

\bibitem[Rasmussen \& Williams(2006)Rasmussen and Williams]{rasmussen2006gaussian}
Carl~Edward Rasmussen and Christopher K.~I. Williams.
\newblock \emph{Gaussian Processes for Machine Learning}.
\newblock MIT Press, 2006.
\newblock ISBN 026218253X.
\newblock URL \url{https://gaussianprocess.org/gpml/}.

\bibitem[Reizenstein et~al.(2021)Reizenstein, Shapovalov, Henzler, Sbordone, Labatut, and Novotny]{reizenstein2021co3d}
Jeremy Reizenstein, Roman Shapovalov, Philipp Henzler, Luca Sbordone, Patrick Labatut, and David Novotny.
\newblock Common objects in {3D}: Large-scale learning and evaluation of real-life {3D} category reconstruction.
\newblock In \emph{Proceedings of the IEEE/CVF International Conference on Computer Vision}, 2021.

\bibitem[Robins et~al.(2017)Robins, Li, Mukherjee, Tchetgen~Tchetgen, and van~der Vaart]{robins2017higher}
James Robins, Lingling Li, Rajarshi Mukherjee, Eric Tchetgen~Tchetgen, and Aad van~der Vaart.
\newblock Minimax estimation of a functional on a structured high-dimensional model.
\newblock \emph{The Annals of Statistics}, 45\penalty0 (5):\penalty0 1951--1987, 2017.
\newblock \doi{10.1214/16-AOS1515}.

\bibitem[Shen et~al.(2024)Shen, Ceylan, Guerrero, Xu, Mitra, Wang, and Fr{\"u}hst{\"u}ck]{shen2024supergaussian}
Yuan Shen, Duygu Ceylan, Paul Guerrero, Zexiang Xu, Niloy~J. Mitra, Shenlong Wang, and Anna Fr{\"u}hst{\"u}ck.
\newblock {SuperGaussian}: Repurposing video models for {3D} super resolution.
\newblock In \emph{European Conference on Computer Vision}, 2024.

\bibitem[Simpson et~al.(1992)Simpson, Ruppert, and Carroll]{simpson1992onestep}
D.~G. Simpson, D.~Ruppert, and R.~J. Carroll.
\newblock On one-step {GM} estimates and stability of inferences in linear regression.
\newblock \emph{Journal of the American Statistical Association}, 87\penalty0 (418):\penalty0 439--450, 1992.
\newblock \doi{10.1080/01621459.1992.10475224}.

\bibitem[Su \& Wang(2025)Su and Wang]{su2025subsampled}
Miaomiao Su and Ruoyu Wang.
\newblock Subsampled one-step estimation for fast statistical inference, 2025.
\newblock URL \url{https://arxiv.org/abs/2407.13446v2}.
\newblock Version 2, September 24, 2025.

\bibitem[Tinati \& Tu(2026)Tinati and Tu]{tinati2026asymptotics}
Mohammad Tinati and Stephen Tu.
\newblock On the asymptotics of self-supervised pre-training: Two-stage {M}-estimation and representation symmetry.
\newblock In \emph{Proceedings of Thirty Ninth Conference on Learning Theory}, volume 336 of \emph{Proceedings of Machine Learning Research}, pp.\  6197--6309, 2026.
\newblock URL \url{https://proceedings.mlr.press/v336/tinati26a.html}.

\bibitem[Tripuraneni et~al.(2021)Tripuraneni, Jin, and Jordan]{tripuraneni2021linear}
Nilesh Tripuraneni, Chi Jin, and Michael~I. Jordan.
\newblock Provable meta-learning of linear representations.
\newblock In \emph{Proceedings of the 38th International Conference on Machine Learning}, volume 139 of \emph{Proceedings of Machine Learning Research}, pp.\  10434--10443, 2021.
\newblock URL \url{https://proceedings.mlr.press/v139/tripuraneni21a.html}.

\bibitem[van~der Vaart(1998)]{vandervaart1998asymptotic}
A.~W. van~der Vaart.
\newblock \emph{Asymptotic Statistics}.
\newblock Cambridge University Press, 1998.

\bibitem[Virtanen et~al.(2020)Virtanen, Gommers, Oliphant, Haberland, Reddy, Cournapeau, et~al.]{virtanen2020scipy}
Pauli Virtanen, Ralf Gommers, Travis~E. Oliphant, Matt Haberland, Tyler Reddy, David Cournapeau, et~al.
\newblock {SciPy 1.0: fundamental algorithms for scientific computing in Python}.
\newblock \emph{Nature Methods}, 17\penalty0 (3):\penalty0 261--272, 2020.
\newblock \doi{10.1038/s41592-019-0686-2}.

\bibitem[Wang et~al.(2020)Wang, Huang, Zhu, and Wang]{wang2020distributedpilot}
Feifei Wang, Danyang Huang, Yingqiu Zhu, and Hansheng Wang.
\newblock Efficient estimation for generalized linear models on a distributed system with nonrandomly distributed data, 2020.
\newblock URL \url{https://arxiv.org/abs/2004.02414}.

\bibitem[Yu et~al.(2023)Yu, Xu, Zhang, Liu, Ye, Wu, Yan, Zhu, Xiong, Liang, Chen, Cui, and Han]{yu2023mvimgnet}
Xianggang Yu, Mutian Xu, Yidan Zhang, Haolin Liu, Chongjie Ye, Yushuang Wu, Zizheng Yan, Chenming Zhu, Zhangyang Xiong, Tianyou Liang, Guanying Chen, Shuguang Cui, and Xiaoguang Han.
\newblock {MVImgNet}: A large-scale dataset of multi-view images.
\newblock In \emph{Proceedings of the IEEE/CVF Conference on Computer Vision and Pattern Recognition}, pp.\  9150--9161, 2023.

\bibitem[Zhang et~al.(2022)Zhang, Blanchet, Ghosh, and Squillante]{zhang2022geometric}
Xuhui Zhang, Jose Blanchet, Soumyadip Ghosh, and Mark~S. Squillante.
\newblock A class of geometric structures in transfer learning: Minimax bounds and optimality.
\newblock In \emph{Proceedings of The 25th International Conference on Artificial Intelligence and Statistics}, volume 151 of \emph{Proceedings of Machine Learning Research}, pp.\  3794--3820, 2022.
\newblock URL \url{https://proceedings.mlr.press/v151/zhang22a.html}.

\end{thebibliography}
\end{document}